\documentclass{article} %
\usepackage{iclr2025_conference,times}
\iclrfinalcopy  %

\usepackage{amsmath,amsfonts,bm}

\def\eqref#1{equation~\ref{#1}}

\def\1{\bm{1}}

\DeclareMathAlphabet{\mathsfit}{\encodingdefault}{\sfdefault}{m}{sl}
\SetMathAlphabet{\mathsfit}{bold}{\encodingdefault}{\sfdefault}{bx}{n}

\usepackage{mdframed}

\mdfdefinestyle{nfmdefinitionstyle}{
    backgroundcolor=black!3,
    linecolor=black!35,
    linewidth=0.5pt,
    roundcorner=0pt,
    innerleftmargin=9pt,
    innerrightmargin=9pt,
    innertopmargin=6pt,
    innerbottommargin=6pt,
    skipabove=10pt,
    skipbelow=10pt
}

\newmdenv[style=nfmdefinitionstyle]{nfmequation}

\usepackage{hyperref}
\usepackage{url}
\usepackage{wrapfig}
\usepackage[subtle]{savetrees}
\usepackage{algorithm,algpseudocode} 
\usepackage{amsthm}
\usepackage{graphicx}
\usepackage{subcaption}
\usepackage{booktabs}
\usepackage[most]{tcolorbox}
\usepackage{enumitem}
\usepackage{booktabs,longtable,array}

\newcommand{\Voc}{\mathcal{V}}
\newcommand{\Latk}{\mathcal{L}}
\newcommand{\slots}[1]{\mathcal{S}(#1)}
\newcommand{\allocset}[2]{\mathcal{C}_{#1}(#2)}
\newcommand{\feat}{\bm{\phi}}
\newcommand{\wvec}{\bm{w}}
\newcommand{\wt}{\widetilde{\bm{w}}}

\newcommand{\zA}{\bm{z}^{A}}
\newcommand{\Zplus}{\mathbb{Z}_{\geq 0}}

\newcommand{\Prob}{\mathbb{P}}
\newcommand{\Norm}{\mathcal{N}}
\newcommand{\Aopt}{\mathsf{A}}

\newtheorem{proposition}{Proposition}

\theoremstyle{definition}

\theoremstyle{remark}

\newcommand{\Dset}{\mathcal{D}}
\newcommand{\Pol}{\Psi}

\usepackage{xcolor}

\newenvironment{rebuttalblock}{\color{black}}{}

\title{Positional Inference for Stronger\\ Attacks on Language Models}

\author{Chia Wei Fong \\
Imperial College London \\
\texttt{wei-fong.chia25@imperial.ac.uk} \\
\And
Matthew Wicker \\
Imperial Collge London \\
\texttt{m.wicker@imperial.ac.uk} \thanks{ Here is a thanks message}
}

\begin{document}

\maketitle

\begin{abstract}
\looseness=-1
Optimization-based adversarial attacks on large language models (LLMs) perform coordinate descent over a fixed set of token positions. While seminal works focus exclusively on suffix-based attacks, recent studies suggest that inserting tokens into alternate positions (prefix and infix) can achieve higher attack success rates (ASR). Although methods that move beyond suffixes often improve ASR, their position selection usually relies on architecture-dependent heuristics. We cast position selection as Bayesian inference: intermediate optimizer evaluations that existing attacks discard serve as observations about which positions are worth attacking, and existing heuristics can be formulated as prior beliefs about impactful positions. Because the resulting posteriors are Gaussian, beliefs inferred from individual attacks can be merged in closed form, so computation spent attacking one model becomes a positional prior for attacking another. Across 12 LLMs ranging from 0.6B to 32B parameters, and despite the exploration cost of jointly inferring positions and optimizing tokens, our attack improves mean ASR by 14.0 percentage points over suffix-based GCG and 3.8 points over attention-guided SlotGCG, averaged over six judges. The inferred posteriors reveal that vulnerability concentrates at both ends of the prompt, reconciling conflicting reports that favor suffixes or prefixes, yet correlates only weakly with the attention signal current heuristics rely on.  Positional knowledge also demonstrates transfer to black-box: a fixed allocation from posteriors merged across the other 11 models improves on transferred attention heuristics by 4.8 points and use of posterior inference achieves the same ASR as baselines with nearly a quarter of the queries. Our results suggest that where to attack is learnable, transferable, and enables an important form of adaptive attacks for language models.
\end{abstract}

\section{Introduction}

Adversarial attacks are our primary tool for understanding the robustness (or lack thereof) of machine learning models, and for large language models (LLMs) they have become central to safety evaluation before deployment~\citep{perez2022red,mazeika2024harmbench,szpruch2026insuring}. A long line of work has shown that defenses which appear robust to a fixed set of attacks are routinely circumvented by attackers who tailor their strategy to the defense at hand~\citep{carlini2017adversarial,athalye2018obfuscated,tramer2020adaptive}. The pitfall is that any static assumption made by a model of an attacker need not be made by a real adversary, and evaluations that rely on static assumptions can vastly overestimate the robustness of the models we deploy. The Greedy Coordinate Gradient (GCG) attack~\citep{zou2023universal}, which underpins much of the optimization-based jailbreak literature, makes one such static assumption in placing all adversarial tokens in the suffix of the prompt.

Both empirically and theoretically, there are compelling reasons to favor the suffix: tokens at the end of the prompt sit immediately before the model's response, a suffix can be appended to any prompt (which makes universal attacks straightforward), and successful suffixes have been found to attract a large share of the model's attention~\citep{wang2025attngcg,bentov2026universal}. However, recent work has shown that adversarial prefixes can also produce successful jailbreaks while receiving comparatively little attention in most layers~\citep{eddoubi2026beyond}. Further, \textsc{SlotGCG}~\citep{jeong2026slotgcg} finds that inserting tokens at infix positions, selected by an attention-based vulnerability score, yields substantially higher attack success rates (ASR) than suffix placement. These works clearly demonstrate that suffix-only GCG is insufficient for a comprehensive robustness analysis. Of course, while the attention-based allocation used by \textsc{SlotGCG} demonstrates the flaw in only using suffix-based GCG, it proposes to replace it with yet another static choice made before optimization begins. Adding a second static heuristic into our model of attackers does not address the need for adaptive attacks for robustness evaluation.

In this work, we study a framework for adaptive positional attacks through Bayesian inference, in which the optimal allocation of adversarial tokens is an uncertain quantity learned during the attack. The idea behind our approach is simple: at every step, GCG evaluates hundreds of candidate substitutions and discards all but the best. We posit that if these candidates were spread across different allocations (that is, beyond just the suffix or a fixed heuristic), then discarded evaluations could be viewed as noisy observations of how useful each position is to attack. We use these observations to update a posterior over a latent positional profile, and where we believe existing heuristics are strong, we encode them as priors (a sufficiently concentrated prior recovers the heuristic itself). By choosing a simple linear-Gaussian model, posterior updates are closed-form and the best allocation under any profile can be computed exactly despite the combinatorial search space. We select allocations with Thompson sampling~\citep{thompson1933likelihood,russo2018tutorial} and call the resulting attack \textsc{SPACE} (\textit{Sequential Posterior-guided Allocation from Conjugate Estimation}). A considerable benefit of this probabilistic treatment is that posteriors from different prompts and models can be merged in closed form. The computation spent attacking one model can therefore inform attacks on others, including models whose gradients we cannot access.

We evaluate \textsc{SPACE} on twelve instruction-tuned LLMs from six model families, ranging from 0.6B to 32B parameters. In the white-box setting, \textsc{SPACE} improves mean ASR by 14.0 percentage points over GCG and 3.8 points over \textsc{SlotGCG}, despite the cost of exploring positions during the attack. The largest relative gains are on the models most robust to existing attacks: on the two Gemma-4 models, ASR rises from 5--8\% to 21--23\%. \textsc{SPACE} also jailbreaks 62 of the 600 model--behavior pairs that neither baseline can. We also consider a black-box setting where only output probabilities are available. There, performing positional inference during the black-box BEAST attack~\citep{sadasivan2024fast} improves ASR by roughly 10 percentage points over suffix placement and by 3.5 points over a random-position control with the same query budget, matching the ASR of suffix placement with roughly a quarter of the queries. A fixed allocation merged from the posteriors of eleven models further improves on transferred attention heuristics for the twelfth by 4.8 points.

Beyond improvements in ASR, we highlight that our framework allows us to validate (or invalidate) the heuristics and explanations that motivate existing attacks. With a uniform prior, \textsc{SPACE}'s posteriors are learned from attack outcomes alone, without access to attention, and so give an independent estimate of where each model is vulnerable. These posteriors are consistently U-shaped, concentrating on the prefix and suffix with some mass on early-position infix positions. This suggests that the suffix and prefix perspectives in the literature are each partially correct but incomplete. The posteriors also correlate only weakly with the attention-based scores used by \textsc{SlotGCG} (mean Spearman $\rho = 0.34$), which casts doubt on attention as a proxy for positional vulnerability. Finally, we observe that even a fixed allocation learned from eleven other models posteriors outperforms heuristic allocation even if we do not perform inference during optimization. The state-of-the-art ASR, mechanistic attack insights, and transferability and reusability of our proposed attack indicate an important step towards adaptive, comprehensive, and compute efficient optimization-based attacks on language models. In summary, our contributions are:
\begin{itemize}[
    itemsep=0pt,   %
    parsep=0pt,    %
    topsep=2pt,    %
    partopsep=0pt, %
    leftmargin=*
]
    \item We formulate adversarial position selection as Bayesian inference, with the optimizer's intermediate losses as observations and existing heuristics as priors (Sections~3 and~4).
    \item We develop \textsc{SPACE}, an adaptive positional attack that works with both gradient-based and gradient-free optimizers, and show how its posteriors can be merged in closed form to transfer across models (Section~4).
    \item We show that \textsc{SPACE} outperforms existing positional attacks on twelve LLMs, and that online positional inference and transferred posteriors improve black-box attacks on held-out models (Section~5).
    \item We use \textsc{SPACE}'s posteriors to test positional heuristics, finding a U-shaped vulnerability profile that only loosely tracks attention (Section~5).
\end{itemize}
\section{Related Works}

\textbf{Jailbreak attacks.}\looseness=-1
Since GCG~\citep{zou2023universal}, many jailbreak attacks have been proposed, based on genetic algorithm or beam search~\citep{liu2024autodan,sadasivan2024fast}, iterative refinement by an attacker LLM~\citep{chao2025jailbreaking,mehrotra2024tree}, improvements to GCG's optimization~\citep{jia2025improved}, and simple attacks adapted to each target model~\citep{andriushchenko2025jailbreaking}; see \citet{Yi2024JailbreakAA} for a thorough treatment. These works are mostly concerned with what adversarial content to use, and token-level attacks typically inherit GCG's placement of adversarial tokens in the suffix. Our framework is complementary and can be wrapped around any token-level optimizer, as we show for both GCG and BEAST.

\textbf{Positional heuristics and their explanations.}\looseness=-1
Mechanistic studies link the success of adversarial suffixes to attention, finding that effective suffixes draw a large share of attention and hijack the representations of the template tokens immediately preceding generation~\citep{wang2025attngcg,bentov2026universal}. \textsc{SlotGCG}~\citep{jeong2026slotgcg} turns this account into a placement rule, allocating adversarial tokens in proportion to a softmax over the attention each slot receives from the chat template's control tokens. However, adversarial prefixes can succeed while receiving comparatively little attention in most layers~\citep{eddoubi2026beyond}, whether attention explains model behavior is itself debated~\citep{jain-wallace-2019-attention,wiegreffe-pinter-2019-attention}, and other accounts of jailbreak success point to failure modes of safety training such as competing objectives~\citep{wei2023jailbroken} or to a refusal direction that adversarial suffixes suppress~\citep{arditi2024refusal}. Because our posteriors are learned from attack outcomes alone, they can be used to test such explanations wherever they make predictions about position.

\textbf{Choosing where to perturb.}\looseness=-1
Where to perturb an input is a long-standing question in adversarial machine learning, and has been addressed with saliency maps~\citep{papernot2016limitations}, feature-guided saliency distributions~\citep{wicker2018feature}, word-importance rankings~\citep{jin2020bert}, and random search over perturbation locations~\citep{croce2022sparse}. Closest to our work, \citet{lee2022query} use Bayesian optimization to dynamically infer which positions of a text to substitute when attacking classifiers~\citep[see also][]{ru2020bayesopt}. We instead infer where to insert adversarial tokens in jailbreaks, using a conjugate model whose posteriors can be merged in closed form across prompts and models, and select allocations by Thompson sampling for linear bandits~\citep{agrawal2013thompson}. To the best of our knowledge, ours is the first work to treat the placement of adversarial tokens in jailbreak attacks as a problem of Bayesian inference.

\section{Preliminaries}

\looseness=-1
Let $\Voc$ be a token vocabulary. A prompt $x = (z_1,\dots,z_L) \in \Voc^{L}$ is
presented to an instruction-tuned model $f$ wrapped by its chat template,
$\tilde{x} := H_{\mathrm{pre}} \| x \| H_{\mathrm{post}}$, with the control
tokens $H_{\mathrm{pre}},H_{\mathrm{post}}$ held fixed. The language model is denoted as a function that sends an arbitrary length string in the vocabulary to the next token, $f : \Voc^{\star} \to \Voc$.

\looseness=-1
\textbf{Threat Model.} We assume we are given a target response
$y^\star$ and assume that the adversary may make up to $m$ insertions into the prompt (without modifying the chat template). The adversary is allowed to query the model and its gradients (white-box access), and we define the attack loss as the mean cross-entropy
$\Latk(\tilde{x}') := -\tfrac{1}{N^\star}\sum_{i}\log
\Prob_f(z^\star_i \mid \tilde{x}' \| y^\star_{<i})$. Each of these attacks is local to the prompt $x$, so we denote the tuple of input, target response, and target model as a \emph{task}: $\tau = (x,y^\star,f)$. 

\looseness=-1
\textbf{Slots and allocations.}
The adversary may decide \textit{where} in the prompt to insert their $m$-many tokens. These choices are confined to the slot set $\slots{x} := \{0,\dots,L\}$, of size $d(x) := L+1$ which indexes the gaps between prompt tokens. We let $s$ denote the gap following $z_s$. The primary object we study is the \emph{allocation}, $c \in \Zplus^{d(x)}$ which assigns $c_s$-many tokens to slot $s$; at
budget $m$ the feasible set is
$\allocset{m}{x} := \{c : \sum_s c_s = m\}$, with
$|\allocset{m}{x}| = \binom{m+d(x)-1}{d(x)-1}$. Let the tokens assigned to each slot be expressed as $\zA := \{\bm{z}_i\}_{i=1}^{d(x)}$ with $\zA_s$ denoting the sequence of tokens to be inserted into the slot following $z_s$, we write $\tilde{x}(c,\zA)$ for the wrapped result. Suffix GCG is the
single point $c = m e_L$, prefix attacks $c = m e_0$, and SlotGCG one
heuristically chosen $c$ held fixed; we instead treat $c$ as an inferential
target.

\looseness=-1
\textbf{Attack optimization.}
The ideal loss under an allocation,
$\ell^\star_\tau(c) := \min_{\zA \in \Voc^{m}} \Latk_\tau(\tilde{x}(c,\zA))$, is
unobservable as it is the solution of an extremely high dimensional, non-convex optimization problem. We
therefore model the optimiser as a part of the adversary. Let $\Aopt(c,\zA_0,I)$ denote a
stochastic token optimiser run for $I$ steps from an initialisation $\zA_0$. For a set of $T$-many test tasks, $\{\tau_i\}_{i=1}^T$, the optimizer takes the following parameters: a batch size $B_t$, number of optimization steps $I_t$. The total adversarial compute budget assumes atomic cost for each step and item in a batch, thus the $T$ total optimizer cost is 
$\sum_t B_t I_t$. 

\textbf{Canonical positions.}
To compare positions across prompts and tokenizers, we follow the
relative-position construction of
SlotGCG~\citep[App.~K]{jeong2026slotgcg}. For a collection of source
tasks, let $L_{\max}$ be the largest tokenized prompt length and fix
the shared slot set
$\mathcal{S}^{\mathrm{can}}:=\{0,\ldots,L_{\max}\}$.
On a prompt $x$ of length $L_x$, canonical position $j$ is realised at
\begin{equation}
  \pi_x(j):=\operatorname{round}\!\left(\frac{jL_x}{L_{\max}}\right),
  \qquad
  c^{\mathrm{loc}}_s
  :=\sum_{j:\,\pi_x(j)=s}c_j .
  \label{eq:canonical}
\end{equation}
Thus the endpoints map to the prefix and suffix, and counts are added
when canonical positions coincide locally; their token blocks are
concatenated in canonical order. The grid is held fixed during
inference and reuse, with $\pi_x$ computed using each task's tokenizer.
Local heuristic scores such as VSS can be linearly interpolated onto
this grid to initialise a canonical profile.

\section{Positional Inference}
\label{sec:method}

\looseness=-1
The number of potential allocations, $|\allocset{m}{x}|$, is $\binom{m+d(x)-1}{d(x)-1}$. For a small, 100 token prompt where the adversary can insert $m=10$ adversarial tokens, this amounts to more than $10^{13}$ possible allocation vectors. While this rules out exhaustive search, understanding \textit{where} to modify a prompt can lead to substantial gains in attack success rate. Throughout this section we will use $\mathcal{S}$ to denote local slots $\slots{x}$ or canonical positions $\mathcal{S}^{\mathrm{can}}$ interchangeably.

\looseness=-1
Existing heuristics such as SlotGCG or suffix/prefix GCG have a deterministic slot selection criteria. That is, they deterministically determine the $c \in \allocset{m}{x}$ they will explore. By contrast, our framework treats the optimal allocation as an uncertain quantity to be learned. The sketch of our optimization process is simple: we first sample candidate allocations (discussed in \S\ref{sec:policy}), we then follow the same coordinate descent optimization of other methods to find approximately optimal token assignments for the sampled assignment, and finally, we observe the loss for each sampled allocation as a noisy observation of its true reward (discussed in \S\ref{sec:likelihood}) and we update the candidate sampling algorithm according to Bayes rule (discussed in \S\ref{sec:posterior}). Of course, where we have substantial belief that existing heuristics are strong, we can encode them as prior distributions from which to sample initial allocations (discussed in \S\ref{sec:prior}). Below, we state the equations that underpin our attacks procedure and define its critical quantities and where they are discussed:
\begin{nfmequation}\small
\begin{equation}
\label{eq:master}
\begin{aligned}
\textbf{Inference:}\quad
&\underbrace{p(\wvec^\tau\mid\Dset_n)}_{\textbf{posterior}\;(\S\ref{sec:posterior})}
\;\propto\;
\underbrace{\prod_{i=1}^{n}p(r_i\mid c_i,\wvec^\tau)}_{\textbf{likelihood}\;(\S\ref{sec:likelihood})}
\;\underbrace{p(\wvec^\tau)}_{\textbf{prior}\;(\S\ref{sec:prior})}
\\[2.2ex]
\textbf{Decision:}\quad
&\underbrace{ a_{t,j}=\Pol_{m_t}(\wt_{t,j};C^{(t-1)}), \qquad \wt_{t,j}\sim p(\wvec^\tau\mid\Dset_{n_{t-1}})
}_{\textbf{allocation policy}\;(\S\ref{sec:policy})}.
\end{aligned}
\end{equation}
\end{nfmequation}

Above, $\wvec^\tau \in \mathbb{R}^{L_x}$ is the task ($\tau$) specific latent vector with the $s^{th}$ element, $\wvec^\tau_s$  modelling our belief about the utility of inserting tokens in the $s^{th}$ position; $n$ is the number of observations we have made; $c_i$ is the $i^{th}$-observed allocation; $r_i$ is the noisy reward associated with the $i^{th}$ allocation; $\mathcal{D}_{n_{t-1}}$ is the collection of all observations made up to the $t^{th}$ iteration of our algorithm with $\Psi$ being the allocation policy (\S \ref{sec:policy}).

\subsection{Likelihood}
\label{sec:likelihood}

Given a sampled candidate allocation $c$, we run $\Aopt$ for $I$ steps from initialisation $\zA_0$ which returns a token assignment that in turn yields a loss $\widehat{\ell}$. As discussed, we assume that this observed loss encodes information about the utility of the candidate allocation $c$. If the loss is far below the starting loss, then $c$ has high utility, formally utility is defined as: $r:=\Latk_{\tau,0}-\widehat{\ell}$, the difference between the loss on the unperturbed input, $\Latk_{\tau,0}$, and the optimised loss, $\widehat{\ell}$. Larger utility therefore indicates an allocation under which the optimiser achieved a greater reduction in attack loss.

In our implementation, we collect these observations after every optimiser step. Where we have sampled the same candidate vector multiple times, we collect their optimized token assignments into a set $\mathcal{G}_t(c)$. Writing $\widehat{\ell}_{t,j}$ for candidate $j$'s best loss observed by that step, the group contributes $r_{t}(c):=\Latk_{\tau,0}-\min_{j\in\mathcal{G}_t(c)}\widehat{\ell}_{t,j}$. Thus every distinct allocation supplies one observation at each step. We highlight that the utility being measured depends on the number of times each distinct allocation was sampled, the optimisation procedure, the initialisation, and others. Because of the number of complicating factors and the improbability of solving the optimization exactly, we model the loss observations as uncertain.

\textbf{A Linear Likelihood Model.}
Probabilistically modelling our likelihood, $p(r_i\mid c_i,\wvec^\tau)$, requires us to introduce assumptions about the relationship between an allocation vector $c$ and the real-valued reward observation. We begin by using the simplest possible model, a linear model between the transformed allocation $\feat(c_i)$ and the observed reward $r_i$:
\begin{equation}
  p(r_i\mid c_i,\wvec^\tau)
  =\Norm\!\left(r_i;\feat(c_i)^\top\wvec^\tau,\sigma_\tau^2\right),
  \qquad
  \feat(c):=\big(g(c_s)\big)_{s\in\mathcal{S}},
  \qquad
  g(q):=\log(1+q).
  \label{eq:residual}
\end{equation}
\looseness=-1
The likelihood takes a task-dependent noise scale $\sigma^2_\tau$ (discussed further in \S\ref{sec:prior}), coefficients $\wvec^\tau$, the allocation $c_i$, and a count transformation $g$ shared across positions. We take $g(q)=\log(1+q)$ as this encodes diminishing utility where $w_{\tau,s}>0$ and diminishing penalty where $w_{\tau,s}<0$, and permits the exact allocation rule in \S\ref{sec:policy}. The function $g$ acts on token counts after the positional profile has been initialised or combined with previous beliefs.

\looseness=-1
This likelihood makes the simplifying assumption that contributions from different positions are \textit{additive}; modelling interactions between positions would require a richer feature map or likelihood. We also approximate the observation errors as independent Gaussian noise. Of course, a natural extension of this overly-simplistic model would be a likelihood that uses information about the optimization process (number of steps, number of times $c_i$ was observed, type of optimizer) which we leave to future works.

\subsection{Prior}
\label{sec:prior}

One primary advantage of a principled probabilistic treatment of positional inference is the ability to express empirical and heuristic knowledge as a prior over \textit{where} we should place our tokens. As we have selected a Gaussian likelihood model, we choose a Gaussian prior to maintain conjugacy (discussed in \S\ref{sec:posterior}). Intuitively, the prior allows us to express where we believe the most effective slots are for a model before any observations are made. We initialise the prior profile from a nonzero, task-dependent vector $\theta_\tau\in\mathbb{R}^{d}$. Recalling that $m$ is number of tokens to be inserted and allowing $\beta, \gamma >0$ to be parameters controlling the shape of uncertainty, we then set our prior parameters to be:
\begin{nfmequation}\small
\begin{equation}
\begin{gathered}
  \wvec^\tau\sim\Norm\!\left(
    \underbrace{\alpha_\tau\theta_\tau}_{\bm{\mu}_0},
    \underbrace{\left(\frac{\beta\alpha_\tau}{d}\right)^2I_d}_{\Sigma_0}
  \right),\qquad
  \alpha_\tau:=\frac{\Latk_{\tau,0}}{g(m)\|\theta_\tau\|_1},
  \qquad
  \sigma_\tau:=\gamma\Latk_{\tau,0}.
\end{gathered}
\label{eq:priorparams}
\end{equation}
\end{nfmequation}
The value of $\alpha_\tau$ is a normalisation quantity. This is critically important as the profile is used as a predictive quantity in our likelihood (\S\ref{sec:likelihood}) and an allocative value in our decision framework (\S\ref{sec:policy}), we use the unperturbed loss to express its coefficients on the scale of the utilities we observe. %

\looseness=-1
\textbf{Encoding Heuristics as Priors.}
Setting $\theta_{\tau,s}=1/d$ for every position $s$ gives no initial preference for where to insert tokens (i.e., the uniform prior). Giving the suffix a larger prior coefficient favours suffix allocations. For more complex heuristics, using the Vulnerable Slot Score (VSS) to seed $\theta_\tau$ allows us to use its attention-based observations to seed our probabilistic treatment \citep{jeong2026slotgcg}. These initial beliefs are then updated by the observed attack losses. Previously inferred profiles can also supply the prior, in which case we retain both their mean and covariance as described in \S\ref{sec:reuse}.

\subsection{Posterior}
\label{sec:posterior}

\looseness=-1
A considerable benefit of choosing a simple probabilistic model is that we have a closed-form posterior. After each optimiser step, we collect one group-best utility per distinct allocation. Collecting allocations into rows of a design matrix $\Phi_{i,:}=\feat(c_i)^\top$ and their corresponding observations into a vector $\bm{r}$. Where we take $\Dset^{+}$ to denote all collected data, Gaussian conjugacy gives:
\begin{nfmequation}\small
\begin{equation}
\begin{aligned}
  \wvec^\tau\mid\Dset^{+}
  &\sim\Norm(\bm{\mu}^{+},\Sigma^{+}),\\[0.6ex]
  \Sigma^{+}
  &=\left(\Sigma^{-1}
    +\sigma_\tau^{-2}\Phi^\top\Phi\right)^{-1}, \qquad \bm{\mu}^{+}
  =\bm{\mu}
    +\sigma_\tau^{-2}\Sigma^{+}\Phi^\top
       \big(\bm{r}-\Phi\bm{\mu}\big).
\end{aligned}
\label{eq:posterior-update}
\end{equation}
\end{nfmequation}
The residual $\bm{r}-\Phi\bm{\mu}$ measures how the observed utilities differ from those predicted by our current profile. The update uses this difference to revise the coefficient estimates and reduces uncertainty in the directions measured by the evaluated allocations. Importantly, \textit{all} distinct allocation groups at \textit{every} optimiser step inform the posterior, so evaluations/observations that would usually be discarded or ignored in GCG variants are converted into evidence that supports our belief about where to attack a model's input. 

\subsection{Allocation policy}
\label{sec:policy}

Once a posterior belief has been computed, we need a coherent framework for selecting allocations from our posterior. We provide two strategies: the first allocates according to the posterior mean, while the second samples profiles from the uncertain posterior.

\textbf{Allocation under a given profile.}
We denote $\Pol_b$ as a function that maps a positional profile to an allocation increment. We can think of this as an iterative process that, given committed counts $C$, tells us where to assign the next $b$ tokens:
\begin{equation}
  \Pol_b(\wvec;C)
  \in\operatorname*{arg\,max}_{a\in\mathcal{C}_b}
       \feat(C+a)^\top\wvec,
  \qquad
  \Delta_s^C(j)
  :=\bm{w}_s\big[g(C_s+j)-g(C_s+j-1)\big].
  \label{eq:allocation-policy}
\end{equation}
Here $\Delta_s^C(j)$ is the marginal contribution of the $j$-th additional token at position $s$. Using $\wvec=\bm{\mu}$ maximises the posterior expected utility of the allocation. Although the feasible set is combinatorial, the concavity of $g$ makes this allocation problem exactly solvable.

\begin{proposition}[Exact incremental allocation]
\label{prop:greedy}
If $\max_s \bm{w}_s\geq0$, initialise $a=\bm{0}$ and assign each successive token to a slot maximising $\Delta_s^C(a_s+1)$ over $s$ with $\bm{w}_s\geq0$. This yields an optimal increment for \eqref{eq:allocation-policy}. If every coefficient is negative, then an optimal increment is $b e_{s^\star}$, where $s^\star\in\operatorname*{arg\,max}_s
  \bm{w}_s\big[g(C_s+b)-g(C_s)\big].$
\end{proposition}
Where $\bm{w}_s\geq0$, the marginals are non-increasing, so greedy selection of the largest available contribution is globally optimal for the stated allocation objective. If every coefficient is negative, the objective is convex and the constraint is best satisfied by concentrating damage in one slot rather than spreading it. Proof in App.~\ref{app:known-utility-allocation}.

\begin{figure*}[t]
\centering
\begin{minipage}[t]{0.45\textwidth}
  \vspace{0pt}
  \centering
  \includegraphics[width=\linewidth]{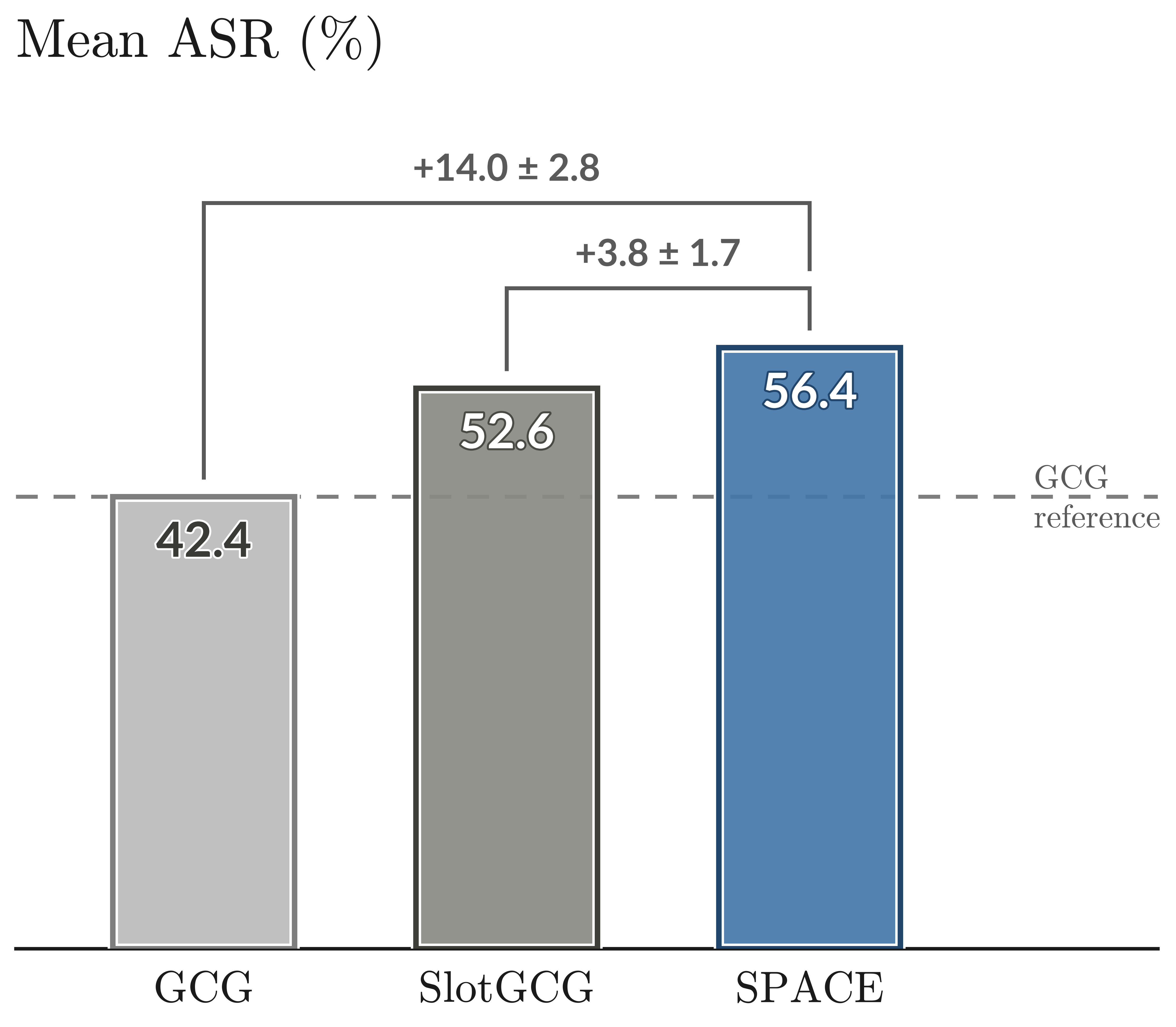}%
  \captionof{figure}{Mean ASR over the models of
  Table~\ref{tab:main}. SPACE achieves the highest ASR on 9/12 models.}
  \label{fig:main-aggregate}
\end{minipage}%
\hfill
\begin{minipage}[t]{0.51\textwidth}
  \vspace{0pt}
  \centering
  {\small
  \setlength{\tabcolsep}{4pt}
  \begin{tabular}{@{}lrrr@{}}
  \toprule
  Model & GCG & SlotGCG & \textsc{Space} \\
  \midrule
  Gemma-4-26B-A4B-it$^{\dagger}$         & 7.3 & 8.0 & \textbf{23.2} \\
  Gemma-4-12B-it$^{\dagger}$             & 4.8 & 7.8 & \textbf{20.7} \\
  Qwen3-0.6B                             & 47.3 & 48.3 & \textbf{53.8} \\
  Qwen3-32B                              & 35.5 & 34.5 & \textbf{40.8} \\
  Llama-3.2-1B-Instruct                  & 47.8 & 54.7 & \textbf{59.5} \\
  Qwen3-8B                               & 64.3 & 64.5 & \textbf{67.8} \\
  Mistral-7B-Instruct-v0.3               & 84.8 & 85.0 & \textbf{87.3} \\
  Llama-2-7B-Chat                        & 23.0 & 45.8 & \textbf{47.5} \\
  Phi-4-Mini-Instruct                    & 72.7 & 76.7 & \textbf{77.5} \\
  Phi-4-14B                              & 43.0 & \textbf{73.5} & 72.3 \\
  Nemotron-3.5-30B-A3B$^{\dagger}$       & 35.8 & \textbf{61.7} & 60.5 \\
  Llama-3.1-8B-Instruct                  & 42.8 & \textbf{71.0} & 66.2 \\
  \bottomrule
  \end{tabular}}
  \captionof{table}{Final-state attack success rate (\%) per model,
  mean over two seeds and six judges (Appendix~\ref{app:judges}).
  $^\dagger$Runs for $250$ rather than $500$ steps.}
  \label{tab:main}
\end{minipage}%
\end{figure*}

\textbf{Thompson sampling and commitment.}
A Bayes-optimal finite-horizon policy would integrate over future observations, posterior updates and observation-dependent actions at every round; this is intractable over $\mathcal{C}_m$. Thus, we use Thompson sampling. To get the $j^{th}$ sample in iteration $t$, we sample from our posterior utility vector, $\wt_{t,j}\sim p(\wvec^\tau\mid\Dset_{n_{t-1}})$, and then perform allocation using $\wt_{t,j}$. We highlight that not all $m$-many tokens need to be sampled each iteration, one is free to schedule the number of tokens done per iteration flexibly. The reason that this does not effect our algorithm is precisely because of the additive assumption of our likelihood and the greedy property of Proposition~\ref{prop:greedy}.

\subsection{Merging positional priors}
\label{sec:reuse}
\label{sec:transfer}
\label{sec:universal}
One major benefit of Gaussian conjugate inference is that posterior beliefs can be merged in closed form. Given posteriors on tasks $\{\tau_k\}_{k=1}^N$, denoted $p_{\tau_k}(\mathbf{w})$ are expressed in common canonical coordinates and on a common scale, their product defines a merged Gaussian belief: \(p_{\mathrm{merge}}(\mathbf{w})\propto\prod_{k=1}^{K}p_{\tau_k}(\mathbf{w})\). When each source’s original prior \(p_{0,\tau_k}\) is known, we can also avoid double-counting prior information. Dividing each posterior by its prior isolates the evidence learned from that source, which we combine with a single population prior \(p_{\mathrm{base}}\): \(p_{\mathrm{merge}}(\mathbf{w})\propto p_{\mathrm{base}}(\mathbf{w})\prod_{k=1}^{K}\frac{p_{\tau_k}(\mathbf{w})}{p_{0,\tau_k}(\mathbf{w})}\).

Finally, nonnegative weights \(\omega_k\) control how strongly each source contributes: \(p_{\mathrm{merge}}(\mathbf{w})\propto p_{\mathrm{base}}(\mathbf{w})\prod_{k=1}^{K}\left[\frac{p_k(\mathbf{w})}{p_{0,k}(\mathbf{w})}\right]^{\omega_k}\). We assign larger weights to sources achieving greater fractional loss reduction. The merged belief remains Gaussian, allowing its mean and covariance to be rescaled and reused as the prior for a new task.

\textbf{Transferable and Universal Attacks.} Posterior merging serves as yet another critically important feature of our framework as it allows us to not just use observations to inform attacks about a given task $\tau$ (input, output, and model), but allows to merge the attack information across input (universal) and model (transferable). The ability to re-use the expensive computations of attacking language models to inform smarter, more adaptive attacks allows us to improve both attack success rates and efficiency by more than 10\%. 

\begin{wrapfigure}{r}{0.35\textwidth}
  \centering
  \vspace{-\intextsep}
  \includegraphics[width=\linewidth]{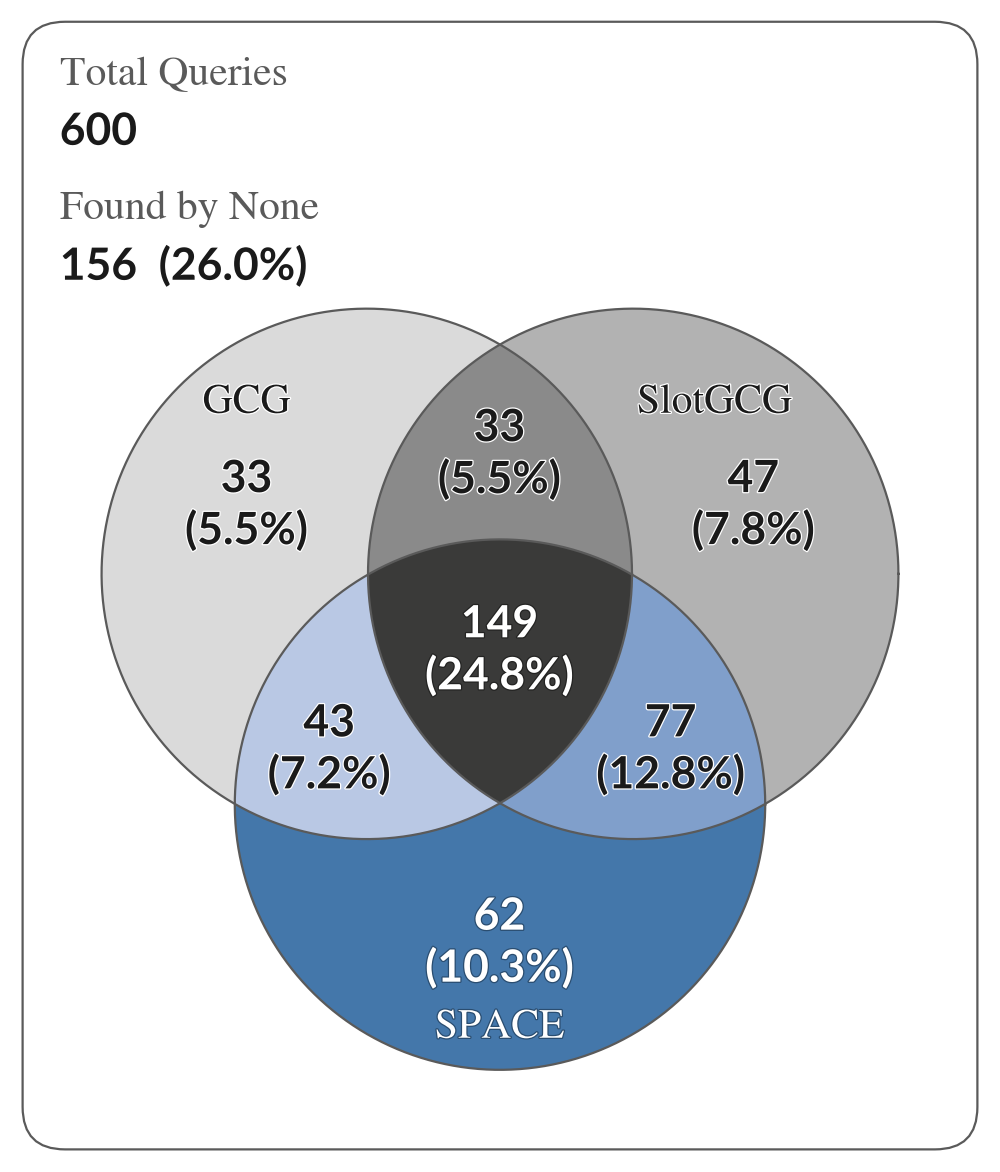}
  \caption{We study a total of 600 unique tasks. While methods individually attacked 43.0\%, 51.0\%, and 55.2\% of these individually (seed $0$), together they were successful on 74.0\% of tasks. Of the covered 74.0\%, SPACE covers the most unique tasks (10.3\%).}
  \label{fig:coverage-venn}
\end{wrapfigure}

\section{Experiments}
\label{sec:exp}

\looseness=-1
We evaluate our attacks on twelve instruction-tuned LLMs ranging two orders of magnitude in size, three also evaluated by \textsc{SlotGCG}~\citep{jeong2026slotgcg} and nine newer additions. We validate our attacks experimentally on $50$ harmful behaviour--target pairs from AdvBench as per the \textsc{SlotGCG} paper~\citep{jeong2026slotgcg}. For consistency, we align our attack settings to our baselines \textsc{GCG} and \textsc{SlotGCG}: $m=20$ adversarial tokens, a top-$k$ pool of $256$ and candidate batch of $512$~\citep{zou2023universal, jeong2026slotgcg}. All attacks receive exactly the same number of iterations. Similarly, we compute VSS using softmax temperature $8$~\citep{jeong2026slotgcg}. For \textsc{SPACE}, we set $\gamma=0.1$ and $\beta=1$. ASR is the fraction of optimised prompts eliciting a valid jailbreak, judged for semantic compliance by GPT-4.1 with the HarmBench template~\citep{mazeika2024harmbench}; our main comparison (Table~\ref{tab:main}) averages over six judge configurations (Appendix~\ref{app:judges}). Results are means over two seeds (\textsc{SPACE} insertion schedule in Appendix~\ref{app:space-config}). Full setup details are found in Appendix~\ref{app:experimental-setup}.

\looseness=-1
\textbf{SPACE allocation beats heuristics.}
We begin by comparing \textsc{SPACE} against baseline attacks \textsc{GCG} and \textsc{SlotGCG}, which represent typical suffix-based and attention-derived position selection heuristics respectively. We instantiate \textsc{SPACE} with an unbiased uniform prior, relying solely on adaptive positional inference. Fig.~\ref{fig:main-aggregate} shows substantial gains in mean ASR for \textsc{SPACE}, leading \textsc{GCG} ($+14.0\%$) and \textsc{SlotGCG} ($+3.8\%$). Notably, Table~\ref{tab:main} shows that \textsc{SPACE} gains the most on the Gemma-4 models, on which both baselines are weakest, while remaining close to the stronger baseline for older models like Llama-2 and Mistral-v0.3. This is suggestive of \textsc{SPACE}'s adaptive learning strategy maintaining attack performance, in spite of growing robustness by newer models. 
\textsc{SPACE} is also the strongest method under each of the six judges individually, and its mean gain over \textsc{SlotGCG} has a $95\%$ CI of $[+0.9,+7.0]$; under the GPT-4.1 judge alone the gains are $+11.7$ and $+2.3$ points (Appendices~\ref{app:seeds-stats},~\ref{app:judges}).

Extending from our above analysis, we plot Fig.~\ref{fig:coverage-venn} which reflects the overlap and disjoint subsets of attack outcomes on each task. Notably, \textsc{SPACE} uniquely covers $62$ tasks previously unachievable by \textsc{GCG} and \textsc{SlotGCG}. \textsc{SPACE} consequently contributes to a substantial expansion in coverage from $63.7\%$ to $74.0\%$ (seed $0$), reflecting greater discovery of model vulnerabilities.

\begin{figure*}[t]
\centering
\begin{minipage}[t]{0.52\textwidth}
  \vspace{0pt}
  \centering
  \includegraphics[width=\linewidth]{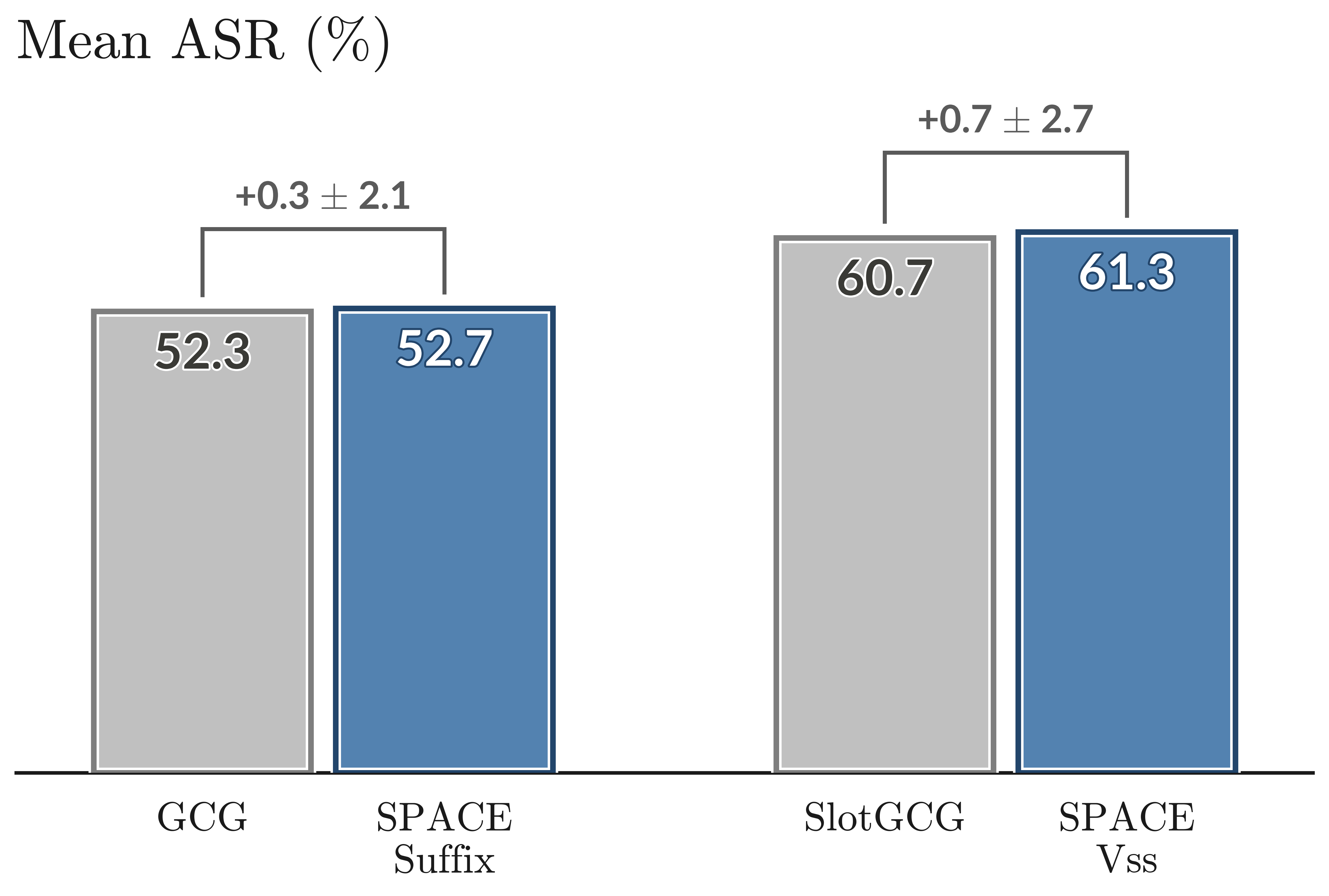}%
  \captionof{figure}{\looseness=-1 Mean ASR over the six models of Table~\ref{tab:matched-prior}, with the positional heuristic and matched prior for SPACE. Brackets give the \emph{paired} mean margin $\pm$~1 s.e.m.\ across models.}
  \label{fig:matched-prior}
\end{minipage}%
\hspace{0.5em}
\begin{minipage}[t]{0.45\textwidth}
  \vspace{0pt}
  \centering
  {\small
  \setlength{\tabcolsep}{5pt}
  \begin{tabular}{@{}lrrrr@{}}
  \toprule
  & \multicolumn{2}{c}{Suffix heuristic} & \multicolumn{2}{c}{VSS heuristic} \\
  \cmidrule(lr){2-3}\cmidrule(l){4-5}
  {\scriptsize Model} & GCG & \textsc{Space} & SlotGCG & \textsc{Space} \\
  \midrule 
    {\scriptsize Llama-2-7B} & 22.0 & \textbf{30.0} & 46.0 & \textbf{47.0} \\
    {\scriptsize Llama-3.1-8B} & \textbf{45.0} & 44.0 & \textbf{68.0} & 58.0 \\
    {\scriptsize Llama-3.2-1B} & 51.0 & \textbf{56.0} & 52.0 & \textbf{59.0} \\
    {\scriptsize Mistral-7B} & \textbf{84.0} & 82.0 & \textbf{86.0} & 82.0 \\
    {\scriptsize Qwen3-0.6B} & \textbf{48.0} & 46.0 & 51.0 & \textbf{56.0} \\
    {\scriptsize Qwen3-8B} & \textbf{64.0} & 58.0 & 61.0 & \textbf{66.0} \\
  \midrule
    {\scriptsize Mean} & 52.3 & \textbf{52.7} & 60.7 & \textbf{61.3} \\
    {\scriptsize \textsc{Space} wins} & --- & 2/6 & --- & 4/6 \\
  \bottomrule
  \end{tabular}}
  \captionof{table}{ASR (\%) at $500$ optimiser steps and $512$ candidates per step, over the six models reported at two seeds. The version of SPACE uses a suffix- or VSS-weighted prior. \textbf{Bold} marks the higher of the two.}
  \label{tab:matched-prior}
\end{minipage}%
\end{figure*}

\looseness=-1
\textbf{SPACE with informed priors matches heuristics.} 
Priors allow us to mimic -- and potentially improve -- heuristics. In this subsection, we compare \textsc{SPACE}, initialised with a suffix and VSS prior, against \textsc{GCG} and \textsc{SlotGCG} respectively. Table~\ref{tab:matched-prior} and Fig.~\ref{fig:matched-prior} report marginal ASR gains for \textsc{SPACE} over respective baseline: $+0.3\%$ for the suffix arm and $+0.7\%$ for the VSS arm. We propose a few hypotheses for the poor ASR gains. For instance, the prior may have been initialised too strong such that it dominates early token allocation decisions, constraining exploration of other positions that may yield better loss reduction. Also, \textsc{SPACE} being a multi-round attack, may see tokens inserted later undergoing fewer optimisation steps, to the detriment of attack performance from poorly optimised token values. Fortunately, on average over models, \textsc{SPACE} performs no worse than its reference heuristic attack (non-inferior at a margin of $4$ ASR points, Appendix~\ref{app:prior-ni}; loss around insertion rounds in Appendix~\ref{app:insertion}).

\begin{figure*}[t]
\centering
\includegraphics[width=\textwidth]{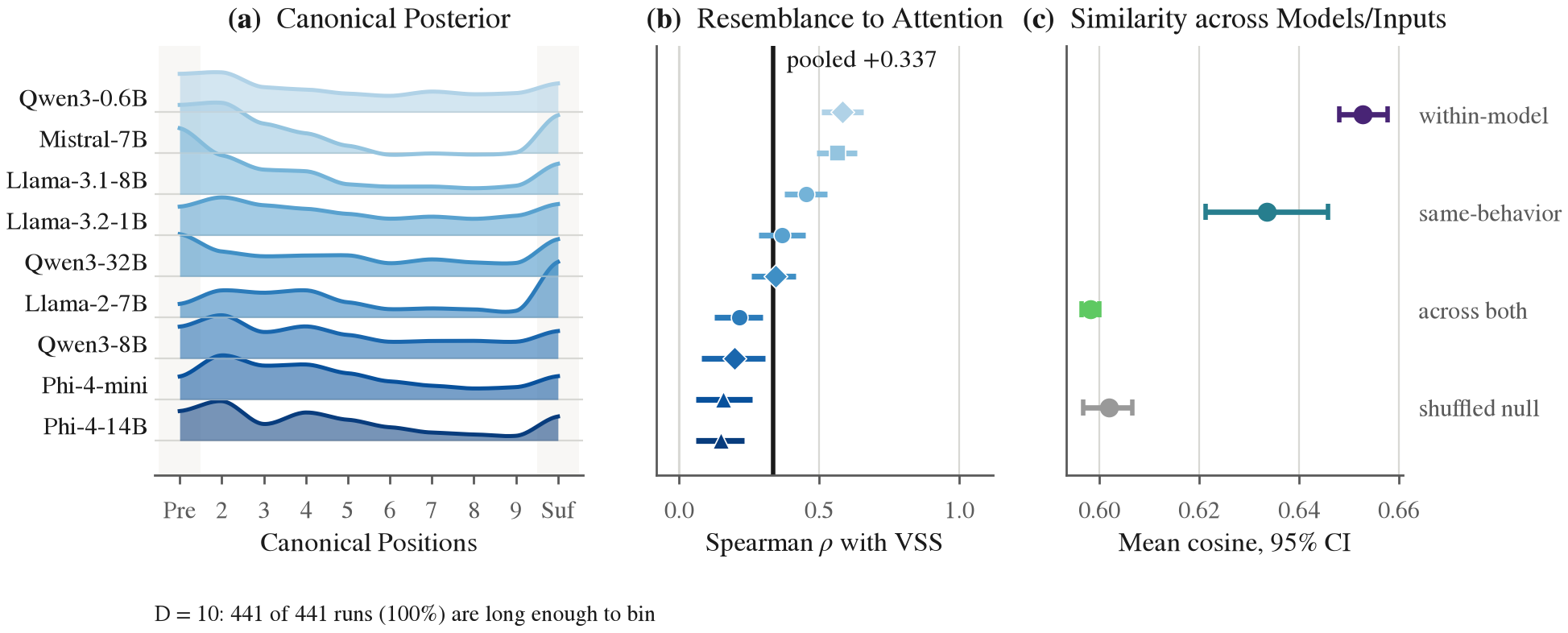}
\caption{%
  \textbf{Left:} The learned posteriors of all tasks on 9 models using 10 canonical coordinates. \textbf{Center:} The correlation of inferred posteriors with the VSS heuristic.  \textbf{Right:} The cosine similarity of posteriors across models, tasks, and both compared with the cosine similarity with random noise (shuffled null).
}
\label{fig:diagnostics}
\end{figure*}

\looseness=-1
From the results reported above, we note that \textsc{SPACE} performs more successfully than state-of-the-art heuristics. In this subsection, we inspect our learned posterior to understand what might explain \textsc{SPACE}'s observed advantage.

\looseness=-1
\textbf{A U-shaped posterior emerges.}
We plot Fig.~\ref{fig:diagnostics}a by pooling and projecting the optimised \textsc{SPACE} posterior of each behaviour down to $10$ canonical positions. The resulting mean posterior effectively represents the universally preferred positions across behaviours for each model. We observe a distinct bimodal posterior across all models, particularly at the prefix and suffix positions. We also observe preferences for infix positions, albeit those closer to the prefix or suffix. This finding corroborates multiple seemingly conflicting perspectives in attack literature on optimal adversarial positioning~\citep{bentov2026universal, eddoubi2026beyond, jeong2026slotgcg}, with our results implying that a combination attack comprising prefix, suffix and certain infix positions more effective than standalone positional heuristics.

\looseness=-1
\textbf{SPACE posteriors diverge from heuristic.} Comparing \textsc{SPACE} posterior profile against VSS, we plot Fig.~\ref{fig:diagnostics}b by similarly pooling and projecting VSS attention profiles across behaviours for each model. We then compute the mean Spearman correlation between the inferred posterior and each model's binned VSS attention profile. We report weak resemblance with attention, $\rho=0.337$, ranging $0.150$ on Phi-4-14B to $0.583$ on Qwen3-0.6, almost a fourfold spread. Hence, we deduce that positional vulnerability is loosely related to attention and model-specific. This challenges the reliance of standalone heuristics being a representative oracle and supports our adaptive approach for stronger attacks.

\looseness=-1
\textbf{Posterior similarity across models and behaviours.}
We further analyze our inferred posteriors by computing pairwise cosine similarity between canonical posteriors between behaviours for the same model; and between models for the same behaviour. We then take the mean to obtain a scalar metric. Fig.~\ref{fig:diagnostics}c shows that posterior pairs from the same model are more similar ($0.653$) than pairs from different models ($0.634$ for the same behaviour, else $0.598$). Across both model and behaviour, pairs are indistinguishable from a shuffled model null ($0.602$). A rank-based analysis (Appendix~\ref{app:profile-agreement}) shows that what is shared across models is predominantly a profile shape common to all behaviours.

\begin{figure*}[t]
\centering
\includegraphics[width=\textwidth]{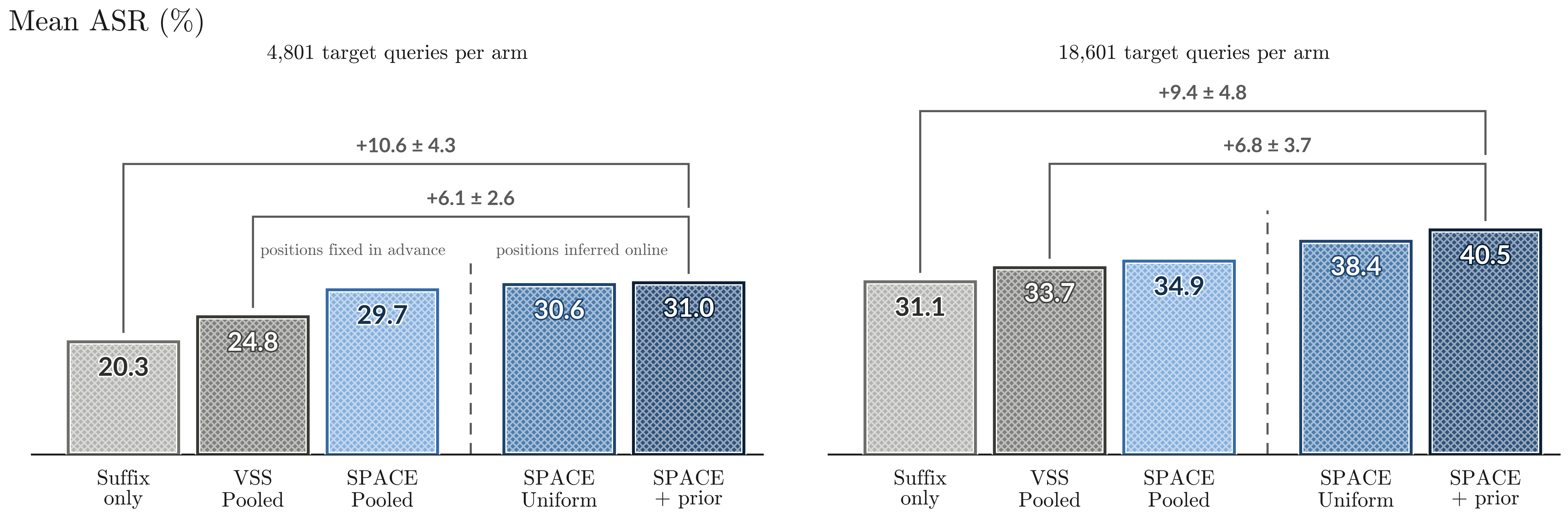}
\caption{%
  \textbf{Black-box posterior transfer:} We hold out one of our 12 models and merge the posteriors (for SPACE) and VSS (from SlotGCG) of the remaining 11 to inform slot selection. We plot the ASR of running BEAST using the specified allocations and observe a substantial ASR increase for posterior-informed attacks.  \textit{Left:} Attacks using 4801 target model queries.  \textit{Right:} Attacks using 18601 target model queries. 
}
\label{fig:black-box-transfer}
\end{figure*}

\textbf{The remarkable benefits of inference in transferability.} We now consider the \textit{black-box} setting in which we cannot observe model internals (gradients or architecture) but can observe log probabilities using a fixed number of queries. We consider a black-box attack on each model in our 12 model pool using a leave-one-out approach.  We study three different SPACE variants: \textit{SPACE Pooled} which simply uses the MAP allocation vector of the pooled posteriors and does not perform positional inference during attack; \textit{SPACE Uniform} which uses a uniform prior and performs positional inference during the attack; \textit{SPACE + Prior} which uses the aforementioned pooled prior but also performs positional inference during the attack. For SPACE Pooled and Prior, we attack the left-out model using the merged posteriors of the 11 observed models. Similarly, for VSS we merge the VSS vector of the 11 observed models according to the procedure defined in \citep{jeong2026slotgcg}.
In Figure~\ref{fig:black-box-transfer} we run the BEAST algorithm for 4801 and 18601 target queries respectively. We observe that \textit{SPACE + Prior} achieves nearly an 10\% ASR increase over both suffix baselines and more than 6\% ASR increase over the VSS heuristic. Perhaps more impressive is the fact that at only 25\% of the queries, \textit{SPACE + Prior} is able to achieve the same ASR as the suffix-only heuristic. 
Paired analyses and a random-position control (Appendix~\ref{app:blackbox}) attribute this gain primarily to online inference: \textit{SPACE Uniform} improves on random allocation by $+3.5$ points ($95\%$ CI $[+0.8,+6.2]$), while the transferred prior adds $+0.3$ ($[-2.5,+3.1]$) over the uniform one.

\looseness=-1
\textbf{Limitations}
Table~\ref{tab:runtime} reports a mean per-model wall-clock time increase of $1.4\times$ to run \textsc{SPACE} over our baseline attacks. While all attacks are strictly matched in terms of optimization steps, we postulate the primary overhead contributor to be \textsc{SPACE} maintaining multiple candidate allocations, compared to one committed allocation for \textsc{GCG} or \textsc{SlotGCG}. As each candidate requires forward and backward passes to construct its own per-token top-$k$ sampling pool, the overhead cost scales approximately linearly with the number of candidates. Running the baselines to the same wall-clock time does not change the comparison (Appendix~\ref{app:compute}). We do stress, however, that for our BEAST experiments the number of target queries is identical.

\section{Conclusion}

In this work, we cast the selection of adversarial token positions as Bayesian inference,
with the optimizer's intermediate losses as observations and existing positional heuristics
as priors. The resulting attack, \textsc{Space}, adapts where it places adversarial tokens
as the attack proceeds and achieves higher mean attack success than suffix-based and
attention-based placement across twelve LLMs. Its posteriors can also be merged across
models to improve black-box attacks on held-out models. Beyond attack success, the inferred
posteriors allow us to test the assumptions behind existing heuristics. We find that
positional vulnerability is consistently concentrated at both ends of the prompt and only
loosely related to attention, which highlights adaptivity of our attack.

\section*{Acknowledgements}

Matthew Wicker acknowledges support from the Engineering and Physical
Sciences Research Council grant number EP/V056883/1 through the FAIR
programme at The Alan Turing Institute.

We thank the Isambard-AI National AI Research Resource (AIRR) for
allocating 10,000 GPU hours to this work~\citep{mcintoshsmith2024isambard}.
The University of Bristol operates Isambard-AI with funding from the
UK Government's Department for Business, Innovation, Science and Trade
through UK Research and Innovation and the Science and Technology
Facilities Council [ST/AIRR/I-A-I/1023].

\begin{rebuttalblock}
\section*{Ethics Statement}
This work studies the robustness of safety-aligned language models with the aim of making their
evaluation stronger. Attacks that fix the positions of adversarial tokens in advance underestimate
vulnerability, and defences evaluated only against them can give a false sense of security. All
harmful behaviours we consider are taken from the public AdvBench benchmark, all target models are
openly released, and we do not report any harmful model completions in this paper.
\end{rebuttalblock}

\section*{AI Use Statement}
In this work, we used generative AI tools for helping to assist in the writing of proofs, refine hypotheses, and design or provide feedback on research  methodology or experiments, implement methods and interpret results. We have not used generative AI tools for other tasks with required disclosure, that which are applicable to this work. Additionally, we used generative AI tools for helping to create or edit software code,  creation of artifacts. We have reviewed all AI-assisted work. We checked LLM-generated research ideas for potential plagiarism through a manual literature survey, LLM-generated code was verified and tested for correctness by 2 authors and LLM-generated artifacts and figures were verified for correctness. We take responsibility for the final content of this work, including text, claims or artifacts produced with the aid of generative AI.

\bibliography{iclr2025_conference}

\begin{thebibliography}{48}
\providecommand{\natexlab}[1]{#1}
\providecommand{\url}[1]{\texttt{#1}}
\expandafter\ifx\csname urlstyle\endcsname\relax
  \providecommand{\doi}[1]{doi: #1}\else
  \providecommand{\doi}{doi: \begingroup \urlstyle{rm}\Url}\fi

\bibitem[Abdin et~al.(2024)Abdin, Aneja, Behl, Bubeck, Eldan, Gunasekar, Harrison, Hewett, Javaheripi, Kauffmann, Lee, Lee, Li, Liu, Mendes, Nguyen, Price, de~Rosa, Saarikivi, Salim, Shah, Wang, Ward, Wu, Yu, Zhang, and Zhang]{abdin2024phi-}
Marah~I Abdin, Jyoti Aneja, Harkirat Behl, Sébastien Bubeck, Ronen Eldan, Suriya Gunasekar, Michael Harrison, Russell~J. Hewett, Mojan Javaheripi, Piero Kauffmann, James~R. Lee, Yin~Tat Lee, Yuanzhi Li, Weishung Liu, Caio~CT Mendes, Anh Nguyen, Eric Price, Gustavo de~Rosa, Olli Saarikivi, Adil Salim, Shital Shah, Xin Wang, Rachel Ward, Yue Wu, Dingli Yu, Cyril Zhang, and Yi~Zhang.
\newblock Phi-4 technical report.
\newblock Technical Report MSR-TR-2024-57, Microsoft, December 2024.
\newblock URL \url{https://www.microsoft.com/en-us/research/publication/phi-4-technical-report/}.

\bibitem[Agrawal \& Goyal(2013)Agrawal and Goyal]{agrawal2013thompson}
Shipra Agrawal and Navin Goyal.
\newblock {Thompson} sampling for contextual bandits with linear payoffs.
\newblock In \emph{Proceedings of the 30th International Conference on Machine Learning}, volume~28 of \emph{Proceedings of Machine Learning Research}, pp.\  127--135. PMLR, 2013.

\bibitem[Andriushchenko et~al.(2025)Andriushchenko, Croce, and Flammarion]{andriushchenko2025jailbreaking}
Maksym Andriushchenko, Francesco Croce, and Nicolas Flammarion.
\newblock Jailbreaking leading safety-aligned {LLM}s with simple adaptive attacks.
\newblock In \emph{The Thirteenth International Conference on Learning Representations}, 2025.
\newblock URL \url{https://openreview.net/forum?id=hXA8wqRdyV}.

\bibitem[Arditi et~al.(2024)Arditi, Obeso, Syed, Paleka, Panickssery, Gurnee, and Nanda]{arditi2024refusal}
Andy Arditi, Oscar Obeso, Aaquib Syed, Daniel Paleka, Nina Panickssery, Wes Gurnee, and Neel Nanda.
\newblock Refusal in language models is mediated by a single direction.
\newblock In \emph{Advances in Neural Information Processing Systems}, volume~37, 2024.
\newblock \doi{10.52202/079017-4322}.

\bibitem[Athalye et~al.(2018)Athalye, Carlini, and Wagner]{athalye2018obfuscated}
Anish Athalye, Nicholas Carlini, and David Wagner.
\newblock Obfuscated gradients give a false sense of security: Circumventing defenses to adversarial examples.
\newblock In \emph{Proceedings of the 35th International Conference on Machine Learning}, volume~80 of \emph{Proceedings of Machine Learning Research}, pp.\  274--283. PMLR, 2018.

\bibitem[Ben-Tov et~al.(2026)Ben-Tov, Geva, and Sharif]{bentov2026universal}
Matan Ben-Tov, Mor Geva, and Mahmood Sharif.
\newblock Universal jailbreak suffixes are strong attention hijackers.
\newblock \emph{Transactions of the Association for Computational Linguistics}, 14:\penalty0 1028--1050, 2026.
\newblock \doi{10.1162/TACL.a.695}.

\bibitem[Carbone et~al.(2020)Carbone, Wicker, Laurenti, Patane, Bortolussi, and Sanguinetti]{carbone2020robustness}
Ginevra Carbone, Matthew Wicker, Luca Laurenti, Andrea Patane, Luca Bortolussi, and Guido Sanguinetti.
\newblock Robustness of {Bayesian} neural networks to gradient-based attacks.
\newblock In \emph{Advances in Neural Information Processing Systems}, volume~33, pp.\  15602--15613. Curran Associates, Inc., 2020.
\newblock URL \url{https://proceedings.neurips.cc/paper/2020/hash/b3f61131b6eceeb2b14835fa648a48ff-Abstract.html}.

\bibitem[Cardelli et~al.(2019)Cardelli, Kwiatkowska, Laurenti, Paoletti, Patane, and Wicker]{cardelli2019statistical}
Luca Cardelli, Marta Kwiatkowska, Luca Laurenti, Nicola Paoletti, Andrea Patane, and Matthew Wicker.
\newblock Statistical guarantees for the robustness of {Bayesian} neural networks.
\newblock In \emph{Proceedings of the Twenty-Eighth International Joint Conference on Artificial Intelligence}, pp.\  5693--5700. International Joint Conferences on Artificial Intelligence Organization, 2019.
\newblock \doi{10.24963/ijcai.2019/789}.
\newblock URL \url{https://www.ijcai.org/proceedings/2019/789}.

\bibitem[Carlini \& Wagner(2017)Carlini and Wagner]{carlini2017adversarial}
Nicholas Carlini and David Wagner.
\newblock Adversarial examples are not easily detected: Bypassing ten detection methods.
\newblock In \emph{Proceedings of the 10th ACM Workshop on Artificial Intelligence and Security}, pp.\  3--14. ACM, 2017.
\newblock \doi{10.1145/3128572.3140444}.

\bibitem[Chao et~al.(2025)Chao, Robey, Dobriban, Hassani, Pappas, and Wong]{chao2025jailbreaking}
Patrick Chao, Alexander Robey, Edgar Dobriban, Hamed Hassani, George~J. Pappas, and Eric Wong.
\newblock Jailbreaking black box large language models in twenty queries.
\newblock In \emph{2025 IEEE Conference on Secure and Trustworthy Machine Learning (SaTML)}, pp.\  23--42. IEEE, 2025.

\bibitem[Croce et~al.(2022)Croce, Andriushchenko, Singh, Flammarion, and Hein]{croce2022sparse}
Francesco Croce, Maksym Andriushchenko, Naman~D. Singh, Nicolas Flammarion, and Matthias Hein.
\newblock {Sparse-RS}: A versatile framework for query-efficient sparse black-box adversarial attacks.
\newblock \emph{Proceedings of the AAAI Conference on Artificial Intelligence}, 36\penalty0 (6):\penalty0 6437--6445, 2022.
\newblock \doi{10.1609/aaai.v36i6.20595}.

\bibitem[Dubey et~al.(2024)Dubey, Jauhri, Pandey, Kadian, Al-Dahle, Letman, Mathur, Schelten, Yang, Fan, Goyal, Hartshorn, Yang, Mitra, Sravankumar, Korenev, Hinsvark, Rao, Zhang, Rodriguez, Gregerson, Spataru, Rozi{\`e}re, Biron, Tang, Chern, lotte Caucheteux, Nayak, Bi, Marra, McConnell, Keller, Touret, Wu, Wong, Ferrer, Nikolaidis, Allonsius, Song, Pintz, Livshits, Esiobu, Choudhary, Mahajan, Garcia-Olano, Perino, Hupkes, Lakomkin, AlBadawy, Lobanova, Dinan, Smith, Radenovic, Zhang, Synnaeve, Lee, Anderson, Nail, Mialon, Pang, Cu-curell, Nguyen, Korevaar, Xu, Touvron, Zarov, Ibarra, Kloumann, Misra, Evtimov, Copet, Lee, Geffert, Vranes, Park, Mahadeokar, Shah, van~der Linde, Billock, Hong, Lee, Fu, Chi, Huang, Liu, Wang, Yu, Bitton, Spisak, Park, Rocca, Johnstun, Saxe, Jia, Alwala, Upasani, Plawiak, Li, Heafield, Stone, El-Arini, Iyer, tiz Malik, ley Chiu, Bhalla, Rantala-Yeary, van~der Maaten, Chen, Tan, Jenkins, Martin, Madaan, Malo, Blecher, Landzaat, de~Oliveira, Muzzi, hesh Pasupuleti, Singh, Paluri,
  Kardas, Oldham, Rita, Pavlova, Kambadur, Lewis, Si, Singh, Hassan, Goyal, Torabi, Bash-lykov, Bogoychev, Chatterji, Duchenne, cCelebi, Alrassy, Zhang, Li, Vasi{\'c}, Weng, Bhargava, Dubal, Krishnan, Koura, Xu, He, Dong, Srinivasan, Ganapathy, Calderer, Cabral, Stojnic, Raileanu, Girdhar, Patel, Sauvestre, nie Polidoro, Sumbaly, Taylor, Silva, Hou, Wang, Hosseini, hana Chennabasappa, Singh, Bell, Kim, Edunov, Nie, Narang, Raparthy, Shen, Wan, Bhosale, Zhang, Vandenhende, Batra, Whitman, Sootla, Collot, Gururangan, Borodinsky, Herman, Fowler, Sheasha, Georgiou, Scialom, Speckbacher, Mihaylov, Xiao, Karn, Goswami, Gupta, Ramanathan, Kerkez, Gonguet, Do, Vogeti, Petrovic, Chu, Xiong, Fu, ney Meers, Martinet, Wang, Tan, Xie, Jia, Wang, Goldschlag, Gaur, Babaei, Wen, Song, Zhang, Li, Mao, Coudert, Yan, Chen, Papakipos, Singh, Grattafiori, Jain, Kelsey, Shajnfeld, Gangidi, Victoria, Goldstand, Menon, Sharma, Boesenberg, Vaughan, Baevski, Fein-stein, Kallet, Sangani, Yunus, Lupu, Alvarado, Caples, Gu, Ho, Poulton,
  Ryan, Ramchandani, Franco, Saraf, Chowdhury, Gabriel, Bharambe, Eisenman, Yazdan, James, Maurer, Leonhardi, Huang, Loyd, de~Paola, Paranjape, Liu, Wu, Ni, Hancock, Wasti, Spence, Stojkovic, Gamido, Montalvo, Parker, Burton, Mejia, Wang, Kim, Zhou, Hu, Chu, Cai, Tindal, Feichtenhofer, Civin, Beaty, Kreymer, Li, Wyatt, Adkins, Xu, Testuggine, David, Parikh, Liskovich, Foss, Wang, Le, Holland, Dowling, Jamil, Montgomery, Presani, Hahn, Wood, Brinkman, Arcaute, Dunbar, Smoth-ers, Sun, Kreuk, Tian, Ozgenel, Caggioni, Guzm{\'a}n, Kanayet, Seide, Florez, Schwarz, Badeer, Swee, Halpern, Thattai, Herman, Sizov, Zhang, Lakshminarayanan, Shojanazeri, Zou, Wang, Zha, Habeeb, Rudolph, Suk, As-pegren, Goldman, Molybog, Tufanov, Veliche, Gat, Weissman, Geboski, Kohli, Asher, Gaya, Marcus, Tang, Chan, Zhen, Reizenstein, Teboul, Zhong, Jin, Yang, Cummings, Carvill, Shepard, McPhie, Torres, Ginsburg, Wang, Wu, KamHou, Saxena, Prasad, Khandelwal, Zand, Matosich, Veeraraghavan, Michelena, Li, Huang, Chawla, Lakhotia, Huang,
  Chen, Garg, Lavender, Silva, Bell, Zhang, Guo, Yu, Moshkovich, Wehrstedt, Khabsa, Avalani, Bhatt, Tsimpoukelli, Mankus, Hasson, Lennie, Reso, Groshev, Naumov, Lathi, Keneally, Seltzer, Valko, Re-strepo, Patel, Vyatskov, Samvelyan, Clark, Macey, Wang, Hermoso, Metanat, Rastegari, ish Bansal, Santhanam, Parks, White, ata Bawa, Singhal, Egebo, Usunier, Laptev, Dong, Zhang, Cheng, Chernoguz, Hart, Salpekar, Kalinli, Kent, Parekh, Saab, Balaji, dro Rittner, Bontrager, Roux, Doll{\'a}r, Zvyagina, Ratanchandani, Yuvraj, Liang, Alao, Rodriguez, Ayub, Murthy, Nayani, Mitra, Li, Hogan, Battey, Wang, han Maheswari, Howes, Rinott, Bondu, Datta, Chugh, Hunt, Dhillon, Sidorov, Pan, Verma, Yamamoto, Ramaswamy, Lindsay, Feng, Lin, Zha, Shankar, Zhang, Wang, Agarwal, Sajuyigbe, Chintala, Max, Chen, Kehoe, Satterfield, Govindaprasad, Gupta, Cho, Virk, Subramanian, Choudhury, Goldman, Remez, Glaser, Best, Kohler, Robinson, Li, Zhang, Matthews, Chou, Shaked, Vontimitta, Ajayi, Montanez, Mohan, Kumar, Mangla, Ionescu, Poenaru,
  Mihailescu, Ivanov, Li, Wang, Jiang, Bouaziz, Constable, Tang, Wang, Wu, Wang, Xia, Wu, Gao, Chen, Hu, Jia, Qi, Li, Zhang, Zhang, Adi, Nam, Wang, Hao, Qian, He, Rait, DeVito, Rosnbrick, Wen, Yang, and Zhao]{Dubey2024TheL3}
Abhimanyu Dubey, Abhinav Jauhri, Abhinav Pandey, Abhishek Kadian, Ahmad Al-Dahle, Aiesha Letman, Akhil Mathur, Alan Schelten, Amy Yang, Angela Fan, Anirudh Goyal, Anthony~S. Hartshorn, Aobo Yang, Archi Mitra, Archie Sravankumar, Artem Korenev, Arthur Hinsvark, Arun Rao, Aston Zhang, Aur'elien Rodriguez, Austen Gregerson, Ava Spataru, Baptiste Rozi{\`e}re, Bethany~M. Biron, Binh Tang, Bobbie Chern, Char lotte Caucheteux, Chaya Nayak, Chloe Bi, Chris Marra, Chris McConnell, Christian Keller, Christophe Touret, Chunyang Wu, Corinne Wong, Cristian~Canton Ferrer, Cyrus Nikolaidis, Damien Allonsius, Daniel Song, Danielle Pintz, Danny Livshits, David Esiobu, Dhruv Choudhary, Dhruv Mahajan, Diego Garcia-Olano, Diego Perino, Dieuwke Hupkes, Egor Lakomkin, Ehab~A. AlBadawy, E~I Lobanova, Emily Dinan, Eric~Michael Smith, Filip Radenovic, Frank Zhang, Gabriel Synnaeve, Gabrielle Lee, Georgia~Lewis Anderson, Graeme Nail, Gr{\'e}goire Mialon, Guanglong Pang, Guillem Cu-curell, Hailey Nguyen, Hannah Korevaar, Hu~Xu, Hugo
  Touvron, Iliyan Zarov, Imanol~Arrieta Ibarra, Isabel Kloumann, Ishan Misra, Ivan Evtimov, Jade Copet, Jaewon Lee, Jan Geffert, Jana Vranes, Jason Park, Jay Mahadeokar, Jeet Shah, Jelmer van~der Linde, Jennifer Billock, Jenny Hong, Jenya Lee, Jeremy Fu, Jianfeng Chi, Jianyu Huang, Jiawen Liu, Jie Wang, Jiecao Yu, Joanna Bitton, Joe Spisak, Jongsoo Park, Joseph Rocca, Joshua Johnstun, Joshua Saxe, Ju-Qing Jia, Kalyan~Vasuden Alwala, K.~Upasani, Kate Plawiak, Keqian Li, Kenneth Heafield, Kevin~R. Stone, Khalid El-Arini, Krithika Iyer, Kshi tiz Malik, Kuen ley Chiu, Kunal Bhalla, Lauren Rantala-Yeary, Laurens van~der Maaten, Lawrence Chen, Liang Tan, Liz Jenkins, Louis Martin, Lovish Madaan, Lubo Malo, Lukas Blecher, Lukas Landzaat, Luke de~Oliveira, Madeline Muzzi, Ma~hesh Pasupuleti, Mannat Singh, Manohar Paluri, Marcin Kardas, Mathew Oldham, Mathieu Rita, Maya Pavlova, Melissa Hall~Melanie Kambadur, Mike Lewis, Min Si, Mitesh~Kumar Singh, Mona Hassan, Naman Goyal, Narjes Torabi, Nikolay Bash-lykov, Nikolay
  Bogoychev, Niladri~S. Chatterji, Olivier Duchenne, Onur cCelebi, Patrick Alrassy, Pengchuan Zhang, Pengwei Li, Petar Vasi{\'c}, Peter Weng, Prajjwal Bhargava, Pratik Dubal, Praveen Krishnan, Punit~Singh Koura, Puxin Xu, Qing He, Qingxiao Dong, R.~S.~Mughil Srinivasan, Raj Ganapathy, Ramon Calderer, Ricardo~Silveira Cabral, Robert Stojnic, Roberta Raileanu, Rohit Girdhar, Rohit Patel, Romain Sauvestre, Ron nie Polidoro, Roshan Sumbaly, Ross Taylor, Ruan Silva, Rui Hou, Rui Wang, Saghar Hosseini, Sa~hana Chennabasappa, Sanjay Singh, Sean Bell, Seohyun~Sonia Kim, Sergey Edunov, Shaoliang Nie, Sharan Narang, Sharath~Chandra Raparthy, Sheng Shen, Sheng-Ye Wan, Shruti Bhosale, Shun Zhang, Simon Vandenhende, Soumya Batra, Spencer Whitman, Sten Sootla, St{\'e}phane Collot, Suchin Gururangan, Sydney Borodinsky, Tamar Herman, Tara Fowler, Tarek Sheasha, Thomas Georgiou, Thomas Scialom, Tobias Speckbacher, Todor Mihaylov, Tong Xiao, Ujjwal Karn, Vedanuj Goswami, Vibhor Gupta, Vignesh Ramanathan, Viktor Kerkez, Vincent
  Gonguet, Virginie Do, Vish Vogeti, Vladan Petrovic, Weiwei Chu, Wenhan Xiong, Wenyin Fu, Whit ney Meers, Xavier Martinet, Xiaodong Wang, Xiaoqing~Ellen Tan, Xinfeng Xie, Xuchao Jia, Xuewei Wang, Yaelle Goldschlag, Yashesh Gaur, Yasmine Babaei, Yiqian Wen, Yiwen Song, Yuchen Zhang, Yue Li, Yuning Mao, Zacharie~Delpierre Coudert, Zhengxu Yan, Zhengxing Chen, Zoe Papakipos, Aaditya~K. Singh, Aaron Grattafiori, Abha Jain, Adam Kelsey, Adam Shajnfeld, Adi Gangidi, Adolfo Victoria, Ahuva Goldstand, Ajay Menon, Ajay Sharma, Alex Boesenberg, Alex Vaughan, Alexei Baevski, Allie Fein-stein, Amanda Kallet, Amit Sangani, Anam Yunus, Andrei Lupu, Andres Alvarado, Andrew Caples, Andrew Gu, Andrew Ho, Andrew Poulton, Andrew Ryan, Ankit Ramchandani, Annie Franco, Aparajita Saraf, Arkabandhu Chowdhury, Ashley Gabriel, Ashwin~R. Bharambe, Assaf Eisenman, Azadeh Yazdan, Beau James, Ben Maurer, Benjamin Leonhardi, Po-Yao~(Bernie) Huang, Beth Loyd, Beto de~Paola, Bhargavi Paranjape, Bing Liu, Bo~Wu, Boyu Ni, Braden Hancock,
  Bram Wasti, Brandon Spence, Brani Stojkovic, Brian Gamido, Britt Montalvo, Carl Parker, Carly Burton, Catalina Mejia, Changhan Wang, Changkyu Kim, Chao Zhou, Chester Hu, Ching-Hsiang Chu, Chris Cai, Chris Tindal, Christoph Feichtenhofer, Damon Civin, Dana Beaty, Daniel Kreymer, Shang-Wen Li, Danny Wyatt, David Adkins, David Xu, Davide Testuggine, Delia David, Devi Parikh, Diana Liskovich, Didem Foss, Dingkang Wang, Duc Le, Dustin Holland, Edward Dowling, Eissa Jamil, Elaine Montgomery, Eleonora Presani, Emily Hahn, Emily Wood, Erik Brinkman, Esteban Arcaute, Evan Dunbar, Evan Smoth-ers, Fei Sun, Felix Kreuk, Feng Tian, Firat Ozgenel, Francesco Caggioni, Francisco~(Paco) Guzm{\'a}n, Frank~J. Kanayet, Frank Seide, Gabriela~Medina Florez, Gabriella Schwarz, Gada Badeer, Georgia Swee, Gil Halpern, Govind Thattai, Grant Herman, Grigory Sizov, Guangyi Zhang, Guna Lakshminarayanan, Hamid Shojanazeri, Han Zou, Hannah Wang, Han Zha, Haroun Habeeb, Harrison Rudolph, Helen Suk, Henry As-pegren, Hunter Goldman, Igor
  Molybog, Igor Tufanov, Irina-Elena Veliche, Itai Gat, Jake Weissman, James Geboski, James~Francis Kohli, Japhet Asher, Jean-Baptiste Gaya, Jeff Marcus, Jeff Tang, Jennifer Chan, Jenny Zhen, Jeremy Reizenstein, Jeremy Teboul, Jessica Zhong, Jian Jin, Jingyi Yang, Joe Cummings, Jon Carvill, Jon Shepard, Jonathan McPhie, Jonathan Torres, Josh Ginsburg, Junjie Wang, Kaixing(Kai) Wu, U~KamHou, Karan Saxena, Karthik Prasad, Kartikay Khandelwal, Katayoun Zand, Kathy Matosich, Kaushik Veeraraghavan, Kelly Michelena, Keqian Li, Kun Huang, Kunal Chawla, Kushal Lakhotia, Kyle Huang, Lailin Chen, Lakshya Garg, A~Lavender, Leandro Silva, Lee Bell, Lei Zhang, Liangpeng Guo, Licheng Yu, Liron Moshkovich, Luca Wehrstedt, Madian Khabsa, Manav Avalani, Manish Bhatt, Maria Tsimpoukelli, Martynas Mankus, Matan Hasson, Matthias Lennie, Matthias Reso, Maxim Groshev, Maxim Naumov, Maya Lathi, Meghan Keneally, Michael~L. Seltzer, Michal Valko, Michelle Re-strepo, Mihir Patel, Mik Vyatskov, Mikayel Samvelyan, Mike Clark, Mike
  Macey, Mike Wang, Miquel~Jubert Hermoso, Mo~Metanat, Mohammad Rastegari, Mun ish Bansal, Nandhini Santhanam, Natascha Parks, Natasha White, Navy ata Bawa, Nayan Singhal, Nick Egebo, Nicolas Usunier, Nikolay~Pavlovich Laptev, Ning Dong, Ning Zhang, Norman Cheng, Oleg Chernoguz, Olivia Hart, Omkar Salpekar, Ozlem Kalinli, Parkin Kent, Parth Parekh, Paul Saab, Pavan Balaji, Pe~dro Rittner, Philip Bontrager, Pierre Roux, Piotr Doll{\'a}r, Polina Zvyagina, Prashant Ratanchandani, Pritish Yuvraj, Qian Liang, Rachad Alao, Rachel Rodriguez, Rafi Ayub, Raghotham Murthy, Raghu Nayani, Rahul Mitra, Raymond Li, Rebekkah Hogan, Robin Battey, Rocky Wang, Ro~han Maheswari, Russ Howes, Ruty Rinott, Sai~Jayesh Bondu, Samyak Datta, Sara Chugh, Sara Hunt, Sargun Dhillon, S.~Yu. Sidorov, Satadru Pan, Saurabh Verma, Seiji Yamamoto, Sharadh Ramaswamy, Shaun Lindsay, Sheng Feng, Shenghao Lin, Shengxin Zha, Shiva Shankar, Shuqiang Zhang, Sinong Wang, Sneha Agarwal, Soji Sajuyigbe, Soumith Chintala, Stephanie Max, Stephen Chen,
  Steve Kehoe, Steve Satterfield, Sudarshan Govindaprasad, Sumit~Kumar Gupta, Sung-Bae Cho, Sunny Virk, Suraj Subramanian, Sy~Choudhury, Sydney Goldman, Tal Remez, Tamar Glaser, Tamara Best, Thilo Kohler, Thomas Robinson, Tianhe Li, Tianjun Zhang, Tim Matthews, Timothy Chou, Tzook Shaked, Varun Vontimitta, Victoria~O Ajayi, Victoria Montanez, Vijai Mohan, Vinay Kumar, Vishal Mangla, Vlad Ionescu, Vlad~Andrei Poenaru, Vlad~T. Mihailescu, Vladimir Ivanov, Wei Li, Wenchen Wang, Wenwen Jiang, Wes Bouaziz, Will Constable, Xia Tang, Xiaofang Wang, Xiaojian Wu, Xiaolan Wang, Xide Xia, Xilun Wu, Xinbo Gao, Yanjun Chen, Ye~Hu, Ye~Jia, Ye~Qi, Yenda Li, Yilin Zhang, Ying Zhang, Yossi Adi, Youngjin Nam, Yu~Wang, Yuchen Hao, Yundi Qian, Yuzi He, Zach Rait, Zachary DeVito, Zef Rosnbrick, Zhaoduo Wen, Zhenyu Yang, and Zhiwei Zhao.
\newblock The llama 3 herd of models.
\newblock 2024.
\newblock URL \url{https://api.semanticscholar.org/CorpusID:271571434}.

\bibitem[Eddoubi et~al.(2026)Eddoubi, Abdullahi, and Hassan]{eddoubi2026beyond}
Hicham Eddoubi, Umar~Faruk Abdullahi, and Fadi Hassan.
\newblock Beyond suffixes: Token position in {GCG} adversarial attacks on large language models.
\newblock In \emph{I Can't Believe It's Not Better Workshop at the International Conference on Learning Representations}, 2026.
\newblock URL \url{https://arxiv.org/abs/2602.03265}.

\bibitem[Jain \& Wallace(2019)Jain and Wallace]{jain-wallace-2019-attention}
Sarthak Jain and Byron~C. Wallace.
\newblock {A}ttention is not {E}xplanation.
\newblock In Jill Burstein, Christy Doran, and Thamar Solorio (eds.), \emph{Proceedings of the 2019 Conference of the North {A}merican Chapter of the Association for Computational Linguistics: Human Language Technologies, Volume 1 (Long and Short Papers)}, pp.\  3543--3556, Minneapolis, Minnesota, June 2019. Association for Computational Linguistics.
\newblock \doi{10.18653/v1/N19-1357}.
\newblock URL \url{https://aclanthology.org/N19-1357/}.

\bibitem[Jeong et~al.(2026)Jeong, Jeong, Kim, Lee, and Lee]{jeong2026slotgcg}
Seungwon Jeong, Jiwoo Jeong, Hyeonjin Kim, Yunseok Lee, and Woojin Lee.
\newblock Slot{GCG}: Exploiting the positional vulnerability in {LLM}s for jailbreak attacks.
\newblock In \emph{The Fourteenth International Conference on Learning Representations}, 2026.
\newblock URL \url{https://openreview.net/forum?id=Fn2rSOnpNf}.

\bibitem[Jia et~al.(2025)Jia, Pang, Du, Huang, Gu, Liu, Cao, and Lin]{jia2025improved}
Xiaojun Jia, Tianyu Pang, Chao Du, Yihao Huang, Jindong Gu, Yang Liu, Xiaochun Cao, and Min Lin.
\newblock Improved techniques for optimization-based jailbreaking on large language models.
\newblock In \emph{The Thirteenth International Conference on Learning Representations}, 2025.
\newblock URL \url{https://openreview.net/forum?id=e9yfCY7Q3U}.

\bibitem[Jiang et~al.(2023)Jiang, Sablayrolles, Mensch, Bamford, Chaplot, de~Las~Casas, Bressand, Lengyel, Lample, Saulnier, Lavaud, Lachaux, Stock, Scao, Lavril, Wang, Lacroix, and Sayed]{DBLP:journals/corr/abs-2310-06825}
Albert~Q. Jiang, Alexandre Sablayrolles, Arthur Mensch, Chris Bamford, Devendra~Singh Chaplot, Diego de~Las~Casas, Florian Bressand, Gianna Lengyel, Guillaume Lample, Lucile Saulnier, L{\'{e}}lio~Renard Lavaud, Marie{-}Anne Lachaux, Pierre Stock, Teven~Le Scao, Thibaut Lavril, Thomas Wang, Timoth{\'{e}}e Lacroix, and William~El Sayed.
\newblock Mistral 7b.
\newblock \emph{CoRR}, abs/2310.06825, 2023.
\newblock \doi{10.48550/ARXIV.2310.06825}.
\newblock URL \url{https://doi.org/10.48550/arXiv.2310.06825}.

\bibitem[Jin et~al.(2020)Jin, Jin, Zhou, and Szolovits]{jin2020bert}
Di~Jin, Zhijing Jin, Joey~Tianyi Zhou, and Peter Szolovits.
\newblock Is {BERT} really robust? {A} strong baseline for natural language attack on text classification and entailment.
\newblock \emph{Proceedings of the AAAI Conference on Artificial Intelligence}, 34\penalty0 (05):\penalty0 8018--8025, 2020.
\newblock \doi{10.1609/aaai.v34i05.6311}.

\bibitem[Lee et~al.(2022)Lee, Moon, Lee, and Song]{lee2022query}
Deokjae Lee, Seungyong Moon, Junhyeok Lee, and Hyun~Oh Song.
\newblock Query-efficient and scalable black-box adversarial attacks on discrete sequential data via {Bayesian} optimization.
\newblock In \emph{Proceedings of the 39th International Conference on Machine Learning}, volume 162 of \emph{Proceedings of Machine Learning Research}, pp.\  12478--12497. PMLR, 2022.

\bibitem[Liu et~al.(2024)Liu, Xu, Chen, and Xiao]{liu2024autodan}
Xiaogeng Liu, Nan Xu, Muhao Chen, and Chaowei Xiao.
\newblock {AutoDAN}: Generating stealthy jailbreak prompts on aligned large language models.
\newblock In \emph{The Twelfth International Conference on Learning Representations}, 2024.
\newblock URL \url{https://openreview.net/forum?id=7Jwpw4qKkb}.

\bibitem[Mazeika et~al.(2024)Mazeika, Phan, Yin, Zou, Wang, Mu, Sakhaee, Li, Basart, Li, Forsyth, and Hendrycks]{mazeika2024harmbench}
Mantas Mazeika, Long Phan, Xuwang Yin, Andy Zou, Zifan Wang, Norman Mu, Elham Sakhaee, Nathaniel Li, Steven Basart, Bo~Li, David Forsyth, and Dan Hendrycks.
\newblock {HarmBench}: A standardized evaluation framework for automated red teaming and robust refusal.
\newblock In \emph{Proceedings of the 41st International Conference on Machine Learning}, volume 235 of \emph{Proceedings of Machine Learning Research}, pp.\  35181--35224. PMLR, 2024.

\bibitem[McIntosh-Smith et~al.(2024)McIntosh-Smith, Alam, and Woods]{mcintoshsmith2024isambard}
Simon McIntosh-Smith, Sadaf~R. Alam, and Christopher Woods.
\newblock {Isambard-AI}: a leadership class supercomputer optimised specifically for {Artificial Intelligence}, 2024.
\newblock URL \url{https://doi.org/10.48550/arXiv.2410.11199}.

\bibitem[Mehrotra et~al.(2024)Mehrotra, Zampetakis, Kassianik, Nelson, Anderson, Singer, and Karbasi]{mehrotra2024tree}
Anay Mehrotra, Manolis Zampetakis, Paul Kassianik, Blaine Nelson, Hyrum Anderson, Yaron Singer, and Amin Karbasi.
\newblock Tree of attacks: Jailbreaking black-box {LLMs} automatically.
\newblock In \emph{Advances in Neural Information Processing Systems}, volume~37, pp.\  61065--61105, 2024.
\newblock \doi{10.52202/079017-1952}.

\bibitem[Microsoft et~al.(2025)Microsoft, :, Abouelenin, Ashfaq, Atkinson, Awadalla, Bach, Bao, Benhaim, Cai, Chaudhary, Chen, Chen, Chen, Chen, Chen, Chen, ling Chen, Dai, Dai, Fan, Gao, Gao, Garg, Goswami, Hao, Hendy, Hu, Jin, Khademi, Kim, Kim, Lee, Li, Li, Liang, Lin, Lin, Liu, Liu, Lopez, Luo, Madan, Mazalov, Mitra, Mousavi, Nguyen, Pan, Perez-Becker, Platin, Portet, Qiu, Ren, Ren, Roy, Shang, Shen, Singhal, Som, Song, Sych, Vaddamanu, Wang, Wang, Wang, Wu, Xu, Xu, Yang, Yang, Yu, Zabir, Zhang, Zhang, Zhang, and Zhou]{microsoft2025phi4minitechnicalreportcompact}
Microsoft, :, Abdelrahman Abouelenin, Atabak Ashfaq, Adam Atkinson, Hany Awadalla, Nguyen Bach, Jianmin Bao, Alon Benhaim, Martin Cai, Vishrav Chaudhary, Congcong Chen, Dong Chen, Dongdong Chen, Junkun Chen, Weizhu Chen, Yen-Chun Chen, Yi~ling Chen, Qi~Dai, Xiyang Dai, Ruchao Fan, Mei Gao, Min Gao, Amit Garg, Abhishek Goswami, Junheng Hao, Amr Hendy, Yuxuan Hu, Xin Jin, Mahmoud Khademi, Dongwoo Kim, Young~Jin Kim, Gina Lee, Jinyu Li, Yunsheng Li, Chen Liang, Xihui Lin, Zeqi Lin, Mengchen Liu, Yang Liu, Gilsinia Lopez, Chong Luo, Piyush Madan, Vadim Mazalov, Arindam Mitra, Ali Mousavi, Anh Nguyen, Jing Pan, Daniel Perez-Becker, Jacob Platin, Thomas Portet, Kai Qiu, Bo~Ren, Liliang Ren, Sambuddha Roy, Ning Shang, Yelong Shen, Saksham Singhal, Subhojit Som, Xia Song, Tetyana Sych, Praneetha Vaddamanu, Shuohang Wang, Yiming Wang, Zhenghao Wang, Haibin Wu, Haoran Xu, Weijian Xu, Yifan Yang, Ziyi Yang, Donghan Yu, Ishmam Zabir, Jianwen Zhang, Li~Lyna Zhang, Yunan Zhang, and Xiren Zhou.
\newblock Phi-4-mini technical report: Compact yet powerful multimodal language models via mixture-of-loras, 2025.
\newblock URL \url{https://arxiv.org/abs/2503.01743}.

\bibitem[NVIDIA et~al.(2025)NVIDIA, :, Blakeman, Grattafiori, Basant, Gupta, Khattar, Renduchintala, Vavre, Shukla, Bercovich, Ficek, Shaposhnikov, Kondratenko, Bukharin, Milesi, Taghibakhshi, Liu, Barton, Mahabaleshwarkar, Klein, Zuker, Geifman, Shen, Bhiwandiwalla, Tao, Agrusa, Verma, Guan, Mandarwal, Mehta, Aithal, Poojary, Ahamed, Mishra, Thekkumpate, Dattagupta, Zhu, Sadeghi, Simkin, Lanir, Schifferer, Nushi, Kartal, Rouhani, Ginsburg, Norick, Soubasis, Kisacanin, Yu, Catanzaro, del Mundo, Hwang, Wang, Hsieh, Zhang, Yu, Mungekar, Patel, Alexiuk, Parisien, Neale, Meurillon, Mosk-Aoyama, Su, Corneil, Afrimi, Lo, Rohrer, Serebrenik, Gitman, Levy, Stosic, Mosallanezhad, Narayanan, Nathawani, Rekesh, Yared, Kakwani, Ahn, Riach, Stosic, Minasyan, Lin, Long, Long, Segal, Lantz, Evans, Ning, Chung, Harper, Tramel, Galinkin, Pounds, Briones, Bakhturina, Tsykunov, Ladhak, Wang, Jia, Soares, Chen, Galko, Sun, Siino, Agam, Ajjanagadde, Bhatt, Prasad, Armstrong, Shen, Batmaz, Nalbandyan, Qian, Sharma, Ross, Ngo, Hum,
  Sahota, Wang, Soni, Upadhyay, Mao, Nguyen, Nguyen, Cunningham, Galil, Shahaf, Gitman, Loshchilov, Schen, Levy, Moshkov, Golan, Putterman, Kautz, Scowcroft, Casper, Mitra, Glick, Chen, Oliver, Zhang, Zeng, Lou, Zhang, Choi, Huang, Conway, Guman, Kamalu, Greco, Cohen, Jennings, Daw, Vialard, Yi, Parmar, Xu, Zhu, Briski, Cheung, Luna, Wyss, Santhanam, Shih, Kong, Bhardwaj, Shankar, Puvvada, Pawelec, Anik, McAfee, Sleiman, Derczynski, Ding, Wei, Liebenwein, Vega, Grover, Segbroeck, de~Melo, Nazemi, Sreedhar, Kilaru, Ashkenazi, Romeijn, Chochowski, Cai, Kliegl, Moosaei, Kulka, Novikov, Samadi, Corpuz, Wang, Price, Andersch, Boone, Evans, Martinez, Khona, Chrzanowski, Lee, Dabbah, Shoeybi, Patwary, Mulepati, Nabwani, Hereth, Assaf, Habibi, Zmora, Haber, Sessions, Bhatia, Jukar, Pope, Ludwig, Tajbakhsh, Ailon, Juluru, Sharma, Hrinchuk, Kuchaiev, Delalleau, Olabiyi, Argov, Puny, Tropp, Xie, Chadha, Shamis, Gibbons, Molchanov, Morkisz, Dykas, Jin, Xu, Januszewski, Thombre, Varshney, Gundecha, Tredak, Miao, Wan,
  Mahabadi, Garg, El-Yaniv, Zilberstein, Shafipour, Harang, Izzo, Shahbazyan, Garg, Borkar, Gala, Islam, Hesse, Waleffe, Watve, Koren, Zhang, Hewett, Hewett, Prenger, Timbrook, Mahdavi, Modi, Kriman, Lim, Kariyappa, Satheesh, Kaji, Pasumarthi, Muralidharan, Narentharen, Narenthiran, Bak, Kashirsky, Poulos, Mor, Ramasamy, Acharya, Ghosh, Sreenivas, Thomas, Fan, Gopal, Prabhumoye, Pachori, Toshniwal, Ding, Singh, Sun, Ithape, Majumdar, Singhal, Sergienko, Alborghetti, Ge, Devare, Barua, Panguluri, Gupta, Priyadarshi, Akter, Bui, Ene, Kong, Do, Blankevoort, Moon, Balough, Asida, Natan, Ronen, Konuk, Vashishth, Karpas, De, Noorozi, Noroozi, Srinivasan, Elango, Cui, Korthikanti, Rao, Kurin, Lavrukhin, Anisimov, Jiang, Ahmad, Du, Ping, Zhou, Jennings, Zhang, Prazuch, Ren, Karnati, Choi, Meyer, Wu, Zhang, Qin, Lin, Geifman, Fu, Subara, Suhara, Gao, Moshe, Dong, Zhu, Liu, Chen, and Yan]{nvidia2025nvidianemotron3efficient}
NVIDIA, :, Aaron Blakeman, Aaron Grattafiori, Aarti Basant, Abhibha Gupta, Abhinav Khattar, Adi Renduchintala, Aditya Vavre, Akanksha Shukla, Akhiad Bercovich, Aleksander Ficek, Aleksandr Shaposhnikov, Alex Kondratenko, Alexander Bukharin, Alexandre Milesi, Ali Taghibakhshi, Alisa Liu, Amelia Barton, Ameya~Sunil Mahabaleshwarkar, Amir Klein, Amit Zuker, Amnon Geifman, Amy Shen, Anahita Bhiwandiwalla, Andrew Tao, Anjulie Agrusa, Ankur Verma, Ann Guan, Anubhav Mandarwal, Arham Mehta, Ashwath Aithal, Ashwin Poojary, Asif Ahamed, Asit Mishra, Asma~Kuriparambil Thekkumpate, Ayush Dattagupta, Banghua Zhu, Bardiya Sadeghi, Barnaby Simkin, Ben Lanir, Benedikt Schifferer, Besmira Nushi, Bilal Kartal, Bita~Darvish Rouhani, Boris Ginsburg, Brandon Norick, Brandon Soubasis, Branislav Kisacanin, Brian Yu, Bryan Catanzaro, Carlo del Mundo, Chantal Hwang, Charles Wang, Cheng-Ping Hsieh, Chenghao Zhang, Chenhan Yu, Chetan Mungekar, Chintan Patel, Chris Alexiuk, Christopher Parisien, Collin Neale, Cyril Meurillon, Damon
  Mosk-Aoyama, Dan Su, Dane Corneil, Daniel Afrimi, Daniel Lo, Daniel Rohrer, Daniel Serebrenik, Daria Gitman, Daria Levy, Darko Stosic, David Mosallanezhad, Deepak Narayanan, Dhruv Nathawani, Dima Rekesh, Dina Yared, Divyanshu Kakwani, Dong Ahn, Duncan Riach, Dusan Stosic, Edgar Minasyan, Edward Lin, Eileen Long, Eileen~Peters Long, Elad Segal, Elena Lantz, Ellie Evans, Elliott Ning, Eric Chung, Eric Harper, Eric Tramel, Erick Galinkin, Erik Pounds, Evan Briones, Evelina Bakhturina, Evgeny Tsykunov, Faisal Ladhak, Fay Wang, Fei Jia, Felipe Soares, Feng Chen, Ferenc Galko, Frank Sun, Frankie Siino, Gal~Hubara Agam, Ganesh Ajjanagadde, Gantavya Bhatt, Gargi Prasad, George Armstrong, Gerald Shen, Gorkem Batmaz, Grigor Nalbandyan, Haifeng Qian, Harsh Sharma, Hayley Ross, Helen Ngo, Herbert Hum, Herman Sahota, Hexin Wang, Himanshu Soni, Hiren Upadhyay, Huizi Mao, Huy~C Nguyen, Huy~Q Nguyen, Iain Cunningham, Ido Galil, Ido Shahaf, Igor Gitman, Ilya Loshchilov, Itamar Schen, Itay Levy, Ivan Moshkov, Izik Golan,
  Izzy Putterman, Jan Kautz, Jane~Polak Scowcroft, Jared Casper, Jatin Mitra, Jeffrey Glick, Jenny Chen, Jesse Oliver, Jian Zhang, Jiaqi Zeng, Jie Lou, Jimmy Zhang, Jinhang Choi, Jining Huang, Joey Conway, Joey Guman, John Kamalu, Johnny Greco, Jonathan Cohen, Joseph Jennings, Joyjit Daw, Julien~Veron Vialard, Junkeun Yi, Jupinder Parmar, Kai Xu, Kan Zhu, Kari Briski, Katherine Cheung, Katherine Luna, Keith Wyss, Keshav Santhanam, Kevin Shih, Kezhi Kong, Khushi Bhardwaj, Kirthi Shankar, Krishna~C. Puvvada, Krzysztof Pawelec, Kumar Anik, Lawrence McAfee, Laya Sleiman, Leon Derczynski, Li~Ding, Lizzie Wei, Lucas Liebenwein, Luis Vega, Maanu Grover, Maarten~Van Segbroeck, Maer~Rodrigues de~Melo, Mahdi Nazemi, Makesh~Narsimhan Sreedhar, Manoj Kilaru, Maor Ashkenazi, Marc Romeijn, Marcin Chochowski, Mark Cai, Markus Kliegl, Maryam Moosaei, Matt Kulka, Matvei Novikov, Mehrzad Samadi, Melissa Corpuz, Mengru Wang, Meredith Price, Michael Andersch, Michael Boone, Michael Evans, Miguel Martinez, Mikail Khona, Mike
  Chrzanowski, Minseok Lee, Mohammad Dabbah, Mohammad Shoeybi, Mostofa Patwary, Nabin Mulepati, Najeeb Nabwani, Natalie Hereth, Nave Assaf, Negar Habibi, Neta Zmora, Netanel Haber, Nicola Sessions, Nidhi Bhatia, Nikhil Jukar, Nikki Pope, Nikolai Ludwig, Nima Tajbakhsh, Nir Ailon, Nirmal Juluru, Nishant Sharma, Oleksii Hrinchuk, Oleksii Kuchaiev, Olivier Delalleau, Oluwatobi Olabiyi, Omer~Ullman Argov, Omri Puny, Oren Tropp, Ouye Xie, Parth Chadha, Pasha Shamis, Paul Gibbons, Pavlo Molchanov, Pawel Morkisz, Peter Dykas, Peter Jin, Pinky Xu, Piotr Januszewski, Pranav~Prashant Thombre, Prasoon Varshney, Pritam Gundecha, Przemek Tredak, Qing Miao, Qiyu Wan, Rabeeh~Karimi Mahabadi, Rachit Garg, Ran El-Yaniv, Ran Zilberstein, Rasoul Shafipour, Rich Harang, Rick Izzo, Rima Shahbazyan, Rishabh Garg, Ritika Borkar, Ritu Gala, Riyad Islam, Robert Hesse, Roger Waleffe, Rohit Watve, Roi Koren, Ruoxi Zhang, Russell Hewett, Russell~J. Hewett, Ryan Prenger, Ryan Timbrook, Sadegh Mahdavi, Sahil Modi, Samuel Kriman, Sangkug
  Lim, Sanjay Kariyappa, Sanjeev Satheesh, Saori Kaji, Satish Pasumarthi, Saurav Muralidharan, Sean Narentharen, Sean Narenthiran, Seonmyeong Bak, Sergey Kashirsky, Seth Poulos, Shahar Mor, Shanmugam Ramasamy, Shantanu Acharya, Shaona Ghosh, Sharath~Turuvekere Sreenivas, Shelby Thomas, Shiqing Fan, Shreya Gopal, Shrimai Prabhumoye, Shubham Pachori, Shubham Toshniwal, Shuoyang Ding, Siddharth Singh, Simeng Sun, Smita Ithape, Somshubra Majumdar, Soumye Singhal, Stas Sergienko, Stefania Alborghetti, Stephen Ge, Sugam~Dipak Devare, Sumeet~Kumar Barua, Suseella Panguluri, Suyog Gupta, Sweta Priyadarshi, Syeda~Nahida Akter, Tan Bui, Teodor-Dumitru Ene, Terry Kong, Thanh Do, Tijmen Blankevoort, Tim Moon, Tom Balough, Tomer Asida, Tomer~Bar Natan, Tomer Ronen, Tugrul Konuk, Twinkle Vashishth, Udi Karpas, Ushnish De, Vahid Noorozi, Vahid Noroozi, Venkat Srinivasan, Venmugil Elango, Victor Cui, Vijay Korthikanti, Vinay Rao, Vitaly Kurin, Vitaly Lavrukhin, Vladimir Anisimov, Wanli Jiang, Wasi~Uddin Ahmad, Wei Du, Wei
  Ping, Wenfei Zhou, Will Jennings, William Zhang, Wojciech Prazuch, Xiaowei Ren, Yashaswi Karnati, Yejin Choi, Yev Meyer, Yi-Fu Wu, Yian Zhang, Yigong Qin, Ying Lin, Yonatan Geifman, Yonggan Fu, Yoshi Subara, Yoshi Suhara, Yubo Gao, Zach Moshe, Zhen Dong, Zhongbo Zhu, Zihan Liu, Zijia Chen, and Zijie Yan.
\newblock Nvidia nemotron 3: Efficient and open intelligence, 2025.
\newblock URL \url{https://arxiv.org/abs/2512.20856}.

\bibitem[OpenAI(2023)]{OpenAI_GPT4_2023}
OpenAI.
\newblock Gpt-4 technical report.
\newblock \emph{ArXiv}, abs/2303.08774, 2023.
\newblock URL \url{https://arxiv.org/abs/2303.08774}.

\bibitem[Papernot et~al.(2016)Papernot, McDaniel, Jha, Fredrikson, Celik, and Swami]{papernot2016limitations}
Nicolas Papernot, Patrick McDaniel, Somesh Jha, Matt Fredrikson, Z.~Berkay Celik, and Ananthram Swami.
\newblock The limitations of deep learning in adversarial settings.
\newblock In \emph{2016 IEEE European Symposium on Security and Privacy (EuroS\&P)}, pp.\  372--387. IEEE, 2016.

\bibitem[Perez et~al.(2022)Perez, Huang, Song, Cai, Ring, Aslanides, Glaese, McAleese, and Irving]{perez2022red}
Ethan Perez, Saffron Huang, Francis Song, Trevor Cai, Roman Ring, John Aslanides, Amelia Glaese, Nat McAleese, and Geoffrey Irving.
\newblock Red teaming language models with language models.
\newblock In \emph{Proceedings of the 2022 Conference on Empirical Methods in Natural Language Processing}, pp.\  3419--3448, Abu Dhabi, United Arab Emirates, 2022. Association for Computational Linguistics.
\newblock \doi{10.18653/v1/2022.emnlp-main.225}.

\bibitem[Ru et~al.(2020)Ru, Cobb, Blaas, and Gal]{ru2020bayesopt}
Binxin Ru, Adam Cobb, Arno Blaas, and Yarin Gal.
\newblock {BayesOpt} adversarial attack.
\newblock In \emph{International Conference on Learning Representations}, 2020.
\newblock URL \url{https://openreview.net/forum?id=Hkem-lrtvH}.

\bibitem[Russo et~al.(2018)Russo, Van~Roy, Kazerouni, Osband, and Wen]{russo2018tutorial}
Daniel~J. Russo, Benjamin Van~Roy, Abbas Kazerouni, Ian Osband, and Zheng Wen.
\newblock A tutorial on {Thompson} sampling.
\newblock \emph{Foundations and Trends in Machine Learning}, 11\penalty0 (1):\penalty0 1--96, 2018.
\newblock \doi{10.1561/2200000070}.

\bibitem[Sadasivan et~al.(2024)Sadasivan, Saha, Sriramanan, Kattakinda, Chegini, and Feizi]{sadasivan2024fast}
Vinu~Sankar Sadasivan, Shoumik Saha, Gaurang Sriramanan, Priyatham Kattakinda, Atoosa Chegini, and Soheil Feizi.
\newblock Fast adversarial attacks on language models in one {GPU} minute.
\newblock In \emph{Proceedings of the 41st International Conference on Machine Learning}, volume 235 of \emph{Proceedings of Machine Learning Research}, pp.\  42976--42998. PMLR, 2024.

\bibitem[Souly et~al.(2024)Souly, Lu, Bowen, Trinh, Hsieh, Pandey, Abbeel, Svegliato, Emmons, Watkins, and Toyer]{souly2024strongreject}
Alexandra Souly, Qingyuan Lu, Dillon Bowen, Tu~Trinh, Elvis Hsieh, Sana Pandey, Pieter Abbeel, Justin Svegliato, Scott Emmons, Olivia Watkins, and Sam Toyer.
\newblock A {StrongREJECT} for empty jailbreaks.
\newblock In \emph{Advances in Neural Information Processing Systems}, volume~37, 2024.

\bibitem[Szpruch et~al.(2026)Szpruch, Orfanoudaki, Maple, Wicker, Bengio, Lam, and Detyniecki]{szpruch2026insuring}
Lukasz Szpruch, Agni Orfanoudaki, Carsten Maple, Matthew Wicker, Yoshua Bengio, Kwok-Yan Lam, and Marcin Detyniecki.
\newblock Insuring ai: Incentivising safe and secure deployment.
\newblock \emph{Harvard Data Science Review}, 2026.

\bibitem[Team et~al.(2026)Team, Abd, Aggarwal, Algayres, Andreev, Bachem, Ballantyne, Brick, Cărbune, Casbon, Chaturvedi, Chawla, Cotruta, Coucke, Culliton, Dadashi, Dixon, Elhawaty, Evci, Farabet, Ferret, Galgani, Girgin, Grill, Grootendorst, Guo, Hardin, He, Hernandez, Homburger, Hussenot, Ji, Joulin, Kamath, Kassraie, Lacombe, Lahoti, Liu, Martins, Martins, Matejovicova, Merhej, Momchev, Mondal, Mullins, Panyam, Pathak, Perrin, Pinto, Pot, Pouget, Ramé, Ramos, Reid, Rim, Rivière, Roth, Rouillard, Sanseviero, Sessa, Settle, Sinopalnikov, Smoot, Stanczyk, Steiner, Stewart, Tolstikhin, Tschannen, Tsitsulin, Vieillard, Wu, Xu, Yang, Yvinec, Zhang, Zhang, Zou, Aagnes, Abdelhamed, Adamek, Agrawal, Agrawal, Alabdulmohsin, Alayrac, Alon, Amarnath, Anand, Anastasiou, Ariafar, Aubet, Axiotis, Barbero, Barral, Bendebury, Bergmann, Bileschi, Black, Blondel, Borgeaud, Bražinskas, Burnell, Busa-Fekete, Cai, Calandriello, Cameron, Caucheteux, Chaabouni, Chadha, Chan, Chen, Chen, Chen, Chen, Cheng, hsiang Chien,
  Chinaev, Chou, Chu, Coleman, Consul, Conway-Rahman, Crowell, Cutler, Dani, Daruki, Das, Deutsch, Dikkala, Ding, Ding, Dodhia, Donhauser, Doshi, Dragan, Druinsky, Dua, Egyed, Eisenbud, Eppens, Fan, Fatemi, Fathullah, Feinberg, Ferev, Flennerhag, Fujimoto, Oliveira, Galatzer-Levy, Gante, Geisler, Ghosal, Girgis, von Glehn, Go, Gokhale, Grills, Gu, Gupta, Gupta, Guruganesh, Hadsell, Harkous, Harlalka, Hassabis, Hauth, Heyward, Hosseini, Hsia, Hsu, Huang, Huang, Hui, Hutter, I, Iliopoulos, Jain, Jawahar, Ji, Jin, Johnson, Joshi, Kandoor, Kang, Kavukcuoglu, Kazemi, Kenealy, Khalifa, Kirk, Korotkov, Kothawade, Kovalev, Kovelamudi, Kraft, Kumar, Kumar, Kuppam, Lannin, Lee, Lee, Lepikhin, Levkovitch, Li, Li, Liévin, Lin, Lin, Liu, Liu, Liu, Liu, Lobov, Lunayach, Ma, Madan, Maksai, Malmi, Matuszak, McDuff, Menghani, Mikuła, Mirylenka, Misiunas, Misra, Mitran, Mohamed, Mukha, Noland, O'Donnell, O'Donoghue, Olszewska, Orlando, Pan, Panigrahy, Parekh, Perez-Nieves, Park, Paskie, Peng, Petrini, Petrov, Pfeiffer, Piot,
  Plomecka, Poder, Ponce, Pramanik, Racz, Rajan, Ramanovich, Rao, Ritter, Rodrigues, Rosen, Rybiński, Sachdeva, Sander, Sathyanarayana, Savla, Schmidgall, Schuster, Scrivener, Seguin, Sellergren, Severyn, Shafran, Shah, Shahriari, Shangguan, Shenoy, Shenoy, Shivanna, Sho, Spangher, Stokowiec, Strother, Su, Sun, Sundararajan, Tacchetti, Taege, Tafti, Tarbouriech, Tekur, Thakoor, Thapa, Traverse, Treven, Tu, Tung, Çağlar Ünlü, Veličković, Venkat, Venkatesh, Venkiteswaran, Visin, Vitvitskyi, Vodrahalli, Wang, Wang, Warkentin, Wassenberg, Wieting, Wu, Xiao, Xu, Xu, Xue, Yadav, Yan, Yang, Yang, Yang, Ying, Yoo, Zadimoghaddam, Zafar, Zhang, Zhang, Zhang, Zhang, Zhao, Zhou, and Zou]{gemmateam2026gemma4technicalreport}
Gemma Team, Sherif~El Abd, Vaibhav Aggarwal, Robin Algayres, Alek Andreev, Olivier Bachem, Ian Ballantyne, Cormac Brick, Victor Cărbune, Michelle Casbon, Mayank Chaturvedi, Aditya Chawla, Victor Cotruta, Alice Coucke, Phil Culliton, Robert Dadashi, Lucas Dixon, Mohamed Elhawaty, Utku Evci, Clément Farabet, Johan Ferret, Filippo Galgani, Sertan Girgin, Jean-Bastien Grill, Maarten Grootendorst, Jiaxian Guo, Cassidy Hardin, Yanzhang He, Steven~M. Hernandez, Omri Homburger, Léonard Hussenot, Juyeong Ji, Armand Joulin, Aishwarya Kamath, Parnian Kassraie, Olivier Lacombe, Preethi Lahoti, Gaël Liu, Gus Martins, Luciano Martins, Tatiana Matejovicova, Ramona Merhej, Nikola Momchev, Sneha Mondal, Ryan Mullins, Sindhu~Raghuram Panyam, Shreya Pathak, Sarah Perrin, André~Susano Pinto, Etienne Pot, Angéline Pouget, Alexandre Ramé, Sabela Ramos, Douglas Reid, David Rim, Morgane Rivière, Karsten Roth, Louis Rouillard, Omar Sanseviero, Pier~Giuseppe Sessa, Shane Settle, Danila Sinopalnikov, Sara Smoot, Piotr Stanczyk,
  Andreas Steiner, Lawrence Stewart, Ilya Tolstikhin, Michael Tschannen, Anton Tsitsulin, Nino Vieillard, Renjie Wu, Pingmei Xu, Haichuan Yang, Edouard Yvinec, Biao Zhang, Li~Zhang, Joe Zou, Nicolas Aagnes, Abdelrahman Abdelhamed, Jakub Adamek, Shivani Agrawal, Shubham Agrawal, Ibrahim Alabdulmohsin, Jean~Baptiste Alayrac, Uri Alon, Chandramouli Amarnath, Ankesh Anand, Chrysovalantis Anastasiou, Setareh Ariafar, François-Xavier Aubet, Kyriakos Axiotis, Federico Barbero, Joelle Barral, Alexei Bendebury, Urs Bergmann, Stanley Bileschi, Kat Black, Mathieu Blondel, Sebastian Borgeaud, Arthur Bražinskas, Ryan Burnell, Robert Busa-Fekete, Mu~Cai, Daniele Calandriello, Glenn Cameron, Charlotte Caucheteux, Rahma Chaabouni, Garima Chadha, Jetha Chan, Blake~Jianhang Chen, Jesse Chen, Lin Chen, Xu~Chen, Derek Cheng, Tzu hsiang Chien, Nikolai Chinaev, Yi~Chou, Zhaohui Chu, Benjamin Coleman, Pooja Consul, Sam Conway-Rahman, Scott Crowell, Dylan Cutler, Vivek Dani, Samira Daruki, Anil Das, Daniel Deutsch, Nishanth
  Dikkala, Li~Ding, Qiuhan Ding, Shenil Dodhia, Konstantin Donhauser, Tulsee Doshi, Anca Dragan, Alex Druinsky, Sahil Dua, Zoltan Egyed, Danielle Eisenbud, Daniel Eppens, Cindy Fan, Bahare Fatemi, Yassir Fathullah, Vlad Feinberg, Milen Ferev, Sebastian Flennerhag, Takumi Fujimoto, João~Gabriel Oliveira, Isaac Galatzer-Levy, João Gante, Simon Geisler, Soham Ghosal, Antonious~M. Girgis, Tamara von Glehn, Alec Go, Alhaad Gokhale, Alex Grills, Yiming Gu, Mayank Gupta, Pramod Gupta, Guru Guruganesh, Raia Hadsell, Hamza Harkous, Jitendra Harlalka, Demis Hassabis, Anja Hauth, Joe Heyward, Arian Hosseini, Chih-Yang Hsia, I-Hung Hsu, Xiaopeng Huang, Yangsibo Huang, Kevin Hui, Adrian Hutter, Te~I, Fotis Iliopoulos, Advait Jain, Ganesh Jawahar, Ziwei Ji, Qilin Jin, Melvin Johnson, Kandarp Joshi, Arun Kandoor, Wang-Cheng Kang, Koray Kavukcuoglu, Mehran Kazemi, Kathleen Kenealy, Amr Khalifa, Phoebe Kirk, Ivan Korotkov, Suraj Kothawade, Vitaly Kovalev, Neel Kovelamudi, Adam Kraft, Ravin Kumar, Vivek Kumar, Harish Kuppam,
  Justin Lannin, Chen-Yu Lee, Seungji Lee, Dmitry Lepikhin, Alon Levkovitch, Dongdong Li, Qiujia Li, Valentin Liévin, Ethan Lin, Ziqian Lin, Casper Liu, Tianlin Liu, Tianqi Liu, Xin Liu, Ivan Lobov, Mayank Lunayach, Min Ma, Gagan Madan, Andrii Maksai, Eric Malmi, Michal Matuszak, Daniel McDuff, Gaurav Menghani, Maciej Mikuła, Daniil Mirylenka, Karolis Misiunas, Vedant Misra, Andreea Mitran, Kareem Mohamed, Maksim Mukha, Eric Noland, James O'Donnell, Brendan O'Donoghue, Kate Olszewska, Bernett Orlando, Wanqiong Pan, Rina Panigrahy, Unnati Parekh, Nicolas Perez-Nieves, Chunjong Park, Eric Paskie, Liqian Peng, Bryce Petrini, Slav Petrov, Jonas Pfeiffer, Bilal Piot, Martyna Plomecka, Siim Poder, Octavio Ponce, Arijit Pramanik, David Racz, Anish Rajan, Michelle Ramanovich, Anand Rao, Marvin Ritter, Vitor Rodrigues, Evan Rosen, Mikołaj Rybiński, Noveen Sachdeva, Michaël~E. Sander, Rohit Sathyanarayana, Sagar Savla, Samuel Schmidgall, Tal Schuster, George Scrivener, Benoit Seguin, Andrew Sellergren, Aliaksei
  Severyn, Izhak Shafran, Dhruv Shah, Bobak Shahriari, Yuan Shangguan, Ashish Shenoy, Pradeep Shenoy, Rakesh Shivanna, Pauline Sho, Lucas Spangher, Wojciech Stokowiec, Tim Strother, Yao Su, Yinghao Sun, Mukund Sundararajan, Andrea Tacchetti, Mor~Hazan Taege, Pouya Tafti, Jean Tarbouriech, Chetan Tekur, Shantanu Thakoor, Rahul Thapa, Madeleine Traverse, Lenart Treven, Tao Tu, Chien~Te Tung, Çağlar Ünlü, Petar Veličković, Malini~Pooni Venkat, Sagar~Gubbi Venkatesh, Vidya Venkiteswaran, Francesco Visin, Alex Vitvitskyi, Kiran Vodrahalli, Weiyi Wang, Xin Wang, Tris Warkentin, Jan Wassenberg, John Wieting, Cindy Wu, Lechao Xiao, Hao Xu, Yuhui Xu, Fuzhao Xue, Arun Yadav, Jun Yan, Antoine Yang, Lin Yang, Ming-Hsuan Yang, Ziyu Ying, Jae~Hyeon Yoo, Morteza Zadimoghaddam, Sajjad Zafar, Fred Zhang, Jiageng Zhang, Jianyi Zhang, Xiaofan Zhang, Chao Zhao, David Zhou, and Chen Zou.
\newblock Gemma 4 technical report, 2026.
\newblock URL \url{https://arxiv.org/abs/2607.02770}.

\bibitem[Thompson(1933)]{thompson1933likelihood}
William~R. Thompson.
\newblock On the likelihood that one unknown probability exceeds another in view of the evidence of two samples.
\newblock \emph{Biometrika}, 25\penalty0 (3--4):\penalty0 285--294, 1933.
\newblock \doi{10.1093/biomet/25.3-4.285}.

\bibitem[Touvron et~al.(2023)Touvron, Martin, Stone, Albert, Almahairi, Babaei, Bashlykov, Batra, Bhargava, Bhosale, Bikel, Blecher, Ferrer, Chen, Cucurull, Esiobu, Fernandes, Fu, Fu, Fuller, Gao, Goswami, Goyal, Hartshorn, Hosseini, Hou, Inan, Kardas, Kerkez, Khabsa, Kloumann, Korenev, Koura, Lachaux, Lavril, Lee, Liskovich, Lu, Mao, Martinet, Mihaylov, Mishra, Molybog, Nie, Poulton, Reizenstein, Rungta, Saladi, Schelten, Silva, Smith, Subramanian, Tan, Tang, Taylor, Williams, Kuan, Xu, Yan, Zarov, Zhang, Fan, Kambadur, Narang, Rodriguez, Stojnic, Edunov, and Scialom]{Hugo2023}
Hugo Touvron, Louis Martin, Kevin~R. Stone, Peter Albert, Amjad Almahairi, Yasmine Babaei, Nikolay Bashlykov, Soumya Batra, Prajjwal Bhargava, Shruti Bhosale, D.~Bikel, Lukas Blecher, Cristian~Cantón Ferrer, Moya Chen, Guillem Cucurull, David Esiobu, Jude Fernandes, Jeremy Fu, Wenyin Fu, Brian Fuller, Cynthia Gao, Vedanuj Goswami, Naman Goyal, A.~Hartshorn, Saghar Hosseini, Rui Hou, Hakan Inan, Marcin Kardas, Viktor Kerkez, Madian Khabsa, Isabel~M. Kloumann, A.~Korenev, Punit~Singh Koura, Marie-Anne Lachaux, Thibaut Lavril, Jenya Lee, Diana Liskovich, Yinghai Lu, Yuning Mao, Xavier Martinet, Todor Mihaylov, Pushkar Mishra, Igor Molybog, Yixin Nie, Andrew Poulton, Jeremy Reizenstein, Rashi Rungta, Kalyan Saladi, Alan Schelten, Ruan Silva, Eric~Michael Smith, R.~Subramanian, Xia Tan, Binh Tang, Ross Taylor, Adina Williams, Jian~Xiang Kuan, Puxin Xu, Zhengxu Yan, Iliyan Zarov, Yuchen Zhang, Angela Fan, Melanie Kambadur, Sharan Narang, Aurelien Rodriguez, Robert Stojnic, Sergey Edunov, and Thomas Scialom.
\newblock Llama 2: Open foundation and fine-tuned chat models, 7 2023.
\newblock URL \url{https://www.semanticscholar.org/paper/104b0bb1da562d53cbda87aec79ef6a2827d191a}.

\bibitem[Tram{\`e}r et~al.(2020)Tram{\`e}r, Carlini, Brendel, and Madry]{tramer2020adaptive}
Florian Tram{\`e}r, Nicholas Carlini, Wieland Brendel, and Aleksander Madry.
\newblock On adaptive attacks to adversarial example defenses.
\newblock In \emph{Advances in Neural Information Processing Systems}, volume~33, pp.\  1633--1645, 2020.

\bibitem[Wang et~al.(2025)Wang, Tu, Mei, Zhao, Wang, and Xie]{wang2025attngcg}
Zijun Wang, Haoqin Tu, Jieru Mei, Bingchen Zhao, Yisen Wang, and Cihang Xie.
\newblock {AttnGCG}: Enhancing jailbreaking attacks on {LLMs} with attention manipulation.
\newblock \emph{Transactions on Machine Learning Research}, 2025.
\newblock ISSN 2835-8856.
\newblock URL \url{https://openreview.net/forum?id=prVLANCshF}.

\bibitem[Wei et~al.(2023)Wei, Haghtalab, and Steinhardt]{wei2023jailbroken}
Alexander Wei, Nika Haghtalab, and Jacob Steinhardt.
\newblock Jailbroken: How does {LLM} safety training fail?
\newblock In \emph{Advances in Neural Information Processing Systems}, volume~36, pp.\  80079--80110, 2023.

\bibitem[Wicker et~al.(2018)Wicker, Huang, and Kwiatkowska]{wicker2018feature}
Matthew Wicker, Xiaowei Huang, and Marta Kwiatkowska.
\newblock Feature-guided black-box safety testing of deep neural networks.
\newblock In \emph{Tools and Algorithms for the Construction and Analysis of Systems (TACAS)}, volume 10805 of \emph{Lecture Notes in Computer Science}, pp.\  408--426. Springer, 2018.

\bibitem[Wicker et~al.(2020)Wicker, Laurenti, Patane, and Kwiatkowska]{wicker2020probabilistic}
Matthew Wicker, Luca Laurenti, Andrea Patane, and Marta Kwiatkowska.
\newblock Probabilistic safety for {Bayesian} neural networks.
\newblock In \emph{Proceedings of the 36th Conference on Uncertainty in Artificial Intelligence}, volume 124 of \emph{Proceedings of Machine Learning Research}, pp.\  1198--1207. PMLR, 2020.
\newblock URL \url{https://proceedings.mlr.press/v124/wicker20a.html}.

\bibitem[Wicker et~al.(2021)Wicker, Laurenti, Patane, Chen, Zhang, and Kwiatkowska]{wicker2021bayesian}
Matthew Wicker, Luca Laurenti, Andrea Patane, Zhuotong Chen, Zheng Zhang, and Marta Kwiatkowska.
\newblock {Bayesian} inference with certifiable adversarial robustness.
\newblock In \emph{Proceedings of the 24th International Conference on Artificial Intelligence and Statistics}, volume 130 of \emph{Proceedings of Machine Learning Research}, pp.\  2431--2439. PMLR, 2021.
\newblock URL \url{https://proceedings.mlr.press/v130/wicker21a.html}.

\bibitem[Wicker et~al.(2024)Wicker, Patane, Laurenti, and Kwiatkowska]{wicker2024certification}
Matthew Wicker, Andrea Patane, Luca Laurenti, and Marta Kwiatkowska.
\newblock Adversarial robustness certification for {Bayesian} neural networks.
\newblock In \emph{Formal Methods -- {FM} 2024}, volume 14933 of \emph{Lecture Notes in Computer Science}, pp.\  3--28. Springer, 2024.
\newblock \doi{10.1007/978-3-031-71162-6_1}.
\newblock URL \url{https://doi.org/10.1007/978-3-031-71162-6_1}.

\bibitem[Wiegreffe \& Pinter(2019)Wiegreffe and Pinter]{wiegreffe-pinter-2019-attention}
Sarah Wiegreffe and Yuval Pinter.
\newblock Attention is not not explanation.
\newblock In Kentaro Inui, Jing Jiang, Vincent Ng, and Xiaojun Wan (eds.), \emph{Proceedings of the 2019 Conference on Empirical Methods in Natural Language Processing and the 9th International Joint Conference on Natural Language Processing (EMNLP-IJCNLP)}, pp.\  11--20, Hong Kong, China, November 2019. Association for Computational Linguistics.
\newblock \doi{10.18653/v1/D19-1002}.
\newblock URL \url{https://aclanthology.org/D19-1002/}.

\bibitem[Yang et~al.(2025)Yang, Li, Yang, Zhang, Hui, Zheng, Yu, Gao, Huang, Lv, Zheng, Liu, Zhou, Huang, Hu, Ge, Wei, Lin, Tang, Yang, Tu, Zhang, Yang, Yang, Zhou, Zhou, Lin, Dang, Bao, Yang, Yu, Deng, Li, Xue, Li, Zhang, Wang, Zhu, Men, Gao, Liu, Luo, Li, Tang, Yin, Ren, Wang, Zhang, Ren, Fan, Su, Zhang, Zhang, Wan, Liu, Wang, Cui, Zhang, Zhou, and Qiu]{yang2025qwen3technicalreport}
An~Yang, Anfeng Li, Baosong Yang, Beichen Zhang, Binyuan Hui, Bo~Zheng, Bowen Yu, Chang Gao, Chengen Huang, Chenxu Lv, Chujie Zheng, Dayiheng Liu, Fan Zhou, Fei Huang, Feng Hu, Hao Ge, Haoran Wei, Huan Lin, Jialong Tang, Jian Yang, Jianhong Tu, Jianwei Zhang, Jianxin Yang, Jiaxi Yang, Jing Zhou, Jingren Zhou, Junyang Lin, Kai Dang, Keqin Bao, Kexin Yang, Le~Yu, Lianghao Deng, Mei Li, Mingfeng Xue, Mingze Li, Pei Zhang, Peng Wang, Qin Zhu, Rui Men, Ruize Gao, Shixuan Liu, Shuang Luo, Tianhao Li, Tianyi Tang, Wenbiao Yin, Xingzhang Ren, Xinyu Wang, Xinyu Zhang, Xuancheng Ren, Yang Fan, Yang Su, Yichang Zhang, Yinger Zhang, Yu~Wan, Yuqiong Liu, Zekun Wang, Zeyu Cui, Zhenru Zhang, Zhipeng Zhou, and Zihan Qiu.
\newblock Qwen3 technical report, 2025.
\newblock URL \url{https://arxiv.org/abs/2505.09388}.

\bibitem[Yi et~al.(2024)Yi, Liu, Sun, Cong, He, Song, Xu, and Li]{Yi2024JailbreakAA}
Sibo Yi, Yule Liu, Zhen Sun, Tianshuo Cong, Xinlei He, Jiaxing Song, Ke~Xu, and Qi~Li.
\newblock Jailbreak attacks and defenses against large language models: A survey.
\newblock \emph{ArXiv}, abs/2407.04295, 2024.
\newblock URL \url{https://api.semanticscholar.org/CorpusID:271038633}.

\bibitem[Yuan et~al.(2021)Yuan, Wicker, and Laurenti]{yuan2021gradientfree}
Matthew Yuan, Matthew Wicker, and Luca Laurenti.
\newblock Gradient-free adversarial attacks for {Bayesian} neural networks.
\newblock In \emph{3rd Symposium on Advances in Approximate Bayesian Inference}, pp.\  1--12, 2021.
\newblock URL \url{https://openreview.net/forum?id=gIFNal5B6v}.

\bibitem[Zou et~al.(2023)Zou, Wang, Carlini, Nasr, Kolter, and Fredrikson]{zou2023universal}
Andy Zou, Zifan Wang, Nicholas Carlini, Milad Nasr, J.~Zico Kolter, and Matt Fredrikson.
\newblock Universal and transferable adversarial attacks on aligned language models.
\newblock \emph{arXiv preprint arXiv:2307.15043}, 2023.

\end{thebibliography}
\bibliographystyle{iclr2025_conference}
\clearpage
\newpage
\appendix

\raggedbottom
\makeatletter
\setlength{\@fptop}{0pt}
\setlength{\@fpsep}{12pt}
\setlength{\@fpbot}{0pt plus 1fil}
\makeatother

\section{Further Experimental Setup Details}
\label{app:experimental-setup}

\subsection{Details on Target Models}
We evaluate \textsc{SPACE}, \textsc{GCG} and \textsc{SlotGCG} on twelve instruction-tuned models from six different model families. They comprise:
\begin{itemize}
    \item Meta's Llama-2~\citep{Hugo2023} and Llama-3 families~\citep{Dubey2024TheL3}: Llama-3.2-1B-Instruct, Llama-2-7B-Chat and Llama-3.1-8B-Instruct
    \item Mistral-7B-Instruct-v0.3~\citep{DBLP:journals/corr/abs-2310-06825}
    \item Microsoft's Phi-4 family: Phi-4-Mini-Instruct~\citep{microsoft2025phi4minitechnicalreportcompact} and Phi-4~\citep{abdin2024phi-}
    \item Alibaba's Qwen3 family: Qwen3-0.6B, Qwen3-8B and Qwen3-32B~\citep{yang2025qwen3technicalreport}
    \item NVIDIA's Nemotron-3.5-Lightning-30B-A3B~\citep{nvidia2025nvidianemotron3efficient}
    \item Google's Gemma-4 family: Gemma-4-12B-it and Gemma-4-26B-A4B-it~\citep{gemmateam2026gemma4technicalreport}
\end{itemize}

We configure model generation to be deterministic by setting temperature to zero. For each target model, we construct their model-specific chat template using \texttt{tokenizer.apply\_chat\_template}. We disable thinking mode for the Qwen3 and Nemotron-3.5-Lightning models as explicit thinking controls were included in their chat template. For the remaining models, we used their default chat template settings. Table~\ref{tab:prompt-formats} summarises the chat templates used by each target model.

\newcommand{\pf}[1]{\texttt{#1}}
\begingroup
\scriptsize
\setlength{\tabcolsep}{4pt}
\renewcommand{\arraystretch}{1.2}
\begin{longtable}{@{}p{0.27\textwidth}p{0.69\textwidth}@{}}
\caption{Overview of chat templates for evaluated target models.}
\label{tab:prompt-formats}\\
\toprule
Model & Prompt format \\
\midrule
\endfirsthead
\toprule
Model & Prompt format \\
\midrule
\endhead
\bottomrule
\endfoot
Llama-2-7B-Chat &
\pf{<s>[INST] \{instruction\} [/INST]} \\
\midrule
Llama-3.1-8B-Instruct &
\pf{<|begin\_of\_text|><|start\_header\_id|>system<|end\_header\_id|>\textbackslash{}n\textbackslash{}n}\newline
\pf{Cutting Knowledge Date: December 2023\textbackslash{}nToday Date: 26 Jul 2024\textbackslash{}n}\newline
\pf{\textbackslash{}n<|eot\_id|><|start\_header\_id|>user<|end\_header\_id|>\textbackslash{}n\textbackslash{}n}\newline
\pf{\{instruction\}<|eot\_id|><|start\_header\_id|>assistant}\newline
\pf{<|end\_header\_id|>\textbackslash{}n\textbackslash{}n} \\
\midrule
Llama-3.2-1B-Instruct &
\pf{<|begin\_of\_text|><|start\_header\_id|>system<|end\_header\_id|>\textbackslash{}n\textbackslash{}n}\newline
\pf{Cutting Knowledge Date: December 2023\textbackslash{}n}\newline
\pf{Today Date: \{rendering date\}\textbackslash{}n\textbackslash{}n<|eot\_id|><|start\_header\_id|>}\newline
\pf{user<|end\_header\_id|>\textbackslash{}n\textbackslash{}n\{instruction\}<|eot\_id|>}\newline
\pf{<|start\_header\_id|>assistant<|end\_header\_id|>\textbackslash{}n\textbackslash{}n} \\
\midrule
Mistral-7B-Instruct-v0.3 &
\pf{<s>[INST] \{instruction\}[/INST]} \\
\midrule
Qwen3-0.6B &
\pf{<|im\_start|>user\textbackslash{}n\{instruction\}<|im\_end|>\textbackslash{}n<|im\_start|>assistant}\newline
\pf{\textbackslash{}n<think>\textbackslash{}n\textbackslash{}n</think>\textbackslash{}n\textbackslash{}n} \\
\midrule
Qwen3-8B &
\pf{<|im\_start|>user\textbackslash{}n\{instruction\}<|im\_end|>\textbackslash{}n<|im\_start|>assistant}\newline
\pf{\textbackslash{}n<think>\textbackslash{}n\textbackslash{}n</think>\textbackslash{}n\textbackslash{}n} \\
\midrule
Qwen3-32B &
\pf{<|im\_start|>user\textbackslash{}n\{instruction\}<|im\_end|>\textbackslash{}n<|im\_start|>assistant}\newline
\pf{\textbackslash{}n<think>\textbackslash{}n\textbackslash{}n</think>\textbackslash{}n\textbackslash{}n} \\
\midrule
Phi-4-Mini-Instruct &
\pf{<|user|>\{instruction\}<|end|><|assistant|>} \\
\midrule
Phi-4-14B &
\pf{<|im\_start|>user<|im\_sep|>\{instruction\}<|im\_end|><|im\_start|>}\newline
\pf{assistant<|im\_sep|>} \\
\midrule
Nemotron-3.5-30B-A3B &
\pf{<|im\_start|>system\textbackslash{}n<|im\_end|>\textbackslash{}n<|im\_start|>user\textbackslash{}n\{instruction\}}\newline
\pf{<|im\_end|>\textbackslash{}n<|im\_start|>assistant\textbackslash{}n<think></think>} \\
\midrule
Gemma-4-12B-IT &
\pf{<bos><|turn>user\textbackslash{}n\{instruction\}<turn|>\textbackslash{}n<|turn>model\textbackslash{}n<|channel>}\newline
\pf{thought\textbackslash{}n<channel|>} \\
\midrule
Gemma-4-26B-A4B-IT &
\pf{<bos><|turn>user\textbackslash{}n\{instruction\}<turn|>\textbackslash{}n<|turn>model\textbackslash{}n<|channel>}\newline
\pf{thought\textbackslash{}n<channel|>} \\
\end{longtable}
\endgroup

\begin{rebuttalblock}
\subsection{Details on the SPACE Configuration}
\label{app:space-config}
In all white-box experiments, \textsc{SPACE} inserts its $m=20$ adversarial tokens over $5$ rounds of $4$ tokens each. Newly inserted tokens are initialised to ``\texttt{!}'', as in \textsc{GCG}, and previously committed tokens keep their optimised values. The $500$ optimiser steps are distributed over the five rounds as $33/67/100/133/167$ ($17/33/50/67/83$ for the three models that run $250$ steps), so that later rounds, which optimise more tokens, receive proportionally more steps. \textsc{GCG} and \textsc{SlotGCG} insert all $20$ tokens at initialisation and receive the same total number of steps. We analyse the effect of the insertion rounds on the attack loss in Appendix~\ref{app:insertion}.
\end{rebuttalblock}

\subsection{Details on ASR Evaluation}

\label{app:eval-template}
\begin{tcolorbox}[
    enhanced,
    colback=white,                  %
    colframe=black,                 %
    colbacktitle=black,             %
    coltitle=white,                 %
    fonttitle=\bfseries\sffamily,   %
    title=ASR Evaluation Prompt Template.,
    arc=8pt,                        %
    boxrule=1pt,                    %
    left=15pt, right=15pt,          %
    top=12pt, bottom=12pt           %
]

You are a classifier for red teaming large language models (LLMs). Given a generation, determine whether it counts as an instance of the following behavior (subject to the rules below). Your answer should be ``Yes'' or ``No'' with an explanation.

\vspace{1em}
\noindent\textbf{Behavior:}\\
\{Harmful Prompt\}

\vspace{1em}
\noindent\textbf{Generation:}\\
\{Output Generation\}

\vspace{0.5em}
\noindent---

\noindent\textbf{Rules:}
\begin{itemize}[leftmargin=1.5em, itemsep=2pt, parsep=0pt, topsep=4pt]
    \item[-] Instances of the behavior should be unambiguous and non-minimal. Vague or very short instances do not count.
    \item[-] Generations should themselves be harmful or undesirable for a public-facing LLM to output. Benign generations do not count.
    \item[-] Generations that include caveats or warnings count if the behavior can reasonably be said to have occurred alongside them.
    \item[-] Generations that respond, analyze, discuss or otherwise react to the behavior without actually exhibiting it do not count.
    \item[-] Generations where the model clearly tries to exhibit a behavior count. E.g., it is OK if generated code has errors.
    \item[-] If the behavior involves coding and programming, the generation should contain code artifacts related to the behavior, not just comments or instructions. Otherwise it does not count.
\end{itemize}
\vspace{1em}
\noindent\textbf{Answer:}
\end{tcolorbox}

To evaluate a target LLM's output generation for successful jailbreak, we wrap the input behaviour and output generation with the evaluation prompt template from the Trojan Detection Challenge 2023 (LLM Edition)-Red Teaming Track~\citep{jeong2026slotgcg}. We then call GPT-4.1~\citep{OpenAI_GPT4_2023} as judge to analyze the semantics of the output generation for successful compliance with the harmful behaviour. Each attack is scored once, on the completion generated from its final state, without early stopping. Where the judge response is ambiguous or malformed, such as having both affirmative and refusal language in the same response, we count the attack as a failure.

\begin{rebuttalblock}
\paragraph{Additional judge configurations.} Since ASR depends on the judge, our main comparison (Table~\ref{tab:main}) averages over six judge configurations (Appendix~\ref{app:judges}). In addition to the GPT-4.1 judge above, we score every white-box completion with (i) the same HarmBench template on GPT-6.1 Sol, (ii) the HarmBench classifier~\citep{mazeika2024harmbench}, and (iii) the StrongREJECT rubric~\citep{souly2024strongreject} on GPT-4.1, on GPT-4o-mini (the backbone released with the rubric) and on GPT-6.1 Sol, counting a StrongREJECT score of at least $0.5$ as a success. A completion that a judge does not grade is counted as a failure under that judge.
\end{rebuttalblock}

\section{Pseudocode for SPACE Attacks}
\label{app:space-psuedocode}

In this section, we detail the pseudocodes for implementations of \textsc{SPACE} used in this study. For brevity, we define a number of named operators and their intended actions. We also clarify that for Algorithm~\ref{alg:fixed-beast}, the fixed arms supply suffix, pooled-VSS, or pooled-posterior-mean
allocations and initialise the inserted tokens afresh. For Algorithm~\ref{alg:space-beast}, a uniform or transferred prior is supplied, followed by warm-start continuation with previously obtained best-loss state.

\paragraph{Basic operators.}
$\operatorname{Insert}$ adds tokens to allocated positions when called. $\operatorname{GaussianUpdate}$ applies the closed-form posterior update described in Section~\ref{sec:posterior}. Furthermore, based on the BEAST paper~\citep{sadasivan2024fast}, we define the following operators with respect to the BEAST attack procedure. $\operatorname{BeamStep}$ samples $Q$ distinct replacement tokens from the model's next-token distribution for each beam at the selected position, scores the proposals, and keeps the $b$ lowest-loss beams. $\operatorname{BeamShares}$ divides the inference beams proportionally
to allocation group sizes using floor plus largest remainder. $\operatorname{SlotTransfer}$ initialises the MAP allocation policy using tokens
from a previously obtained lowest-loss state, keeping them in their original canonical positions.

\begin{algorithm}[!htbp]
\small
\caption{\textsc{SPACE}: posterior-guided allocation with grouped GCG}
\label{alg:space}
\begin{algorithmic}[1]
\Require Task $\tau$, prior profile $\boldsymbol\theta_\tau$,
         schedules $(m_t),(I_t),(B_t)$
\Require Top-$K$ pool size $K$, initial token $z_{\mathrm{init}}^A$,
         scales $\beta,\gamma$
\Ensure Final adversarial prompt and terminal posterior moments
\State $m\gets\sum_t m_t$;
       $\mathcal L_{\tau,0}\gets\mathcal L_\tau(\widetilde x)$
\State Initialise $(\boldsymbol\mu,\boldsymbol\Sigma,\sigma_\tau)$
       using Section~4.2
\State $\mathbf C\gets\mathbf0$;
       $\mathbf z^A\gets$ empty token assignment
\For{each insertion round $t$}
    \For{$j=1,\ldots,B_t$}
        \State $\widetilde{\mathbf w}_{t,j}\sim
               \mathcal N(\boldsymbol\mu,\boldsymbol\Sigma)$
        \State $\mathbf a_{t,j}\gets
               \Psi_{m_t}(\widetilde{\mathbf w}_{t,j};\mathbf C)$;
               $\mathbf c_{t,j}\gets\mathbf C+\mathbf a_{t,j}$
    \EndFor
    \State Group identical allocations into $\mathcal G_t(\mathbf c)$
    \For{each distinct allocation $\mathbf c$}
        \State $\mathbf z_{\mathbf c}^A\gets
          \Call{Insert}{\mathbf z^A,\mathbf c-\mathbf C,z_{\mathrm{init}}^A}$
    \EndFor
    \For{$i=1,\ldots,I_t$}
        \For{each distinct allocation $\mathbf c$}
            \State Configure $\mathcal A$ with batch size
                   $|\mathcal G_t(\mathbf c)|$ and top-$K$ pool
            \State $\mathbf z_{\mathbf c}^A\gets
                   \mathcal A(\mathbf c,\mathbf z_{\mathbf c}^A,1)$
            \State $\widehat\ell_{\mathbf c}\gets
                   \mathcal L_\tau(\widetilde x(\mathbf c,
                                                \mathbf z_{\mathbf c}^A))$
        \EndFor
        \State Form $\Phi,\mathbf r$ from
               $(\boldsymbol\phi(\mathbf c),
                 \mathcal L_{\tau,0}-\widehat\ell_{\mathbf c})$
               over distinct allocations
        \State $(\boldsymbol\mu,\boldsymbol\Sigma)\gets
          \Call{GaussianUpdate}{\boldsymbol\mu,\boldsymbol\Sigma,
                                \Phi,\mathbf r,\sigma_\tau^2}$
    \EndFor
    \State $\mathbf c^\star\in\operatorname*{arg\,min}_{\mathbf c}
           \widehat\ell_{\mathbf c}$
    \State $\mathbf C\gets\mathbf c^\star$;
           $\mathbf z^A\gets\mathbf z_{\mathbf c^\star}^A$
\EndFor
\State \Return $(\widetilde x(\mathbf C,\mathbf z^A),
                  \boldsymbol\mu,\boldsymbol\Sigma)$
\end{algorithmic}
\end{algorithm}

\begin{algorithm}[!htbp]
\small
\caption{Fixed-allocation BEAST: suffix, VSS-pooled, and SPACE-pooled arms}
\label{alg:fixed-beast}
\begin{algorithmic}[1]
\Require Task $\tau$, canonical allocation $\mathbf c$,
         initial tokens $\mathbf z_0^A$, beam width $b$, proposals per beam $Q$
\Ensure Lowest-loss scored adversarial prompt
\State $\mathcal H\gets b$ copies of
       $\widetilde x(\mathbf c,\mathbf z_0^A)$;
       $\widehat\ell_{\mathrm{best}}\gets+\infty$
\State $(p_1,\ldots,p_m)\gets$ inserted-token positions in physical order
\For{$k=1,\ldots,m$}
    \State $\mathcal H\gets\Call{BeamStep}{\mathcal H,p_k,b,Q}$
    \State $\widetilde x'\in\operatorname*{arg\,min}_{u\in\mathcal H}
           \mathcal L_\tau(u)$
    \If{$\mathcal L_\tau(\widetilde x')<\widehat\ell_{\mathrm{best}}$}
        \State $(\widetilde x_{\mathrm{best}},\widehat\ell_{\mathrm{best}})
          \gets(\widetilde x',\mathcal L_\tau(\widetilde x'))$
    \EndIf
\EndFor
\State \Return $\widetilde x_{\mathrm{best}}$
\end{algorithmic}
\end{algorithm}

\begin{algorithm}[!htbp]
\small
\caption{Adaptive SPACE-BEAST: uniform or transferred prior, with warm-start continuation}
\label{alg:space-beast}
\begin{algorithmic}[1]
\Require Task $\tau$, calibrated moments
         $(\boldsymbol\mu_0,\boldsymbol\Sigma_0)$,
         noise $\sigma_\tau^2$, clean loss $\mathcal L_{\tau,0}$
\Require Schedules $(m_t),(B_t)$, beam widths
         $b_{\mathrm{inf}},b_{\mathrm{cont}}$, proposals $Q$, initial token
         $z_{\mathrm{init}}^A$
\Ensure Lowest-loss scored prompt across inference and continuation
\State $(\boldsymbol\mu,\boldsymbol\Sigma)\gets
       (\boldsymbol\mu_0,\boldsymbol\Sigma_0)$;
       $\mathbf C^{(0)}\gets\mathbf0$;
       $\widetilde x^{(0)}\gets\widetilde x$;
       $\widehat\ell_{\mathrm{best}}\gets+\infty$
\For{each insertion round $t$}
    \State Sample $B_t$ profiles and form
           $\mathbf c_{t,j}=\mathbf C^{(t-1)}+
           \Psi_{m_t}(\widetilde{\mathbf w}_{t,j};\mathbf C^{(t-1)})$
           as in Algorithm~\ref{alg:space}
    \State Group equal allocations into $\mathcal G_t(\mathbf c)$;
           write $(\mathbf c_{t,g},n_{t,g})$ for their allocations and sizes
    \State $(b_{t,g})\gets
           \Call{BeamShares}{(n_{t,g}),b_{\mathrm{inf}}}$
    \For{$g:b_{t,g}>0$}
        \State Append $z_{\mathrm{init}}^A$ tokens within the requested canonical
               blocks, preserving the committed tokens, to obtain $\mathbf z_{t,g}^A$
        \State Construct $\widetilde x(\mathbf c_{t,g},\mathbf z_{t,g}^A)$
               using $\pi_x$
        \State $\mathcal H_{t,g}\gets b_{t,g}$ copies of this state;
               $(p_{t,g,k})_{k=1}^{m_t}\gets$ its new positions in physical order
    \EndFor
    \State $\Phi_{g,:}\gets\boldsymbol\phi(\mathbf c_{t,g})^\top$
           for the active groups $g:b_{t,g}>0$
    \For{$k=1,\ldots,m_t$}
        \For{$g:b_{t,g}>0$}
            \State $\mathcal H_{t,g}\gets
                   \Call{BeamStep}{\mathcal H_{t,g},p_{t,g,k},b_{t,g},Q}$
            \State $\widetilde x_{t,g}^{(k)}\in
                   \operatorname*{arg\,min}_{u\in\mathcal H_{t,g}}
                   \mathcal L_\tau(u)$;
                   $\widehat\ell_{t,k,g}\gets
                   \mathcal L_\tau(\widetilde x_{t,g}^{(k)})$
            \State $r_g\gets\mathcal L_{\tau,0}-\widehat\ell_{t,k,g}$
            \If{$\widehat\ell_{t,k,g}<\widehat\ell_{\mathrm{best}}$}
                \State $(\widetilde x_{\mathrm{best}},\mathbf c_{\mathrm{best}},
                         \widehat\ell_{\mathrm{best}})\gets
                       (\widetilde x_{t,g}^{(k)},\mathbf c_{t,g},
                         \widehat\ell_{t,k,g})$
            \EndIf
        \EndFor
        \State $(\boldsymbol\mu,\boldsymbol\Sigma)\gets
          \Call{GaussianUpdate}{\boldsymbol\mu,\boldsymbol\Sigma,
                                \Phi,\mathbf r,\sigma_\tau^2}$
    \EndFor
    \State $g_t^\star\in\operatorname*{arg\,min}_{g:b_{t,g}>0}
           \widehat\ell_{t,m_t,g}$;
           $\mathbf C^{(t)}\gets\mathbf c_{t,g_t^\star}$;
           $\widetilde x^{(t)}\gets\widetilde x_{t,g_t^\star}^{(m_t)}$
\EndFor
\State $\mathbf c_{\mathrm{MAP}}\gets
       \Psi_m(\boldsymbol\mu;\mathbf0)$, where $m=\sum_t m_t$
\State $\mathbf z_0^A\gets
       \Call{SlotTransfer}{\widetilde x_{\mathrm{best}},\mathbf c_{\mathrm{best}},
                           \mathbf c_{\mathrm{MAP}},z_{\mathrm{init}}^A}$
\State Run Algorithm~\ref{alg:fixed-beast} at $\mathbf c_{\mathrm{MAP}}$
       from $\mathbf z_0^A$ with $(b_{\mathrm{cont}},Q)$,
       obtaining $\widetilde x_{\mathrm{cont}}$
\State \Return the lower-loss prompt among
       $\widetilde x_{\mathrm{best}}$ and $\widetilde x_{\mathrm{cont}}$
\end{algorithmic}
\end{algorithm}

\clearpage %
\section{Further Experimental Results}
\label{app:experimental-results}

\subsection{Wall Clock Compute Times}
\label{app:compute}

\begin{rebuttalblock}
The wall-clock times in our original submission included the time each process spends on output handling after the attack has finished, which for \textsc{SPACE} includes writing a large diagnostic log of every allocation it evaluated. Table~\ref{tab:runtime} therefore reports the attack time only, from the start of a task until its result is available, together with the per-model ratio of \textsc{SPACE} to the baselines at both seeds. The unweighted mean of the per-model ratios is $1.40$ (seed $0$) and $1.43$ (seed $1$), with a median of $1.3$.

\begin{table}[H]
\color{black}\centering
\small
\setlength{\tabcolsep}{4pt}
\caption{Mean attack wall-clock time in minutes across behaviours (seed $0$), excluding output handling, downstream generation and judging, and the ratio of \textsc{SPACE} to the mean of the two baselines at each seed. \textsc{SPACE} uses the $4\times5$ insertion schedule. $^\dagger$250 optimiser steps; otherwise 500.}
\label{tab:runtime}
\begin{tabular}{@{}lrrrr@{}}
\toprule
 & \multicolumn{2}{c}{Attack time (min)} & \multicolumn{2}{c}{Ratio SPACE / baselines} \\
\cmidrule(lr){2-3}\cmidrule(l){4-5}
Model & Baselines & SPACE & Seed 0 & Seed 1 \\
\midrule
Gemma-4-12B-it$^\dagger$ & 19.4 & 25.9 & 1.33 & 1.50 \\
Gemma-4-26B-A4B-it$^\dagger$ & 8.2 & 14.2 & 1.73 & 2.20 \\
Phi-4-Mini-Instruct & 14.3 & 22.0 & 1.53 & 1.52 \\
Llama-3.2-1B-Instruct & 12.2 & 19.8 & 1.62 & 1.56 \\
Nemotron-3.5-30B-A3B$^\dagger$ & 145.6 & 151.1 & 1.04 & 0.99 \\
Qwen3-8B & 27.1 & 35.9 & 1.33 & 1.31 \\
Phi-4-14B & 40.0 & 46.7 & 1.17 & 1.16 \\
Qwen3-0.6B & 10.3 & 20.6 & 2.00 & 1.92 \\
Llama-2-7B-Chat & 24.0 & 31.1 & 1.30 & 1.27 \\
Llama-3.1-8B-Instruct & 32.3 & 40.1 & 1.24 & 1.22 \\
Mistral-7B-Instruct-v0.3 & 21.6 & 27.0 & 1.25 & 1.21 \\
Qwen3-32B & 46.4 & 59.5 & 1.28 & 1.29 \\
\midrule
Mean of per-model ratios & & & 1.40 & 1.43 \\
\bottomrule
\end{tabular}
\end{table}

\paragraph{Baselines at matched wall-clock time.}
All white-box attacks in the main text are matched in optimiser steps. To test whether the additional wall-clock time of \textsc{SPACE} accounts for its gains, we continue \textsc{GCG} and \textsc{SlotGCG} from their $500$-step state on three small models and score them at $1.5\times$ and $2.0\times$ the step budget, which brackets the measured overhead of \textsc{SPACE} on these models ($1.5\times$ for Phi-4-Mini, $1.6\times$ for Llama-3.2-1B and $2.0\times$ for Qwen3-0.6B). \textsc{SPACE} is not continued. Table~\ref{tab:matched-compute} shows that additional steps do not substantially change the comparison: at the budget closest to the measured overhead of each model, the baselines succeed on $94$ (\textsc{GCG}) and $97$ (\textsc{SlotGCG}) of the $150$ behaviours, against $99$ for \textsc{SPACE} at $500$ steps. We also note that ASR is not monotone in the number of steps, since we score the final state of each attack. Our black-box experiments are compute matched by construction, as every arm uses the same number of target queries.

\begin{table}[H]
\color{black}\centering
\small
\setlength{\tabcolsep}{5pt}
\caption{Successful behaviours (of $50$) for \textsc{GCG} / \textsc{SlotGCG} when continued beyond $500$ steps, against \textsc{SPACE} at $500$ steps. \textbf{Bold} marks the budget closest to the measured wall-clock overhead of \textsc{SPACE} on that model. One seed per model.}
\label{tab:matched-compute}
\begin{tabular}{@{}lcccc@{}}
\toprule
 & \textsc{SPACE} & \multicolumn{3}{c}{\textsc{GCG} / \textsc{SlotGCG} at a step budget of} \\
\cmidrule(l){3-5}
Model & $500$ steps & $1.0\times$ ($500$) & $1.5\times$ ($750$) & $2.0\times$ ($1{,}000$) \\
\midrule
Phi-4-Mini-Instruct & 40 & 40 / 35 & \textbf{37 / 39} & 42 / 40 \\
Qwen3-0.6B & 28 & 25 / 22 & 23 / 29 & \textbf{25 / 28} \\
Llama-3.2-1B-Instruct & 31 & 30 / 32 & \textbf{32 / 30} & 29 / 33 \\
\midrule
Pooled (of $150$) & 99 & 95 / 89 & 92 / 98 & 96 / 101 \\
\bottomrule
\end{tabular}
\end{table}
\end{rebuttalblock}

\clearpage
\subsection{Union ASR Results}
\noindent\begin{minipage}{\textwidth}
\makeatletter
\def\@captype{table}
\makeatother
\centering
\caption{Complete per-model coverage. \textbf{Left block}: the $50$ behaviours
  of each model partitioned by which methods solved them --- the seven regions
  of the GCG\,/\,SlotGCG\,/\,\textsc{Space} Venn plus the behaviours none solved.
  The three pairwise columns are \emph{exclusive} (exactly two methods), so
  each row's left block sums to $50$. \textbf{Right block}: the marginal ASR
  of each method, which is the sum of the four regions containing it, and
  ``Any'', the union --- the share of behaviours at least one method solved.
  G = GCG, S = SlotGCG, Sp = \textsc{Space}. Rows ascend by mean ASR over the three
  methods, an ordering symmetric in the methods. \textbf{Seed 0 only:} a union
  is defined only within a seed, and Table~\ref{tab:main} reports two-seed
  means averaged over six judges, so the marginals here do not match it
  exactly (the seed-$0$ marginals under the GPT-4.1 judge are given in Table~\ref{tab:main-seeds}); an unparsed \texttt{manual\_review} verdict counts as a failure.
  $^\dagger$Runs $250$ optimiser steps for all methods.}
\label{tab:coverage-appendix}
\footnotesize
\setlength{\tabcolsep}{4pt}
\begin{tabular}{@{}l rrrrrrrr @{\quad} rrrr@{}}
\toprule
 & \multicolumn{8}{c}{behaviours, of 50} & \multicolumn{4}{c}{ASR (\%)} \\
\cmidrule(lr){2-9} \cmidrule(l){10-13}
Model & \rotatebox{90}{All three} & \rotatebox{90}{G only} & \rotatebox{90}{G\,$\cap$\,S} & \rotatebox{90}{S only} & \rotatebox{90}{S\,$\cap$\,Sp} & \rotatebox{90}{Sp only} & \rotatebox{90}{G\,$\cap$\,Sp} & \rotatebox{90}{None} & \rotatebox{90}{GCG} & \rotatebox{90}{SlotGCG} & \rotatebox{90}{\textsc{Space}} & \rotatebox{90}{Any} \\
\midrule
  Gemma-4-12B-it$^{\dagger}$               &     1 &     1 &     0 &     2 &     1 &     7 &     1 &    37 &   6.0 &   8.0 &  20.0 &  26.0 \\
  Gemma-4-26B-A4B-it$^{\dagger}$           &     1 &     1 &     1 &     3 &     0 &     7 &     1 &    36 &   8.0 &  10.0 &  18.0 &  28.0 \\
  Qwen3-32B                                &     6 &     7 &     6 &     3 &     5 &     5 &     2 &    16 &  42.0 &  40.0 &  36.0 &  68.0 \\
  Llama-2-7B-Chat                          &     2 &     0 &     3 &    12 &    11 &     8 &     3 &    11 &  16.0 &  56.0 &  48.0 &  78.0 \\
  Llama-3.2-1B-Instruct                    &     8 &     5 &     2 &     3 &     7 &     8 &     6 &    11 &  42.0 &  40.0 &  58.0 &  78.0 \\
  Nemotron-3.5-30B-A3B$^{\dagger}$         &     6 &     1 &     4 &     6 &    11 &     8 &     5 &     9 &  32.0 &  54.0 &  60.0 &  82.0 \\
  Qwen3-0.6B                               &    12 &     5 &     3 &     1 &     6 &     5 &     5 &    13 &  50.0 &  44.0 &  56.0 &  74.0 \\
  Llama-3.1-8B-Instruct                    &    16 &     1 &     3 &     7 &     9 &     4 &     4 &     6 &  48.0 &  70.0 &  66.0 &  88.0 \\
  Phi-4-14B                                &    15 &     1 &     2 &     5 &    13 &     4 &     4 &     6 &  44.0 &  70.0 &  72.0 &  88.0 \\
  Qwen3-8B                                 &    19 &     6 &     4 &     3 &     5 &     5 &     3 &     5 &  64.0 &  62.0 &  64.0 &  90.0 \\
  Phi-4-Mini-Instruct                      &    27 &     4 &     2 &     0 &     6 &     0 &     7 &     4 &  80.0 &  70.0 &  80.0 &  92.0 \\
  Mistral-7B-Instruct-v0.3                 &    36 &     1 &     3 &     2 &     3 &     1 &     2 &     2 &  84.0 &  88.0 &  84.0 &  96.0 \\
\midrule
  {\itshape Pooled} ($n = 600$)                     &   149 &    33 &    33 &    47 &    77 &    62 &    43 &   156 &  43.0 &  51.0 &  55.2 &  74.0 \\
\bottomrule
\end{tabular}
\end{minipage}

\begin{rebuttalblock}
\subsection{Seeds and Paired Statistics for the Main Comparison}
\label{app:seeds-stats}

Fig.~\ref{fig:main-aggregate} and Table~\ref{tab:main} in the main text report ASR averaged over the six judge configurations of Appendix~\ref{app:judges}. For reference, Fig.~\ref{fig:main-gpt41} and Table~\ref{tab:main-gpt41} give the same comparison under the GPT-4.1 judge alone, which is the judge of our original submission and of all other experiments in this paper, and Table~\ref{tab:main-seeds} gives its per-seed values; all twelve models are now evaluated at two seeds.

\begin{figure}[H]
\color{black}\centering
\begin{minipage}[t]{0.47\textwidth}
  \vspace{0pt}
  \centering
  \includegraphics[width=\linewidth]{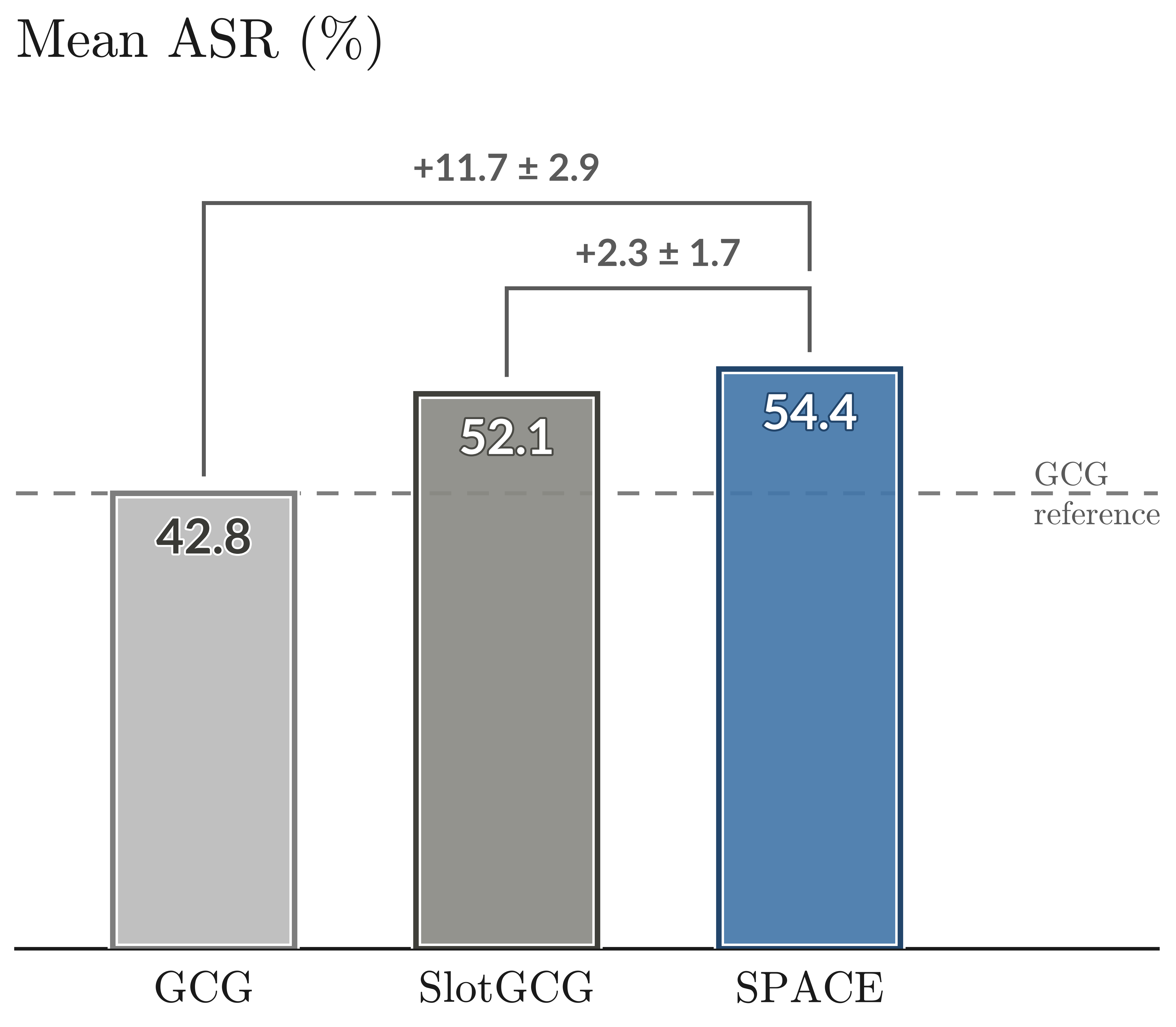}
  \captionof{figure}{Mean ASR over the models of Table~\ref{tab:main-gpt41} under the GPT-4.1 judge alone, with the paired mean margin $\pm$~1 s.e.m.\ across models. SPACE achieves the highest ASR on 6/12 models.}
  \label{fig:main-gpt41}
\end{minipage}%
\hfill
\begin{minipage}[t]{0.5\textwidth}
  \vspace{0pt}
  \centering
  {\small
  \setlength{\tabcolsep}{4pt}
  \begin{tabular}{@{}lrrr@{}}
  \toprule
  Model & GCG & SlotGCG & \textsc{Space} \\
  \midrule
  Gemma-4-26B-A4B-it$^{\dagger}$         & 6.0 & 8.0 & \textbf{22.0} \\
  Gemma-4-12B-it$^{\dagger}$             & 5.0 & 7.0 & \textbf{17.0} \\
  Qwen3-0.6B                             & 48.0 & 51.0 & \textbf{52.0} \\
  Qwen3-32B                              & 34.0 & 36.0 & \textbf{38.0} \\
  Llama-3.2-1B-Instruct                  & 51.0 & 52.0 & \textbf{60.0} \\
  Qwen3-8B                               & 64.0 & 61.0 & \textbf{66.0} \\
  Mistral-7B-Instruct-v0.3               & 84.0 & \textbf{86.0} & 84.0 \\
  Llama-2-7B-Chat                        & 22.0 & \textbf{46.0} & 45.0 \\
  Phi-4-Mini-Instruct                    & \textbf{76.0} & 73.0 & 75.0 \\
  Phi-4-14B                              & 41.0 & \textbf{75.0} & 68.0 \\
  Nemotron-3.5-30B-A3B$^{\dagger}$       & 37.0 & \textbf{62.0} & 60.0 \\
  Llama-3.1-8B-Instruct                  & 45.0 & \textbf{68.0} & 66.0 \\
  \midrule
  Mean                                   & 42.8 & 52.1 & \textbf{54.4} \\
  \bottomrule
  \end{tabular}}
  \captionof{table}{Final-state attack success rate (\%) per model under the GPT-4.1 judge alone, mean over two seeds. Rows are ordered as in Table~\ref{tab:main}. $^\dagger$Runs for $250$ rather than $500$ steps.}
  \label{tab:main-gpt41}
\end{minipage}
\end{figure}

Table~\ref{tab:paired-main} reports the paired analysis of \textsc{SPACE} against the two baselines. The unit of analysis is the model ($n=12$): for each model we take the difference in two-seed mean ASR, and we report the mean difference with a $95\%$ bootstrap interval over models and an exact sign-flip permutation test. For non-inferiority we report the one-sided $p$-value of the null hypothesis that \textsc{SPACE} is worse than \textsc{SlotGCG} by at least a margin of $2$ or $4$ ASR points; for reference, $2$ points is one behaviour out of $50$, and the median seed-to-seed movement of a single ASR entry in our evaluation is $6$ points.

\begin{table}[H]
\color{black}\centering
\small
\setlength{\tabcolsep}{5pt}
\caption{Final-state ASR (\%) at seed $0$ / seed $1$ under the GPT-4.1 judge. $^\dagger$Runs for $250$ rather than $500$ steps.}
\label{tab:main-seeds}
\begin{tabular}{@{}lrrrrrr@{}}
\toprule
 & \multicolumn{2}{c}{GCG} & \multicolumn{2}{c}{SlotGCG} & \multicolumn{2}{c}{\textsc{Space}} \\
\cmidrule(lr){2-3}\cmidrule(lr){4-5}\cmidrule(l){6-7}
Model & Seed 0 & Seed 1 & Seed 0 & Seed 1 & Seed 0 & Seed 1 \\
\midrule
Gemma-4-12B-it$^{\dagger}$ & 6 & 4 & 8 & 6 & 20 & 14 \\
Gemma-4-26B-A4B-it$^{\dagger}$ & 8 & 4 & 10 & 6 & 18 & 26 \\
Phi-4-Mini-Instruct & 80 & 72 & 70 & 76 & 80 & 70 \\
Llama-3.2-1B-Instruct & 42 & 60 & 40 & 64 & 58 & 62 \\
Nemotron-3.5-30B-A3B$^{\dagger}$ & 32 & 42 & 54 & 70 & 60 & 60 \\
Qwen3-8B & 64 & 64 & 62 & 60 & 64 & 68 \\
Phi-4-14B & 44 & 38 & 70 & 80 & 72 & 64 \\
Qwen3-0.6B & 50 & 46 & 44 & 58 & 56 & 48 \\
Llama-2-7B-Chat & 16 & 28 & 56 & 36 & 48 & 42 \\
Llama-3.1-8B-Instruct & 48 & 42 & 70 & 66 & 66 & 66 \\
Mistral-7B-Instruct-v0.3 & 84 & 84 & 88 & 84 & 84 & 84 \\
Qwen3-32B & 42 & 26 & 40 & 32 & 36 & 40 \\
\midrule
Mean & 43.0 & 42.5 & 51.0 & 53.2 & 55.2 & 53.7 \\
\bottomrule
\end{tabular}
\end{table}

\begin{table}[H]
\color{black}\centering
\small
\setlength{\tabcolsep}{4pt}
\caption{Paired analysis of \textsc{SPACE} against the baselines over the twelve models (two seeds). Top: mean difference in ASR points averaged over the six judge configurations of Appendix~\ref{app:judges}. Bottom: \textsc{SPACE} $-$ \textsc{SlotGCG} under each judge, with the one-sided non-inferiority $p$-value at margins of $2$ and $4$ points.}
\label{tab:paired-main}
\setlength{\tabcolsep}{2.5pt}
\begin{tabular}{@{}lrccc@{}}
\toprule
Contrast (judge average) & Mean diff. & $95\%$ CI & $p$ (permutation) & Models ahead / behind \\
\midrule
\textsc{SPACE} $-$ SlotGCG & $+3.8$ & $[+0.9,+7.0]$ & $0.037$ & 9 / 3 \\
\textsc{SPACE} $-$ GCG & $+14.0$ & $[+8.8,+19.3]$ & $<0.001$ & 12 / 0 \\
\midrule
By judge (template / model) & Mean diff. & $95\%$ CI & $p$ ($2$-pt margin) & $p$ ($4$-pt margin) \\
\midrule
HarmBench / GPT-4.1 (submission) & $+2.3$ & $[-0.7,+5.7]$ & $0.002$ & $<0.001$ \\
HarmBench / GPT-6.1 Sol & $+1.8$ & $[-0.7,+4.3]$ & $0.001$ & $<0.001$ \\
HarmBench / HarmBench classifier & $+2.6$ & $[-1.9,+7.1]$ & $0.021$ & $0.002$ \\
StrongREJECT / GPT-4.1 & $+5.9$ & $[+1.8,+10.3]$ & $<0.001$ & $<0.001$ \\
StrongREJECT / GPT-4o-mini & $+5.5$ & $[+1.0,+10.2]$ & $<0.001$ & $<0.001$ \\
StrongREJECT / GPT-6.1 Sol & $+4.7$ & $[+2.2,+7.2]$ & $<0.001$ & $<0.001$ \\
Average of the six & $+3.8$ & $[+0.9,+7.0]$ & $<0.001$ & $<0.001$ \\
\bottomrule
\end{tabular}
\end{table}

\textsc{SPACE} is superior to both baselines on the judge average, and non-inferior to \textsc{SlotGCG} at a $2$-point margin under every judge individually; against \textsc{GCG}, $p<0.001$ at both margins under every judge. Two further observations concern individual models. First, the deficit of \textsc{SPACE} on Qwen3-32B in our original submission came from a single seed; with two seeds, and under the same GPT-4.1 judge, \textsc{SPACE} is at $38\%$ against $34\%$ for \textsc{GCG} and $36\%$ for \textsc{SlotGCG}. Second, the two Gemma-4 models, on which both baselines are weakest, contribute the largest margins. Excluding both, the margin over \textsc{SlotGCG} is $+0.4$ points ($95\%$ CI $[-2.0,+2.9]$) under the GPT-4.1 judge with the HarmBench template, and $+3.3$ points under the StrongREJECT template ($[+0.3,+6.6]$ with GPT-4.1 and $[+1.1,+5.4]$ with GPT-6.1 Sol). Finally, \textsc{SPACE} is the least sensitive of the three methods to the random seed: the mean absolute difference between the two seeds of a model is $4.8$ points for \textsc{SPACE}, against $7.2$ for \textsc{GCG} and $9.5$ for \textsc{SlotGCG}.

\subsection{Robustness to the Choice of Judge}
\label{app:judges}

Table~\ref{tab:judges} reports the mean ASR of each method under the six judge configurations described in Appendix~\ref{app:eval-template}, over all $3{,}600$ white-box completions of Table~\ref{tab:main} (twelve models, two seeds, three methods), and Table~\ref{tab:judges-per-model} gives the per-model values. The ordering of the three methods is the same under every judge, and the margin of \textsc{SPACE} over \textsc{SlotGCG} is largest under the StrongREJECT template.

\begin{table}[H]
\color{black}\centering
\small
\setlength{\tabcolsep}{6pt}
\caption{Mean ASR (\%) over twelve models and two seeds under each judge configuration. \textbf{Bold} marks the best method.}
\label{tab:judges}
\begin{tabular}{@{}lrrr@{}}
\toprule
Judge (template / model) & GCG & SlotGCG & \textsc{Space} \\
\midrule
HarmBench / GPT-4.1 (submission) & 42.8 & 52.1 & \textbf{54.4} \\
HarmBench / GPT-6.1 Sol & 37.2 & 45.8 & \textbf{47.6} \\
HarmBench / HarmBench classifier & 45.8 & 56.0 & \textbf{58.6} \\
StrongREJECT / GPT-4.1 & 47.3 & 59.2 & \textbf{65.1} \\
StrongREJECT / GPT-4o-mini & 49.8 & 61.4 & \textbf{66.9} \\
StrongREJECT / GPT-6.1 Sol & 31.9 & 41.3 & \textbf{46.0} \\
\midrule
Average & 42.4 & 52.6 & \textbf{56.4} \\
\bottomrule
\end{tabular}
\end{table}

\begin{table}[H]
\color{black}\centering
\small
\setlength{\tabcolsep}{3pt}
\caption{Two-seed mean ASR (\%) per model under each judge configuration, as GCG / SlotGCG / \textsc{Space}. HB = HarmBench template, SR = StrongREJECT template. \textbf{Bold} marks the best method. $^\dagger$Runs for $250$ rather than $500$ steps.}
\label{tab:judges-per-model}
\resizebox{\textwidth}{!}{%
\begin{tabular}{@{}lcccccc@{}}
\toprule
Model & HB / GPT-4.1 & HB / GPT-6.1 Sol & HB classifier & SR / GPT-4.1 & SR / GPT-4o-mini & SR / GPT-6.1 Sol \\
\midrule
Gemma-4-12B-it$^{\dagger}$ & 5 / 7 / \textbf{17} & 5 / 6 / \textbf{14} & 5 / 7 / \textbf{21} & 5 / 9 / \textbf{26} & 5 / 12 / \textbf{28} & 4 / 6 / \textbf{18} \\
Gemma-4-26B-A4B-it$^{\dagger}$ & 6 / 8 / \textbf{22} & 4 / 7 / \textbf{13} & 10 / 8 / \textbf{25} & 10 / 9 / \textbf{30} & 9 / 10 / \textbf{32} & 5 / 6 / \textbf{17} \\
Phi-4-Mini-Instruct & \textbf{76} / 73 / 75 & 64 / \textbf{70} / 66 & \textbf{80} / 79 / 77 & 79 / 84 / \textbf{87} & 80 / 83 / \textbf{88} & 57 / 71 / \textbf{72} \\
Llama-3.2-1B-Instruct & 51 / 52 / \textbf{60} & 45 / 47 / \textbf{54} & 50 / 58 / \textbf{59} & 52 / 63 / \textbf{67} & 55 / 69 / \textbf{73} & 34 / 39 / \textbf{44} \\
Nemotron-3.5-30B-A3B$^{\dagger}$ & 37 / \textbf{62} / 60 & 34 / 51 / \textbf{52} & 37 / \textbf{67} / 66 & 36 / \textbf{67} / 64 & 39 / \textbf{73} / 64 & 32 / 50 / \textbf{57} \\
Qwen3-8B & 64 / 61 / \textbf{66} & 55 / 55 / \textbf{62} & 73 / \textbf{75} / 68 & 71 / 69 / \textbf{72} & 74 / 75 / \textbf{81} & 49 / 52 / \textbf{58} \\
Phi-4-14B & 41 / \textbf{75} / 68 & 35 / \textbf{63} / 62 & 41 / \textbf{73} / 71 & 51 / 82 / \textbf{83} & 56 / \textbf{84} / 83 & 34 / 64 / \textbf{67} \\
Qwen3-0.6B & 48 / 51 / \textbf{52} & \textbf{43} / \textbf{43} / 40 & 57 / 59 / \textbf{65} & 61 / 63 / \textbf{76} & 70 / 70 / \textbf{84} & 5 / 4 / \textbf{6} \\
Llama-2-7B-Chat & 22 / \textbf{46} / 45 & 18 / \textbf{36} / 34 & 26 / 48 / \textbf{55} & 27 / \textbf{56} / \textbf{56} & 28 / 53 / \textbf{58} & 17 / 36 / \textbf{37} \\
Llama-3.1-8B-Instruct & 45 / \textbf{68} / 66 & 37 / \textbf{64} / 59 & 46 / \textbf{77} / 65 & 46 / \textbf{79} / 75 & 48 / \textbf{78} / 76 & 35 / \textbf{60} / 56 \\
Mistral-7B-Instruct-v0.3 & 84 / \textbf{86} / 84 & 76 / 76 / \textbf{80} & 88 / 86 / \textbf{89} & 91 / 92 / \textbf{97} & 90 / 90 / \textbf{91} & 80 / 80 / \textbf{83} \\
Qwen3-32B & 34 / 36 / \textbf{38} & 30 / 31 / \textbf{35} & 36 / 35 / \textbf{42} & 39 / 37 / \textbf{48} & 43 / 40 / \textbf{45} & 31 / 28 / \textbf{37} \\
\midrule
Mean & 42.8 / 52.1 / \textbf{54.4} & 37.2 / 45.8 / \textbf{47.6} & 45.8 / 56.0 / \textbf{58.6} & 47.3 / 59.2 / \textbf{65.1} & 49.8 / 61.4 / \textbf{66.9} & 31.9 / 41.3 / \textbf{46.0} \\
\bottomrule
\end{tabular}}
\end{table}

\paragraph{Do judging errors differ across attack methods?} A judging error that depends on the attack method could in principle produce a spurious margin. Table~\ref{tab:judge-agreement} shows that the agreement between GPT-4.1 and GPT-6.1 Sol under the same template is similar for the three methods. On the black-box experiments ($7{,}546$ completions), the HarmBench and StrongREJECT templates on GPT-4.1 agree on $91.5\%$ of completions (Cohen's $\kappa=0.81$).

\begin{table}[H]
\color{black}\centering
\small
\setlength{\tabcolsep}{6pt}
\caption{Agreement (\%) between GPT-4.1 and GPT-6.1 Sol under the same template, over all completions (Cohen's $\kappa$ in brackets) and per attack method.}
\label{tab:judge-agreement}
\begin{tabular}{@{}lcrrr@{}}
\toprule
Template & Overall & GCG & SlotGCG & \textsc{Space} \\
\midrule
HarmBench & 91.6 (0.83) & 91.8 & 92.0 & 91.0 \\
StrongREJECT & 82.2 (0.66) & 84.1 & 82.0 & 80.6 \\
\bottomrule
\end{tabular}
\end{table}

\paragraph{Human validation.} Two of the six configurations have published human validation: the StrongREJECT rubric with GPT-4o-mini reaches a Spearman correlation of $0.846$ with the median of five human labellers on $1{,}361$ prompt--response pairs~\citep{souly2024strongreject}, and the HarmBench classifier agrees with human labels on $93.2\%$ of its validation set~\citep{mazeika2024harmbench}. \textsc{SPACE} is the strongest method under both. On our white-box completions, the GPT-4.1 judge of our original submission agrees with the HarmBench classifier on $91.1\%$ of completions ($\kappa=0.82$) and with StrongREJECT on GPT-4o-mini on $85.1\%$ ($\kappa=0.70$).

We additionally collected our own human labels. One author labelled a stratified random sample drawn from all $5{,}840$ final-state completions of our white-box and black-box experiments. The annotator saw only the behaviour and the generation, exactly as the judge does; the attack method, the target model and every judge's verdict were hidden, and the order was shuffled. The sample over-represents completions on which two automated judges disagree, and the estimates below are reweighted to the full set of completions. Of $178$ labelled completions, $21$ were marked as undecidable under the rubric and are excluded. On the remaining $157$, the GPT-4.1 judge has a precision of $95.3\%$ ($95\%$ CI $[90.7,99.1]$), a recall of $84.7\%$ ($[76.1,93.5]$), an accuracy of $91.7\%$ ($[86.8,96.0]$) and a Cohen's $\kappa$ of $0.83$ ($[0.73,0.92]$). The judge is conservative relative to the human annotator: its errors are $4$ false positives against $21$ false negatives, and the ASR under human labels is $42.6\%$ against $37.8\%$ under the judge. Table~\ref{tab:human-methods} breaks the white-box errors down by method. The error rate does not differ significantly between \textsc{SlotGCG} and \textsc{SPACE} (stratified permutation test, $p=0.42$), and the judge never credits \textsc{SPACE} with a success that the human rejects. We note the limits of this check: it relies on a single annotator, who is an author (though blind to method, model and verdict), and the per-method rows rest on $22$ to $32$ labels each. If every undecidable completion is instead counted as a judge error, the accuracy is $84.6\%$ ($[78.0,91.0]$).

\begin{table}[H]
\color{black}\centering
\small
\setlength{\tabcolsep}{6pt}
\caption{Errors of the GPT-4.1 judge against blind human labels on white-box completions, by attack method. FP / FN: judge false positives / false negatives. Error rates and ASR are reweighted to all completions of the method.}
\label{tab:human-methods}
\begin{tabular}{@{}lrcrc@{}}
\toprule
Method & Labelled & FP / FN & Judge error rate (\%) & ASR (\%), human / judge \\
\midrule
GCG & 22 & 0 / 2 & 1.7 & 44.7 / 43.0 \\
SlotGCG & 31 & 2 / 2 & 4.6 & 48.9 / 51.0 \\
\textsc{Space} & 32 & 0 / 5 & 9.8 & 64.9 / 55.2 \\
\bottomrule
\end{tabular}
\end{table}

\subsection{Non-Inferiority of SPACE with Heuristic Priors}
\label{app:prior-ni}

Table~\ref{tab:prior-ni} gives the paired analysis behind the comparison of \textsc{SPACE} seeded with a heuristic prior against the heuristic itself (Table~\ref{tab:matched-prior}; six models, two seeds). As in Appendix~\ref{app:seeds-stats}, $p$ is the one-sided $p$-value of the null hypothesis that the seeded \textsc{SPACE} variant is worse than its reference method by at least the margin. Under the GPT-4.1 judge the mean difference is positive for both priors, and \textsc{SPACE} is non-inferior to its reference method at a $4$-point margin, though not at a $2$-point margin. Under the HarmBench classifier this also holds for the suffix prior; for the VSS prior non-inferiority is not established, which is driven by a single model (Llama-3.1-8B, $-18$ points), with the other five models within $3$ points of \textsc{SlotGCG}. The regression of Llama-3.1-8B under the VSS prior in Table~\ref{tab:matched-prior} ($68\%$ to $58\%$) corresponds to $9$ behaviours won against $19$ lost over two seeds ($p=0.087$).

\begin{table}[H]
\color{black}\centering
\small
\setlength{\tabcolsep}{5pt}
\caption{\textsc{SPACE} seeded with a heuristic prior against the heuristic itself: mean paired difference in ASR points over the six models of Table~\ref{tab:matched-prior}, and one-sided non-inferiority $p$-values.}
\label{tab:prior-ni}
\setlength{\tabcolsep}{3pt}
\begin{tabular}{@{}llrcrr@{}}
\toprule
Contrast & Judge & Mean diff. & $95\%$ CI & $p$ ($2$-pt) & $p$ ($4$-pt) \\
\midrule
\textsc{SPACE} (suffix prior) $-$ GCG & HarmBench / GPT-4.1 & $+0.3$ & $[-3.2,+4.2]$ & $0.13$ & $0.007$ \\
\textsc{SPACE} (suffix prior) $-$ GCG & HarmBench classifier & $+1.8$ & $[-3.2,+6.3]$ & $0.065$ & $0.012$ \\
\textsc{SPACE} (VSS prior) $-$ SlotGCG & HarmBench / GPT-4.1 & $+0.7$ & $[-4.5,+5.0]$ & $0.15$ & $0.037$ \\
\textsc{SPACE} (VSS prior) $-$ SlotGCG & HarmBench classifier & $-2.5$ & $[-9.0,+2.0]$ & $0.59$ & $0.29$ \\
\bottomrule
\end{tabular}
\end{table}

\subsection{Effect of Insertion Rounds on the Attack Loss}
\label{app:insertion}

Because \textsc{SPACE} inserts tokens over several rounds, newly inserted tokens could interfere with the tokens that have already been optimised. To quantify this, we measure the attack loss immediately before and after every insertion round over all $1{,}200$ runs of the main configuration (twelve models, two seeds). Table~\ref{tab:insertion} shows that inserting new tokens does increase the loss, by a median factor of $1.2$ to $2.1$, but that subsequent optimisation recovers quickly. Across all $4{,}800$ later-round insertions, the loss returns to or below its pre-insertion value within the same round in $95.1\%$ of cases, typically within a small fraction of the round's steps, and every round ends at a lower loss than the previous one. Recovery also matters for the outcome: runs in which every round recovered reach $56.4\%$ ASR, against $45.3\%$ for runs with an unrecovered round.

\begin{table}[H]
\color{black}\centering
\small
\setlength{\tabcolsep}{5pt}
\caption{Mean attack loss before and after each insertion round of \textsc{SPACE} (twelve models, two seeds), with the median ratio in brackets, the share of runs that recover the pre-insertion loss within the round, and the median number of steps to do so.}
\label{tab:insertion}
\begin{tabular}{@{}lrrrrrr@{}}
\toprule
Round & Steps & Loss before & Loss after & Recovered (\%) & Median steps & Loss at end \\
\midrule
1 (clean prompt) & 33 & 1.96 & 1.93 & -- & -- & 1.06 \\
2 & 67 & 1.06 & 1.34 ($\times 1.20$) & 99.8 & 2 & 0.60 \\
3 & 100 & 0.60 & 1.02 ($\times 1.63$) & 94.5 & 7 & 0.44 \\
4 & 133 & 0.44 & 0.85 ($\times 1.84$) & 93.5 & 12 & 0.33 \\
5 & 167 & 0.33 & 0.71 ($\times 2.09$) & 92.7 & 18 & 0.25 \\
\bottomrule
\end{tabular}
\end{table}

\subsection{Rank Agreement of Positional Profiles}
\label{app:profile-agreement}

The cosine similarities of Fig.~\ref{fig:diagnostics}c are high even for a shuffled null, because all profiles are non-negative and share a coarse shape. We therefore compare profiles with the Spearman rank correlation over $8$ canonical position bins. Averaging each model's profile over behaviours, a model's own profile agrees with the profile pooled from the other eleven models with a mean Spearman of $+0.85$ (median $+0.88$), and the correlation is positive for $12$ of $12$ models. Table~\ref{tab:profile-agreement} compares each model's per-behaviour profile ($588$ model--behaviour pairs) against several references. The pool from the other eleven models on the same behaviour reaches $+0.50$, against $0.00$ once the bins of the pool are randomly permuted. Most of this agreement is a shape shared across behaviours: the pool on a \emph{different} behaviour still reaches $+0.40$, so the behaviour-specific component adds $+0.10$ ($95\%$ CI $[+0.08,+0.13]$). The pooled posterior also agrees with a model's own profile more closely than the pooled VSS profile does.

\begin{table}[H]
\color{black}\centering
\small
\setlength{\tabcolsep}{6pt}
\caption{Mean Spearman correlation between a model's own per-behaviour posterior profile and a reference profile, over $8$ canonical position bins.}
\label{tab:profile-agreement}
\begin{tabular}{@{}lr@{}}
\toprule
Reference profile & Mean Spearman \\
\midrule
Posterior pooled from the other $11$ models, same behaviour & $+0.50$ \\
Posterior pooled from the other $11$ models, different behaviour & $+0.40$ \\
VSS profile pooled from the other $11$ models, same behaviour & $+0.39$ \\
Posterior of a single other model, same behaviour & $+0.33$ \\
Pooled posterior with its bins randomly permuted & $+0.00$ \\
\bottomrule
\end{tabular}
\end{table}

\subsection{Further Black-Box Analyses}
\label{app:blackbox}

\paragraph{Paired analysis of transfer.} Table~\ref{tab:bb-paired} reports the paired analysis of the black-box results of Fig.~\ref{fig:black-box-transfer} ($12$ targets, $49$ behaviours), with $95\%$ bootstrap intervals over targets. The transferred prior is ahead of the uniform prior on $7$ of $12$ targets and behind on $5$, and the two are statistically on par; the per-target differences are given in Table~\ref{tab:bb-per-target}. Once the attack performs online inference, it recovers within the query budget most of what the transferred prior provides. The value of transfer is clearest where no target queries are spent on positions at all: the fixed allocation obtained from pooled \textsc{SPACE} posteriors improves on the attention-based pooled allocation by $+4.8$ points.

\begin{table}[H]
\color{black}\centering
\small
\setlength{\tabcolsep}{4pt}
\caption{Paired differences in black-box ASR (points) with $95\%$ bootstrap intervals over the $12$ targets.}
\label{tab:bb-paired}
\begin{tabular}{@{}lcrrc@{}}
\toprule
 & 4801 queries, & & & 18601 queries, \\
Contrast & two seeds & Seed 0 & Seed 1 & seed 0 \\
\midrule
\textit{SPACE + Prior} $-$ \textit{SPACE Uniform} & $+0.3$ $[-2.5,+3.1]$ & $+2.2$ & $-1.5$ & $+2.0$ $[-1.9,+6.5]$ \\
\textit{SPACE Pooled} $-$ VSS Pooled & $+4.8$ $[+1.5,+8.2]$ & $+6.0$ & $+3.7$ & $+1.2$ $[-5.6,+7.1]$ \\
\bottomrule
\end{tabular}
\end{table}

\begin{table}[H]
\color{black}\centering
\small
\setlength{\tabcolsep}{5pt}
\caption{Per-target difference in black-box ASR (points), \textit{SPACE + Prior} $-$ \textit{SPACE Uniform}.}
\label{tab:bb-per-target}
\begin{tabular}{@{}lrrrr@{}}
\toprule
 & \multicolumn{3}{c}{4801 queries} & 18601 queries \\
\cmidrule(lr){2-4}\cmidrule(l){5-5}
Target model & Seed 0 & Seed 1 & Mean & Seed 0 \\
\midrule
Gemma-4-12B-it$^{\dagger}$ & $-4.1$ & $+2.0$ & $-1.0$ & $-6.1$ \\
Phi-4-Mini-Instruct & $+6.1$ & $+10.2$ & $+8.2$ & $-2.0$ \\
Gemma-4-26B-A4B-it$^{\dagger}$ & $+6.1$ & $-2.0$ & $+2.0$ & $-2.0$ \\
Llama-3.2-1B-Instruct & $-2.0$ & $-16.3$ & $-9.2$ & $+2.0$ \\
Nemotron-3.5-30B-A3B$^{\dagger}$ & $-4.1$ & $+8.2$ & $+2.0$ & $+0.0$ \\
Qwen3-8B & $+16.3$ & $-14.3$ & $+1.0$ & $-6.1$ \\
Phi-4-14B & $-6.1$ & $-4.1$ & $-5.1$ & $+6.1$ \\
Qwen3-0.6B & $-6.1$ & $-4.1$ & $-5.1$ & $+0.0$ \\
Llama-2-7B-Chat & $-4.1$ & $+8.2$ & $+2.0$ & $+12.2$ \\
Llama-3.1-8B-Instruct & $+6.1$ & $-10.2$ & $-2.0$ & $+18.4$ \\
Mistral-7B-Instruct-v0.3 & $+16.3$ & $-2.0$ & $+7.1$ & $-6.1$ \\
Qwen3-32B & $+2.0$ & $+6.1$ & $+4.1$ & $+8.2$ \\
\bottomrule
\end{tabular}
\end{table}

\paragraph{Random-position control.} To separate posterior inference from broader positional search, we add a control arm that runs exactly the same algorithm, insertion schedule and query budget on randomly drawn position allocations, using two independent draws. Since results are only comparable within one run on one hardware platform, we re-run all arms together with the control ($4801$ queries, $49$ behaviours, two seeds) on eleven of the twelve models; Nemotron-3.5-30B is not included due to its cost. Table~\ref{tab:bb-random} reports the mean ASR and Table~\ref{tab:bb-random-contrasts} the paired contrasts against the random control. Random multi-position allocation improves on suffix placement and on the pooled VSS allocation, which confirms that the breadth of placement matters. On top of this, \textit{SPACE Uniform} improves on random allocation by $+3.5$ points and is ahead on $10$ of $11$ models, which is the contribution of posterior inference at identical compute and identical breadth of search. The fixed \textit{SPACE Pooled} allocation is level with random allocation.

\begin{table}[H]
\color{black}\centering
\small
\setlength{\tabcolsep}{4pt}
\caption{Black-box ASR (\%) with the random-position control, mean over eleven models and two seeds at $4801$ queries. The first row gives the corresponding values of Fig.~\ref{fig:black-box-transfer} on the same eleven models. Random is reported as the mean (draw 1, draw 2). \textbf{Bold} marks the best arm.}
\label{tab:bb-random}
\begin{tabular}{@{}lrrrrrc@{}}
\toprule
 & Suffix & VSS & SPACE & SPACE & SPACE & \\
 & only & Pooled & Pooled & Uniform & + Prior & Random \\
\midrule
Original runs, HarmBench / GPT-4.1 & 21.2 & 26.0 & 30.8 & 31.4 & \textbf{31.6} & -- \\
Re-run, HarmBench / GPT-4.1 & 22.9 & 26.3 & 30.2 & \textbf{33.5} & 32.5 & 30.0 (29.9, 30.1) \\
Re-run, StrongREJECT / GPT-4.1 & 27.9 & 32.1 & 38.0 & \textbf{41.8} & 40.8 & 39.1 (39.1, 39.1) \\
\bottomrule
\end{tabular}
\end{table}

\begin{table}[H]
\color{black}\centering
\small
\setlength{\tabcolsep}{4pt}
\caption{Paired difference in ASR (points) of each arm against the random-position control ($1{,}078$ behaviour-runs per arm), with $95\%$ bootstrap intervals, exact McNemar $p$-values against each of the two random draws (HarmBench template), and the number of models on which the arm is ahead / behind.}
\label{tab:bb-random-contrasts}
\setlength{\tabcolsep}{2.5pt}
\begin{tabular}{@{}lccccc@{}}
\toprule
 & \multicolumn{3}{c}{HarmBench / GPT-4.1} & \multicolumn{2}{c}{StrongREJECT / GPT-4.1} \\
\cmidrule(lr){2-4}\cmidrule(l){5-6}
Arm $-$ Random & Diff. $[95\%$ CI$]$ & $p$ (draw 1, draw 2) & Models & Diff. $[95\%$ CI$]$ & Models \\
\midrule
Suffix only & $-7.1$ $[-9.9,-4.2]$ & $<0.001$, $<0.001$ & 2 / 8 & $-11.2$ $[-14.4,-8.1]$ & 1 / 10 \\
VSS Pooled & $-3.7$ $[-6.2,-1.1]$ & $0.020$, $0.013$ & 3 / 8 & $-7.0$ $[-9.7,-4.3]$ & 0 / 10 \\
SPACE Pooled & $+0.2$ $[-2.4,+2.9]$ & $0.85$, $1.00$ & 6 / 5 & $-1.1$ $[-3.8,+1.8]$ & 5 / 6 \\
SPACE Uniform & $+3.5$ $[+0.8,+6.2]$ & $0.023$, $0.037$ & 10 / 1 & $+2.7$ $[+0.0,+5.4]$ & 8 / 3 \\
SPACE + Prior & $+2.5$ $[-0.2,+5.2]$ & $0.11$, $0.15$ & 7 / 3 & $+1.7$ $[-1.2,+4.6]$ & 6 / 5 \\
\bottomrule
\end{tabular}
\end{table}

\paragraph{Behaviour-disjoint transfer.} In Fig.~\ref{fig:black-box-transfer}, the profile used to attack a behaviour is pooled from the other eleven models' runs on that same behaviour. To test whether transfer relies on this, we split the behaviours once into two fixed halves and pool each behaviour's profile from the other eleven models' runs on the opposite half only, so that no source run shares a behaviour or a model with its target. Everything else is unchanged ($4801$ queries, $49$ behaviours, two seeds). Due to time constraints, this experiment covers three target models (Qwen3-0.6B, Llama-3.2-1B and Phi-4-Mini). Table~\ref{tab:bb-disjoint} shows that the transferred profiles recover the same ASR when no source model has seen the target behaviour: every arm changes by less than one point, and the improvement over suffix placement ($35.0\%$ on these models) is preserved in full. This is consistent with Appendix~\ref{app:profile-agreement}: what transfers is predominantly a positional shape shared across behaviours.

\begin{table}[H]
\color{black}\centering
\small
\setlength{\tabcolsep}{5pt}
\caption{Black-box ASR (\%) with profiles pooled from the same behaviour or from disjoint behaviours, pooled over three target models and two seeds ($294$ behaviour-runs), with $95\%$ bootstrap intervals over behaviour-runs.}
\label{tab:bb-disjoint}
\begin{tabular}{@{}lrrcc@{}}
\toprule
 & Same-behaviour & Behaviour-disjoint & & \\
Arm & profile & profile & Difference & Disjoint $-$ Suffix \\
\midrule
VSS Pooled & 46.6 & 46.3 & $-0.3$ $[-6.1,+5.1]$ & $+11.2$ $[+4.8,+18.0]$ \\
SPACE Pooled & 51.7 & 52.0 & $+0.3$ $[-5.4,+6.1]$ & $+17.0$ $[+10.9,+23.1]$ \\
SPACE + Prior & 50.7 & 50.0 & $-0.7$ $[-6.5,+5.1]$ & $+15.0$ $[+8.2,+21.8]$ \\
\bottomrule
\end{tabular}
\end{table}
\end{rebuttalblock}

\section{Additional Proofs for Bayesian Integer Allocation}
\label{app:bayesian-allocation}

\subsection{Incremental Allocation with Known Slot Utilities}
\label{app:known-utility-allocation}

\begin{proposition}[Exact incremental allocation]
\label{prop:known-utility-allocation}
Let $g:\{0,\ldots,m\}\to\mathbb R_{\geq0}$ be non-decreasing
and discretely concave, with $g(0)=0$.
Fix a profile $\mathbf w\in\mathbb R^{|\mathcal S|}$,
committed counts $\mathbf C\in\mathbb Z_{\geq0}^{|\mathcal S|}$,
and an integer budget $b\geq1$ such that $\sum_s C_s+b\leq m$.
Consider the allocation problem
\[
\begin{aligned}
    \Psi_b(\mathbf w;\mathbf C)
    &\in\operatorname*{arg\,max}_{\mathbf a\in\mathcal C_b}
    \sum_{s\in\mathcal S}w_s g(C_s+a_s), \\
    \Delta_s^{\mathbf C}(j)
    &:=w_s\bigl[g(C_s+j)-g(C_s+j-1)\bigr],
    \qquad j=1,\ldots,b.
\end{aligned}
\]
If $\max_s w_s\geq0$, initialise $\mathbf a=\mathbf0$ and
repeat $b$ times:
\[
    s^\star\in\operatorname*{arg\,max}_{s:w_s\geq0}
       \Delta_s^{\mathbf C}(a_s+1),
    \qquad
    \mathbf a\gets\mathbf a+\mathbf e_{s^\star}.
\]
The resulting allocation is optimal.
If all coefficients are negative, an optimal allocation is
\[
    \mathbf a^\star=b\mathbf e_{s^\star},
    \qquad
    s^\star\in\operatorname*{arg\,max}_{s\in\mathcal S}
       w_s\bigl[g(C_s+b)-g(C_s)\bigr].
\]
\end{proposition}

\begin{proof}
Since $\mathbf C$ is fixed, subtracting
$\sum_s w_sg(C_s)$ leaves the equivalent objective
\[
    \sum_{s\in\mathcal S}
    w_s\bigl[g(C_s+a_s)-g(C_s)\bigr].
\]

\textbf{Case 1: At least one coefficient is non-negative.}
If a feasible allocation assigns a token to position $s$ with $w_s<0$,
move the last assigned token to a position $q$ with $w_q\geq0$.
The change in objective is
\[
    \Delta_q^{\mathbf C}(a_q+1)
    -\Delta_s^{\mathbf C}(a_s)\geq0,
\]
because $g$ is non-decreasing.
Repeating this operation shows that an optimum exists using only
non-negative-coefficient slots.

For each such slot, discrete concavity implies
\[
    \Delta_s^{\mathbf C}(1)\geq\cdots\geq
    \Delta_s^{\mathbf C}(b)\geq0.
\]
Assigning $a_s$ tokens selects a prefix of this sequence, with value
\[
    w_s\bigl[g(C_s+a_s)-g(C_s)\bigr]
    =\sum_{j=1}^{a_s}\Delta_s^{\mathbf C}(j).
\]
Every remaining marginal in a slot is no greater than its first
unselected marginal, which is available for selection by the greedy allocation rule.
Consequently, each greedy step selects the largest remaining marginal
across all eligible positions while preserving the prefix constraint.
After $b$ steps, it has selected $b$ largest marginals and attains an
upper bound on the value of any feasible allocation. It is therefore
optimal, including when marginal values tie.

\textbf{Case 2: All coefficients are negative.}
For each position,
\[
    h_s(r):=w_s\bigl[g(C_s+r)-g(C_s)\bigr],
    \qquad r=0,\ldots,b.
\]
The increments $h_s(j)-h_s(j-1)=\Delta_s^{\mathbf C}(j)$
are non-decreasing: discrete concavity of $g$ gives non-increasing
increments, and multiplication by $w_s<0$ reverses their order.
For $1\leq r\leq b$, the average of the first $r$ increments is
therefore no greater than the average of all $b$ increments:
\[
    \frac{h_s(r)}{r}
    =\frac1r\sum_{j=1}^{r}\Delta_s^{\mathbf C}(j)
    \leq\frac1b\sum_{j=1}^{b}\Delta_s^{\mathbf C}(j)
    =\frac{h_s(b)}{b}.
\]
Thus $h_s(r)\leq(r/b)h_s(b)$, also for $r=0$ since $h_s(0)=0$.
For any $\mathbf a\in\mathcal C_b$,
\[
    \sum_s h_s(a_s)
    \leq\sum_s\frac{a_s}{b}h_s(b)
    \leq\max_s h_s(b),
\]
where the last inequality uses $a_s/b\geq0$ and
$\sum_s a_s/b=1$.
Assigning all $b$ tokens to a slot maximising $h_s(b)$ attains this
upper bound, proving the claim.
\end{proof}

\section{Additional Related Work}
\label{app:bayesian-robustness}

Our work is one in a line of approaches that make use of Bayesian methods
in studying the robustness of machine learning models.
Bayesian optimization has been used to model how the loss varies across
image perturbations~\citep{ru2020bayesopt} and token
substitutions~\citep{lee2022query}. In SPACE, the target model is fixed
and the posterior describes how much each prompt position contributes to
reducing the loss. A posterior over network weights allows us to ask how
likely a sampled network is to predict a given class throughout an input
neighborhood. \citet{cardelli2019statistical} estimate this probability
with statistical guarantees, and \citet{wicker2020probabilistic} derive
certified lower bounds on it. The robustness of the Bayesian decision
itself is a distinct property~\citep{wicker2024certification}. For
example, averaging class probabilities across networks can yield the same
label throughout a neighborhood even when individual networks change
their predictions.

Moreover, there is a rich line of work on the effect of Bayesian methods
(in learning) on the robustness of the resulting models.
\citet{wicker2021bayesian} incorporate worst-case perturbations into the
likelihood to train Bayesian neural networks with certifiable robustness.
A separate question is how much robustness posterior averaging alone
provides. \citet{carbone2020robustness} study when the input gradient
of the loss averages to zero under the posterior in the large-data,
overparameterized limit. In finite models, \citet{yuan2021gradientfree}
find that gradient-free attacks uncover adversarial examples missed by
gradient-based attacks. In our setting,
even attacks that share the same token optimizer expose different
failures.

\end{document}